\documentclass{article}

\usepackage{PRIMEarxiv}

\usepackage{amsmath,amssymb}
\usepackage{graphicx}
\usepackage{booktabs}
\usepackage{multirow}
\usepackage{array}
\usepackage{textcomp}
\usepackage{placeins}
\usepackage{url}
\usepackage{cite}
\usepackage{xcolor}
\usepackage[colorlinks=true,linkcolor=blue,citecolor=blue,urlcolor=blue]{hyperref}

\hypersetup{pdftitle={Every Class Unseen Once: Nested Cross-Validation in Model Selection for Benchmarking Generalized Zero-Shot Learning}}

\newcommand{\Hcv}{H_{\mathrm{CV}}}
\newcommand{\acc}{\operatorname{acc}}

\newcommand{\supsec}[1]{supplementary Section~\ref{#1}}
\newcommand{\suptab}[1]{supplementary Table~\ref{#1}}
\newcommand{\supfig}[1]{supplementary Fig.~\ref{#1}}
\newcommand{\Supsec}[1]{Supplementary Section~\ref{#1}}
\newcommand{\Suptab}[1]{Supplementary Table~\ref{#1}}
\newcommand{\mainsec}[1]{Section~\ref{#1} of the main text}
\newcommand{\mainfig}[1]{Fig.~\ref{#1} of the main text}
\newcommand{\maintab}[1]{Table~\ref{#1} of the main text}
\newcommand{\maineq}[1]{(\ref{#1}) of the main text}

\title{Every Class Unseen Once: Nested Cross-Validation in Model Selection for Benchmarking Generalized Zero-Shot Learning%
  \thanks{This work has been submitted to the IEEE for possible publication. Copyright may be transferred without notice, after which this version may no longer be accessible.}}

\author{
  J.~J.~Herrera-Aranda$^{1}$, G.~Gomez-Trenado$^{1}$, Zihan Ye$^{2}$, Shreyank N.~Gowda$^{3}$, I.~Triguero$^{1}$\\
  $^1$ Department of Computer Science and Artificial Intelligence, Andalusian Research Institute \\ in Data Science and Computational Intelligence (DaSCI), University of Granada, 18071 Granada, Spain \\
  $^2$ School of Engineering Science, University of Chinese Academy of Sciences, Beijing 100049, China \\
  $^3$ School of Computer Science, University of Nottingham, NG8 1BB, United Kingdom \\
}

\begin{document}
\maketitle

\begin{abstract}
Generalized zero-shot learning progress is assessed on one fixed split meant to exclude ImageNet-1K classes, so protocol limitations shape how gains are interpreted. Yet top methods differ narrowly over very few unseen classes (10 on AWA2), and 24 of 26 audited codebases pick checkpoints using the test-set harmonic mean. We ask how reliable comparisons are when unseen classes rotate with selection separated from testing and whether ImageNet-1K overlap affects accuracy or rankings. We propose CS2CV, a nested cross-validation testing every class once as unseen and picking checkpoints on inner validation, and compare 22 inductive methods on AWA2, CUB, and SUN using bootstrap bands. Test-based checkpoint selection inflates scores unevenly and can flip close point-estimate rankings. Even with rotation, most top-five pairs separate on SUN, few on CUB, and none on AWA2. On AWA2 and CUB, the limit is the unseen-class count, not the test images. Overlapping classes score higher when seen (CUB, SUN) without clear unseen gains; masking them leaves those rankings unchanged, though pretraining effects remain possible. Comparisons should report validation-selected scores, unseen class counts, and paired confidence bands. These findings also inform zero-shot evaluation in foundation models, where pretraining and test categories overlap.
\end{abstract}


\section{Introduction}\label{sec:intro}

Generalized zero-shot learning (GZSL) asks a model to recognize images from classes seen during training as well as novel ones it has never seen~\cite{pourpanah2022review,chao2016empirical}. The model connects seen and unseen classes through auxiliary information: a semantic description of every class, usually a vector of attributes. The setting matters wherever labeled images cannot be collected in advance for every category. Performance is usually summarized by mean per-class accuracy on seen classes, $S$, unseen classes, $U$, and their harmonic mean, $H$.

\begin{figure*}[!t]
\centering
\includegraphics[width=0.85\textwidth]{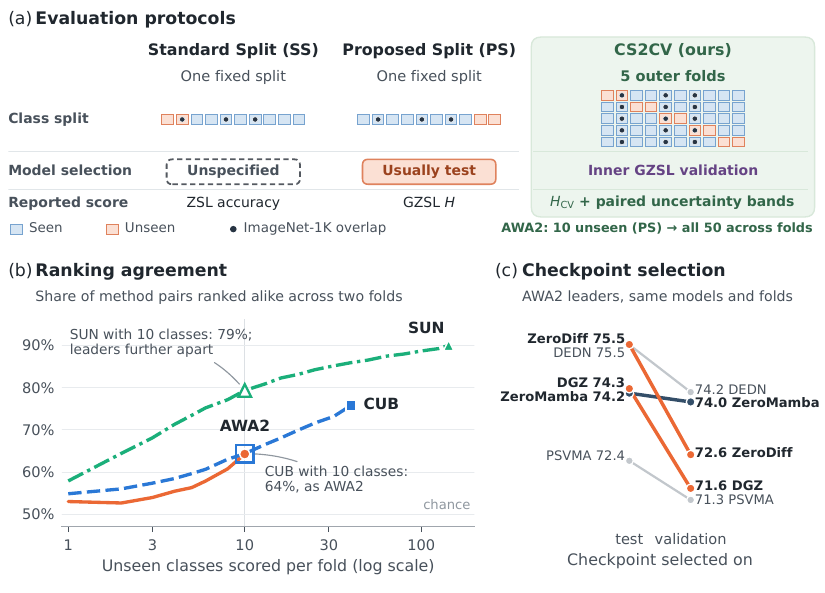}
\caption{GZSL evaluation protocols and why their design matters. (a)~Schematic comparison of the Standard Split (SS), the Proposed Split (PS) of Xian \textit{et al.}~\cite{xian18ugly}, and CS2CV, illustrated with AWA2 proportions. Dots mark classes matching ImageNet-1K: these may be unseen under SS and are mostly excluded from the fixed PS unseen set (three of 72 remain on SUN; Section~\ref{subsec:inflation}). CS2CV rotates class roles across five outer folds (testing all 50 AWA2 classes once as unseen instead of 10) and selects checkpoints on nested GZSL validation, whereas 24 of 26 audited public releases select checkpoints using test-set $H$. (b)~Agreement between the rankings that two folds give to the 10 best PS methods, when unseen accuracy is averaged over $n$ classes per fold, with models and predictions fixed. Filled markers use all the unseen classes of a fold. Scored on 10 classes, CUB (hollow square) is as inconsistent as AWA2; SUN (hollow triangle) does better because its leaders are further apart. (c)~Five-fold aggregate harmonic mean $\Hcv$ of the five AWA2 leaders by $\Hcv$, with the same trained models, when checkpoints are selected on the outer test or on inner validation. Test selection favors methods unevenly ($\Delta\Hcv = +3.0$ points for ZeroDiff and $+2.7$ for DGZ, versus $+0.2$ for ZeroMamba) and reverses three of the 10 pairwise comparisons.}
\label{fig:thesis}
\end{figure*}

Almost all work reports these numbers on three public benchmarks, AWA2~\cite{xian18ugly}, CUB~\cite{wah2011cub} and SUN~\cite{patterson2012sun}, under the Proposed Split (PS) of Xian \textit{et al.}~\cite{xian18ugly}, which replaced the fixed Standard Split (SS) to exclude ImageNet-1K categories from the unseen test set (Fig.~\ref{fig:thesis}(a), left and center), although three of the 72 unseen classes in the SUN PS still match ImageNet-1K synsets (Section~\ref{subsec:inflation}). A leaderboard, however, tells us which method scored higher, not how much confidence we can place in comparisons on that fixed split or whether the gap is large enough to distinguish two methods. A new method is usually presented as the state of the art when it tops this leaderboard, often by a small margin. These orderings decide which ideas the community builds on, which baselines new work must beat and which methods practitioners adopt. Yet the margins at the top are narrow: on AWA2, each unseen accuracy averages just 10 classes, while the five best methods on the PS span only 1.4 points. How reliable are conclusions drawn from a single fixed class partition, and which of these narrow leads hold under a different choice of unseen classes?

Two problems complicate the comparisons. First, a single split may contain too few unseen classes to separate close methods. Leading methods fail on different classes; averaged over only 10 unseen classes, the noise of these disagreements can exceed the gap being measured, however many images each class has (much as with query topics in information retrieval~\cite{voorhees2002effect}). With so few classes, it also matters which classes are unseen together, because a class is harder to recognize when its most similar class is unseen as well. Subsampling CUB to 10 unseen classes makes its rankings just as unstable as AWA2's, showing that the bottleneck is the class count rather than the dataset (Fig.~\ref{fig:thesis}(b)).

Second, even on a large split, fair comparisons require model choices made without the test set. The disjoint validation classes provided with the PS do not specify the held-out seen-class images needed to select a model by GZSL harmonic mean. In our audit of 26 public releases (Table~\ref{tab:epoch_selection_audit}), 24 (including prior work by some of the present authors) select the reported checkpoint by maximizing $H$ on the test set, and some tune further choices on it. Reusing test data for selection introduces optimistic bias~\cite{cawley2010over} that favors methods unevenly and can overturn narrow observed leads (Fig.~\ref{fig:thesis}(c)). 

Both problems have a direct remedy, cross-validation with model selection nested inside each training split~\cite{stone1974cross,cawley2010over,varma2006bias}, yet GZSL still lacks an evaluation protocol that rotates every class through the unseen role while keeping checkpoint selection separate from testing. Existing class-disjoint validation schemes~\cite{chao2016empirical,lecacheux2019classical,herrera2025semantic} do not solve this: they split only the seen training classes and still test on one fixed unseen set. Random-split sensitivity checks (e.g., Rossi \textit{et al.}~\cite{rossi2024generalizability}) likewise neither rotate all classes nor separate checkpoint selection from testing to resolve pairwise leads. Closing this gap requires overcoming three GZSL obstacles: folds must split classes rather than images; inner validation must reproduce joint seen-and-unseen evaluation inside each training fold; and rotating all classes places ImageNet-1K categories in the unseen role, the overlap risk the PS was built to avoid~\cite{xian18ugly}. Clarifying when pretraining overlap actually distorts zero-shot comparisons also matters beyond ImageNet-1K, as web-scale vision--language pretraining (e.g., CLIP~\cite{CLIP}) makes strict disjointness between pretraining and downstream test classes increasingly impractical.

We address this gap with CS2CV, a class-stratified two-level nested cross-validation protocol (Fig.~\ref{fig:thesis}(a), right). Across the outer folds, every class serves once as unseen (50 on AWA2, 200 on CUB, and 717 on SUN), with each fold evaluated on held-out seen images and all unseen images. Inside each outer training split, an inner GZSL hold-out over classes provides an independent validation set for model selection (used here for checkpoint selection, keeping published non-epoch hyperparameters fixed), and the outer test is evaluated once. Because every class is scored in both roles across shared folds, evaluating 22 inductive GZSL methods on the resulting per-class scores lets us compare methods through paired differences with simultaneous class-bootstrap bands, measure how comparisons respond to the classes being scored, and test directly whether ImageNet-1K classes gain an advantage in the unseen role.

Our contributions are the following:
\begin{itemize}
  \item We audit checkpoint selection in 26 public GZSL releases and isolate its effect with folds and trained models held fixed, showing that test selection inflates scores unevenly and can overturn narrow leads (Section~\ref{subsec:comparison}).
  \item We introduce CS2CV and benchmark 22 inductive methods on AWA2, CUB, and SUN, rotating every class once as unseen with nested GZSL validation without touching the outer test, and release the fold definitions, experimental code, and per-class results\footnote{\url{https://github.com/Kiedie/Every-Class-Unseen-Once}} so that comparisons can be inspected and reused (Section~\ref{sec:protocol}).
  \item Using paired simultaneous class-bootstrap bands, we separate supported advantages from unresolved comparisons, quantify what class rotation adds over a single split, and show on AWA2 and CUB that unseen-class count, rather than test images, limits what a benchmark can resolve (Sections~\ref{subsec:paired}, \ref{subsec:pairwise_results}, and~\ref{subsec:sensitivity_results}).
  \item We test ImageNet-1K overlap directly across roles through role contrasts, class masking, and a ResNet-101 control retrained without overlapping classes: under the conditions we evaluate, overlapping classes score higher when seen, yet we detect no statistically significant unseen advantage, and excluding them leaves CUB and SUN rankings unchanged, though pretraining effects remain possible (Section~\ref{subsec:inflation}).
\end{itemize}

Section~\ref{sec:related} reviews related work. Sections~\ref{sec:protocol} and~\ref{sec:analysis} present CS2CV and the analysis of comparisons, Section~\ref{sec:setup} the experimental setup, and Section~\ref{sec:results} the results, which Section~\ref{sec:discussion} discusses along with reporting practices and limitations.

\begin{table}[!t]
\centering
\caption{Checkpoint-Selection Audit of 26 Public GZSL Releases. Test-Set $H$ Guides Epoch Selection in 24 of Them}
\label{tab:epoch_selection_audit}
\footnotesize
\setlength{\tabcolsep}{2pt}
\renewcommand{\arraystretch}{1.08}
\begin{tabular}{@{}llc@{\hspace{5pt}}llc@{}}
\toprule
Method & Venue & Test & Method & Venue & Test \\
\midrule
f-CLSWGAN~\cite{fclswgan} & CVPR'18 & $\checkmark$ & TransZero++~\cite{transzero+} & TPAMI'23 & $\checkmark$ \\
CADA-VAE~\cite{schonfeld2019cadavae} & CVPR'19 & --- & DGZ~\cite{chen2023deconstructed} & AAAI'23 & $\checkmark$ \\
DAZLE~\cite{huynh2020dazle} & CVPR'20 & $\checkmark$ & DUET~\cite{chen2023duet} & AAAI'23 & $\checkmark$ \\
APN~\cite{xu2020apn} & NeurIPS'20 & $\checkmark$ & PSVMA~\cite{liu2023psvma} & CVPR'23 & $\checkmark$ \\
tf-VAEGAN~\cite{narayan2020tfvaegan} & ECCV'20 & $\checkmark$ & ICIS$^{*}$~\cite{icis} & ICCV'23 & --- \\
LsrGAN~\cite{lsrgan} & ECCV'20 & $\checkmark$ & VADS~\cite{hou2024vads} & CVPR'24 & $\checkmark$ \\
Composer~\cite{huynh2020compositional} & NeurIPS'20 & $\checkmark$ & ZSLViT~\cite{chen2024zslvit} & CVPR'24 & $\checkmark$ \\
CE-GZSL~\cite{han2021cegzsl} & CVPR'21 & $\checkmark$ & DEDN~\cite{dedn} & IJCAI'24 & $\checkmark$ \\
FREE~\cite{chen2021free} & ICCV'21 & $\checkmark$ & ZeroMamba~\cite{hou2025zeromamba} & AAAI'25 & $\checkmark$ \\
OntoZSL~\cite{geng2021ontozsl} & WWW'21 & $\checkmark$ & ZeroDiff$^{\ddagger}$~\cite{ye2025zerodiff} & ICLR'25 & $\checkmark$ \\
HSVA~\cite{chen2021hsva} & NeurIPS'21 & $\checkmark$ & GenZSL~\cite{chen2025genzsl} & ICML'25 & $\checkmark$ \\
TransZero~\cite{chen2022transzero} & AAAI'22 & $\checkmark$ & SVIP$^{\ddagger}$~\cite{chen2025svip} & ICCV'25 & $\checkmark$ \\
MSDN~\cite{chen2022msdn} & CVPR'22 & $\checkmark$ & PSVMA+~\cite{psvma+} & TPAMI'25 & $\checkmark$ \\
\bottomrule
\end{tabular}

\vspace{3pt}
\begin{minipage}{\columnwidth}
\scriptsize\raggedright
Test, $\checkmark$: test-set $H$ selects an epoch (of the model or of its internal classifier) or a reported epoch-wise result; ---: no such selection identified. $^{*}$ICIS selects its base classifier on seen-class test accuracy instead. $^{\ddagger}$Further test-based choices: ZeroDiff picks between synthetic-feature variants, and SVIP among 200 calibration offsets, on test $H$. The audited releases are not the same set as the 22 methods we run. \Supsec{app:audit} gives per-release notes.
\end{minipage}
\end{table}

\section{Related Work}\label{sec:related}

\subsection{GZSL Methods and Benchmark Splits}

Early visual ZSL methods used attribute-based transfer, where a shared, human-defined attribute space allows a classifier trained on seen classes to recognize unseen ones~\cite{lampert2013attribute}. GZSL extends this setting by requiring a single model to recognize both seen and unseen classes at test time. This makes the task more realistic and much more difficult, because classifiers are strongly biased toward seen classes~\cite{pourpanah2022review,chao2016empirical}.

GZSL methods are commonly grouped into two broad families~\cite{pourpanah2022review}. Both use class semantic descriptions, often attribute vectors, but differ in how they connect these descriptions to visual features. \emph{Embedding-based} methods learn visual--semantic mappings and classify images by their compatibility with class embeddings. Recent approaches learn attribute-localizing representations and attention over local regions, as in APN~\cite{xu2020apn}, DAZLE~\cite{huynh2020dazle} and MSDN~\cite{chen2022msdn}, or transformer-based visual--semantic interaction, as in TransZero~\cite{chen2022transzero}, PSVMA~\cite{liu2023psvma}, ZSLViT~\cite{chen2024zslvit}, and M3R++~\cite{wang2026m3rpp}, as well as dual-expert distillation in DEDN~\cite{dedn}, domain-wise prototype induction in DPIN~\cite{ren2026prototype}, and state-space modeling in ZeroMamba~\cite{hou2025zeromamba}. \emph{Generative} methods synthesize representations for unseen classes from semantic descriptions and train a supervised classifier in the resulting feature space. f-CLSWGAN~\cite{fclswgan} and tf-VAEGAN~\cite{narayan2020tfvaegan} synthesize visual features; CADA-VAE~\cite{schonfeld2019cadavae} instead samples features in a shared latent space learned by aligned visual and semantic encoders. CE-GZSL~\cite{han2021cegzsl} combines generation with contrastive embedding, FREE~\cite{chen2021free} refines visual features within a generative model, DGZ~\cite{chen2023deconstructed} deconstructs generative alignment into proxy representations, and ZeroDiff~\cite{ye2025zerodiff} incorporates diffusion mechanisms into feature generation (extended to generative test-time adaptation in ZeroDiff++~\cite{ye2026zerodiff++}). Our evaluation includes both families under common class-role assignments.

The benchmark of Xian \textit{et al.}~\cite{xian18ugly} established a common foundation for visual ZSL by standardizing frozen 2048-d ImageNet-1K ResNet-101 features and introducing the PS to exclude overlapping ImageNet-1K categories from unseen test classes. While Xian \textit{et al.}\ compared the SS and PS in conventional ZSL, several developments motivate revisiting this setup for contemporary GZSL. First, GZSL itself was evaluated only on the PS, and the SS and PS differ in which classes are unseen rather than only in ImageNet-1K overlap, so their score gap cannot be attributed to pretraining alone. Second, current methods differ substantially in design from the early attribute- and embedding-based models in that study and reach much higher accuracy on the same benchmarks, while newer encoders such as CLIP and DINOv2~\cite{CLIP,dinov2} go beyond ImageNet-1K pretraining. We therefore test the overlap question directly under GZSL as classes rotate between seen and unseen roles. Third, the PS provides disjoint validation classes for ZSL, whereas selecting models by GZSL harmonic mean also requires held-out seen-class images; we build this joint validation problem explicitly within each outer fold.

Rossi \textit{et al.}~\cite{rossi2024generalizability} studied how ZSL performance depends on class partitions and semantic attributes, using random splits and stress tests across coarse- and fine-grained datasets with three generative models: f-CLSWGAN, tf-VAEGAN and FREE. Their class-proportion experiment fixes the number of unseen classes at 5 for AWA, 25 for CUB and 36 for SUN while increasing the number of seen classes. This examines the effect of more seen classes, but does not rotate every class through both roles. Their experimental setup reports the epoch with the highest evaluated $H$, rather than a separately validated epoch. We vary which classes are unseen and how many are scored across 22 GZSL methods spanning both families, with selection kept apart from evaluation.

\subsection{Cross-Validation and Model Selection}

Cross-validation is widely used for model selection and out-of-sample performance assessment~\cite{stone1974cross,kohavi1995study,arlot2010survey}. Reusing the selection criterion to report performance can introduce optimistic bias; nesting selection within each outer training split avoids this reuse~\cite{cawley2010over,varma2006bias}. Beyond GZSL, benchmark audits have similarly shown that test-set distribution shifts can move absolute accuracy~\cite{recht2019imagenet} and unvalidated model selection in metric learning can inflate apparent progress and alter rankings~\cite{musgrave2020metric}. Cross-validation remains rare in visual (G)ZSL, where folds must be built over classes rather than images. Three precedents build splits over training classes. Chao \textit{et al.}~\cite{chao2016empirical} use five class-disjoint folds within the training classes, holding out images of pseudo-seen classes and a separate group of pseudo-unseen classes. They select hyperparameters by the mean area under the seen--unseen accuracy curve (AUSUC), and Le Cacheux \textit{et al.}~\cite{lecacheux2019classical} likewise select GZSL hyperparameters on class-disjoint validation splits within the seen classes. Herrera-Aranda \textit{et al.}~\cite{herrera2025semantic} use a class-stratified $k$-fold over the seen classes in inductive ZSL, so that each seen class acts as pseudo-unseen exactly once, and use the resulting accuracy to drive semantic attribute selection; the scheme is defined for ZSL only. All three simulate unseen-ness inside the seen domain and leave the official seen/unseen boundary intact as the real test. Our contribution places model selection inside an outer rotation over all benchmark classes, including the officially unseen ones, and quantifies the sensitivity of method comparisons to this class-role assignment.

\subsection{Statistical Power of Benchmarks}

Small test sets can lack the power to detect realistic differences, as shown for NLP benchmarks~\cite{card2020little}. Guidelines for statistical testing~\cite{dror2018hitchhiker} and analyses of benchmark variance~\cite{bouthillier2021accounting} address complementary sources of uncertainty. Classical tests compare classifiers across resamplings of one dataset or across several datasets~\cite{dietterich1998approximate,demsar2006statistical}, and the dependence between cross-validation folds complicates their variance estimates~\cite{nadeau2003inference,bengio2004no}. Information retrieval faced our question with query topics: small topic sets can reverse system comparisons~\cite{voorhees2002effect}. Generalizability theory projects reliability to different topic counts~\cite{bodoff2007test}, although those projections can themselves be unstable when based on few systems or topics~\cite{urbano2013measurement}. In GZSL, unseen classes play the role of topics. Per-class accuracies have equal weight, so the number of classes limits the precision of their average, and the unit to resample is the class within a dataset rather than the dataset. Rotation evaluates more classes without collecting new data.

Unlike these studies, we evaluate 22 inductive GZSL methods from both families under CS2CV, rotating every benchmark class through the unseen role while isolating checkpoint selection on nested validation. Releasing the fold definitions and per-class predictions allows us to test ImageNet-1K overlap across roles directly and to quantify pairwise method differences and their sensitivity to the scored classes.

\section{Class-Stratified Two-Level Nested Cross-Validation}\label{sec:protocol}

CS2CV evaluates every method on the same five partitions of the classes. Each class is unseen in exactly one of them, and models are chosen without using the test data. The result is an accuracy per class and method, which every later analysis reuses. This section describes how those scores are obtained.

\subsection{Problem Formulation}\label{sec:method:problem}

Let $\mathcal{C}$ be the set of classes of a dataset, with $K=|\mathcal{C}|$, and let $\mathcal{D}=\{(x_n,y_n)\}_{n=1}^{N}$ be its images, where $x_n$ is a visual representation (a frozen feature vector or a raw image, depending on the method) and $y_n\in\mathcal{C}$ its label. Every class $c$ carries a semantic descriptor $a_c\in\mathbb{R}^{d}$, typically a vector of attributes, which is the only bridge between classes that share no image. Subsets of $\mathcal{D}$ used for training, testing and validation are written $\mathcal{D}_{(\cdot)}$, $\mathcal{T}_{(\cdot)}$ and $\mathcal{V}_{(\cdot)}$, and a superscript $s$ or $u$ selects their seen or unseen part.

In GZSL, the classes are partitioned into disjoint seen and unseen sets, $\mathcal{C}=\mathcal{S}\,\dot\cup\,\mathcal{U}$. Training uses labeled images from $\mathcal{S}$, while evaluation includes images from both groups and predicts over $\mathcal{S}\cup\mathcal{U}$. Unseen-class images are excluded from training, and seen classes contribute disjoint images to training and evaluation. Let $S$ and $U$ be the mean per-class accuracy on seen and on unseen classes. Their harmonic mean,
\begin{equation}
H=\frac{2SU}{S+U},
\label{eq:H}
\end{equation}
with $H=0$ when $S+U=0$, is the standard headline metric, because it penalizes models that sacrifice one group for the other. The PS fixes one partition $\mathcal{S}_{\mathrm{orig}}\,\dot\cup\,\mathcal{U}_{\mathrm{orig}}$, trains on $\mathcal{D}_{\mathrm{orig}}$, the images of $\mathcal{S}_{\mathrm{orig}}$, and scores on $\mathcal{T}_{\mathrm{orig}}=\mathcal{T}^{s}_{\mathrm{orig}}\,\dot\cup\,\mathcal{T}^{u}_{\mathrm{orig}}$, the held-out images of the seen classes together with all images of the unseen ones.

\subsection{Outer Rotation of Class Roles}\label{sec:method:cv}

\begin{figure*}[!t]
\centering
\includegraphics[width=0.8\textwidth]{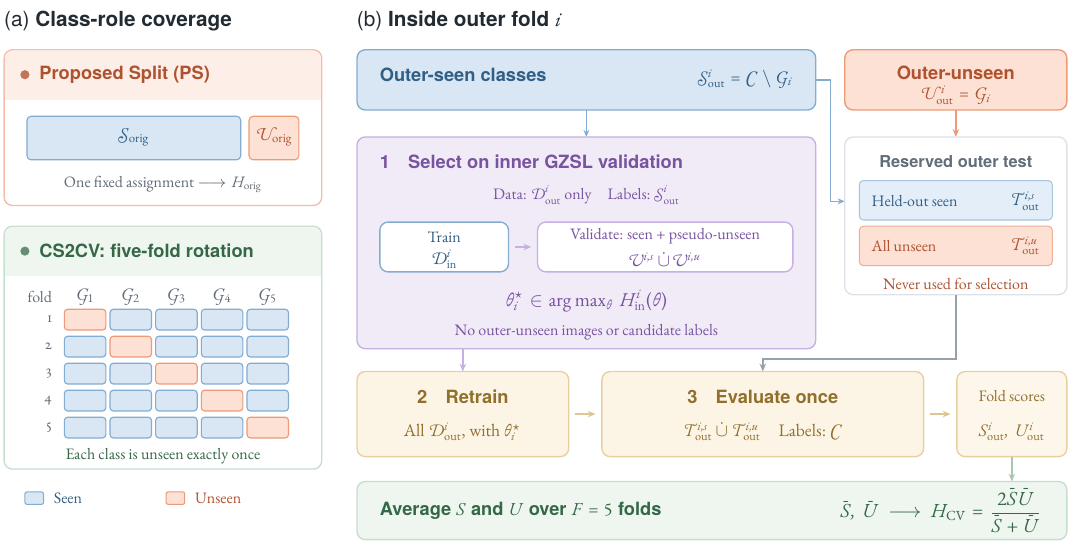}
\caption{The PS against CS2CV. (a)~The PS fixes one assignment of classes and yields a single $H_{\mathrm{orig}}$; CS2CV splits the classes into $F=5$ groups so that each class is unseen exactly once. (b)~Inside outer fold $i$, the configuration is selected on an inner GZSL validation problem built only from $\mathcal{D}^{i}_{\mathrm{out}}$, whose pseudo-unseen classes are a fraction $\rho$ of the outer-seen classes, disjoint across folds. The model is then retrained on all of $\mathcal{D}^{i}_{\mathrm{out}}$, the reserved outer test is scored once over all labels, and $S$ and $U$ are averaged over the folds to give $\Hcv$.}
\label{fig:cv_diagram}
\end{figure*}

CS2CV is a two-level protocol that rotates the assignment of classes to roles and separates model selection from the evaluation that is reported (Fig.~\ref{fig:cv_diagram}). The outer level replaces the single benchmark partition by $F$ partitions in which every class takes the unseen role exactly once. The unseen accuracy behind a comparison then rests on all $K$ classes rather than on $|\mathcal{U}_{\mathrm{orig}}|$. The inner level repeats the construction inside the training classes of each outer fold. It produces a validation set with the same seen/unseen structure as the evaluation, on which $H$ can be computed and a model chosen without consulting the outer test. Both levels are built over classes, because a role is a property of a class: what the zero-shot premise forbids is training on real images of the classes designated unseen at the corresponding level.

The $K$ classes are split into $F$ disjoint groups $\mathcal{G}_1,\dots,\mathcal{G}_F$ that cover the label set. In fold $i$, the held-out group takes the unseen role, $\mathcal{U}_{\mathrm{out}}^{i}=\mathcal{G}_i$, and the rest take the seen role, $\mathcal{S}_{\mathrm{out}}^{i}=\mathcal{C}\setminus\mathcal{G}_i$. All images of the outer-unseen classes are removed from training and form the unseen part of the outer test, $\mathcal{T}^{i,u}_{\mathrm{out}}$. For each outer-seen class, a fraction $q_{\mathrm{out}}$ of its images is held out into the seen part $\mathcal{T}^{i,s}_{\mathrm{out}}$, and the remainder forms the outer training set $\mathcal{D}_{\mathrm{out}}^{i}$. The outer test $\mathcal{T}_{\mathrm{out}}^{i}=\mathcal{T}^{i,s}_{\mathrm{out}}\,\dot\cup\,\mathcal{T}^{i,u}_{\mathrm{out}}$ therefore reproduces the seen/unseen structure of a real GZSL evaluation. Scoring a model on it over the full label space $\mathcal{C}$ yields $S_{\mathrm{out}}^{i}$, $U_{\mathrm{out}}^{i}$ and $H_{\mathrm{out}}^{i}$, our replacement for the single benchmark number.

Rotation places ImageNet-1K classes in the unseen role, which is the risk the PS was designed to avoid. Section~\ref{subsec:inflation} tests whether it inflates unseen accuracy.

\subsection{Inner Validation and Model Selection}\label{sec:method:inner}

Model selection must not see $\mathcal{T}_{\mathrm{out}}^{i}$, so it takes place one level deeper, using only $\mathcal{D}_{\mathrm{out}}^{i}$. Because the outer level already evaluates every class once, the inner level only has to provide an honest selection signal within the fold, and a single class-stratified hold-out suffices. A fraction $\rho$ of the outer-seen classes is taken as the inner unseen set $\mathcal{U}_{\mathrm{in}}^{i}\subset\mathcal{S}_{\mathrm{out}}^{i}$, and all their images in $\mathcal{D}_{\mathrm{out}}^{i}$ become the inner unseen validation set $\mathcal{V}^{i,u}$. The remaining classes $\mathcal{S}_{\mathrm{in}}^{i}=\mathcal{S}_{\mathrm{out}}^{i}\setminus\mathcal{U}_{\mathrm{in}}^{i}$ keep the seen role: a fraction $q_{\mathrm{in}}$ of their images goes to the inner seen validation set $\mathcal{V}^{i,s}$, and the rest forms the inner training set $\mathcal{D}_{\mathrm{in}}^{i}$. The three parts exhaust the outer training set, and the inner problem predicts only over the classes in it:
\begin{equation}
\mathcal{D}_{\mathrm{out}}^{i}=\mathcal{D}_{\mathrm{in}}^{i}\,\dot\cup\,\mathcal{V}^{i,s}\,\dot\cup\,\mathcal{V}^{i,u},
\qquad
\mathcal{C}_{\mathrm{in}}^{i}=\mathcal{S}_{\mathrm{in}}^{i}\cup\mathcal{U}_{\mathrm{in}}^{i}=\mathcal{S}_{\mathrm{out}}^{i}.
\label{eq:inner}
\end{equation}
Nothing used for selection comes from the outer test, and the outer-unseen classes are not even candidate labels during validation. The inner unseen sets are disjoint across folds, $\mathcal{U}_{\mathrm{in}}^{i}\cap\mathcal{U}_{\mathrm{in}}^{j}=\varnothing$ for $i\neq j$, which prevents the same classes from driving the selection of every fold. Training on $\mathcal{D}_{\mathrm{in}}^{i}$ and scoring on $\mathcal{V}^{i}=\mathcal{V}^{i,s}\,\dot\cup\,\mathcal{V}^{i,u}$ gives a complete GZSL problem again, with $S_{\mathrm{in}}^{i}$, $U_{\mathrm{in}}^{i}$ and $H_{\mathrm{in}}^{i}$.

We choose the configuration that maximizes validation $H$,
\begin{equation}
\theta_i^{\star}\in\arg\max_{\theta}\,H_{\mathrm{in}}^{i}(\theta),
\label{eq:selection}
\end{equation}
where $\theta$ can collect any model or hyperparameter choice; in our benchmark we fix published hyperparameters and select checkpoints (both the model and classifier epochs where present). We then retrain on the whole outer training set $\mathcal{D}_{\mathrm{out}}^{i}$ and report the outer result at $\theta_i^{\star}$, so only the decision is transferred between the two trainings. Running one method on one dataset therefore costs $F$ inner and $F$ outer trainings, plus a single run on the PS when used as a reference.

\subsection{Aggregation}\label{sec:method:aggregation}

The $F$ folds are aggregated by averaging both accuracies across folds and recomposing the harmonic mean from the two fold averages,
\begin{equation}
\bar{S}=\frac{1}{F}\sum_{i=1}^{F}S_{\mathrm{out}}^{i},
\quad
\bar{U}=\frac{1}{F}\sum_{i=1}^{F}U_{\mathrm{out}}^{i},
\quad
\Hcv=\frac{2\bar{S}\bar{U}}{\bar{S}+\bar{U}},
\label{eq:aggregation}
\end{equation}
again with $\Hcv=0$ when the denominator vanishes. This computes $\Hcv$ from the overall seen and unseen averages rather than averaging the per-fold harmonic means. We also report the standard deviation of the per-fold $H$ as a summary of dispersion across the observed folds. These folds are not independent repetitions~\cite{nadeau2003inference,bengio2004no}, and their dispersion alone does not establish whether one method outperforms another. Section~\ref{sec:analysis} isolates the part that can reorder methods.

\section{Statistical Analysis of Method Comparisons}\label{sec:analysis}

This section describes how methods are compared with the per-class accuracies using paired differences and simultaneous bands, how sensitive these comparisons are to the scored classes, and what limits their resolution.

\subsection{Paired Differences and Simultaneous Bands}\label{subsec:paired}

Ordering methods by $\Hcv$ is not enough to conclude that one is better than another. A method's dispersion across folds or classes mixes the difficulty shared by all methods with the difference between methods, and therefore overstates how uncertain a comparison is. On the unseen classes of our benchmarks, a class effect shared by all methods accounts for 51--57\% of the variation left after removing the method effects (\supsec{app:shared_class}). Subtracting two methods evaluated on the same classes cancels this shared component. Preserving between-method covariance on the shared classes narrows pairwise bootstrap standard errors by 35\%, 43\%, and 41\% on average on AWA2, CUB, and SUN compared with treating the methods' scores as independent (\supsec{app:shared_class}). We therefore analyze the paired difference of two methods $m$ and $m'$ as
\begin{equation}
\Delta_{mm'}=\Hcv^{m}-\Hcv^{m'}.
\label{eq:delta}
\end{equation}
What remains is the method $\times$ class interaction: methods succeed on different classes. Averaged over $n$ unseen classes, these disagreements leave a standard error that shrinks roughly as $1/\sqrt{n}$. More test images per class reduce only the sampling noise within each class.

To assess how sensitive a difference is to which classes from the benchmark are scored, we resample the evaluated classes. Within each outer-unseen group $\mathcal{G}_i$, we draw classes with replacement, keeping the group size. Each sampled class carries its five outer-test accuracies, one in the unseen role and four in the seen role, and its multiplicity weights it in every fold, identically for every method. This keeps each class's observations across roles together and preserves the pairing. For each replicate, we recompute the weighted $S^i$ and $U^i$, average them across folds, recompose each method's $H$ and compute every pairwise difference. The resampled quantity is thus the observed aggregate difference.

We interpret all pairwise bands within a dataset simultaneously, so each band must hold jointly with the others and not only on its own. We obtain this by widening all bands with a common multiplier~\cite{westfall1993resampling}. Let $s_{mm'}$ be the bootstrap standard deviation of $\Delta_{mm'}$, and $q_{.95}$ the 95th percentile, over replicates $b$, of
\begin{equation}
\max_{m<m'}\left|\frac{\Delta_{mm'}^{*(b)}-\Delta_{mm'}}{s_{mm'}}\right|.
\label{eq:maxt}
\end{equation}
The band for pair $(m,m')$ is $\Delta_{mm'}\pm q_{.95}\,s_{mm'}$. We call a comparison \emph{resolved} when its band excludes zero, which supports an advantage under this analysis. A band that contains zero leaves the comparison unresolved; it does not show that the methods are equivalent. The bands are approximate and conditional on the fitted models and observed partition, so they do not capture variation from retraining or new partitions.

\subsection{Sensitivity to the Scored Classes}\label{subsec:method_sensitivity}

If the number of classes limits resolution, comparisons should become more consistent as more classes are scored. We test this by recomputing the evaluation on subsets of the unseen classes. Models, predictions and validation-selected configurations stay fixed, and the evaluation with all classes and five folds is the reference. Each class mask retains a uniformly sampled subset $\mathcal{R}_i\subseteq\mathcal{U}_{\mathrm{out}}^{i}$ in every fold, without replacement, drawn independently across folds but shared by all methods. For method $m$ we compute
\begin{equation}
U_m^i(\mathcal{R}_i)=\frac{1}{|\mathcal{R}_i|}\sum_{c\in\mathcal{R}_i}\acc_m^i(c),
\label{eq:mask}
\end{equation}
where $\acc_m^i(c)$ is the fixed outer-test accuracy of method $m$ on class $c$. We keep $S_m^i$ unchanged, average the new unseen accuracies across folds and recompose $H$. Excluded classes remain candidate labels; only their contribution to the unseen average is removed. Relative to the full evaluation, we record how often a mask changes the leader. When about half of the unseen classes are retained, we also identify which pairs reverse their order in at least one mask and whether their original bands excluded zero, without recomputing the bands. Observing no change in any sampled mask does not establish that a change is impossible.

To test whether rankings become more consistent as more unseen classes are scored, we compute agreement between two distinct outer folds. We repeatedly draw two different folds $i\neq j$ and, independently in each, a subset of $n$ unseen classes. We rank the 10 best PS methods by the resulting per-fold $H$ in each fold. Agreement is the share of method pairs that both rankings put in the same order, averaged over all draws for each $n$. Unrelated rankings give 50\% agreement. 

To assess whether aggregating the five outer folds narrows the bands and changes which pairwise comparisons are resolved, we apply the paired analysis of Section~\ref{subsec:paired} to each outer fold separately and compare the results with those from the five-fold aggregate. For each fold, its unseen classes are resampled within the fold and its seen classes within the other four groups, and the single-fold and five-fold analyses share the same bootstrap replicates and the same pairs.

\subsection{What Limits Resolution: Class-Choice Share and Image Sampling}\label{subsec:limits}

Not all variation across folds can change a ranking. A fold with harder unseen classes can lower $H$ for every method. Any drop shared equally by all methods leaves their order intact, but differences in how much each method drops can change it. To separate the shared fold effect from these method-specific deviations, we write the per-fold $H$ of each of the 10 best PS methods as
\begin{equation}
H_m^i=\mu+\alpha_m+\phi_i+r_{mi},
\label{eq:fold_decomposition}
\end{equation}
where $\mu$ is the overall mean, $\alpha_m$ the average advantage of method $m$ over the others, $\phi_i$ the effect of fold $i$ shared by all methods, and $r_{mi}$ the remainder: how much better or worse method $m$ performs on fold $i$ than its average advantage predicts. The shared term $\phi_i$ cancels when methods are compared within a fold. Differences between methods in a single fold therefore have two components: differences in average performance across folds, i.e., stable advantages, with variance $\sigma_m^2$, and method-specific deviations within that fold, with variance $\sigma_{mf}^2$. We call the share of the second the \emph{class-choice share},
\begin{equation}
\lambda=\frac{\sigma^2_{mf}}{\sigma^2_{m}+\sigma^2_{mf}}.
\label{eq:class_share}
\end{equation}
A value near 0 means that every fold orders methods by the same stable advantages; a value near 1 means that a single-fold ranking mainly reflects which classes happen to be unseen. Its complement, $1-\lambda$, is a single-measure consistency reliability coefficient~\cite{shrout1979intraclass,brennan2001generalizability}. Averaging several folds shrinks the fold-specific deviations, which is how rotation stabilizes the ranking. With one training run per fold, $r_{mi}$ also includes training noise.

Methods also disagree class by class: one method does better on some classes, another on others. Part of this method $\times$ class disagreement could come from the finite number of test images rather than from the classes themselves, because an accuracy measured on few images is noisy, and noise alone makes methods disagree. We bound this part with the binomial variance of an accuracy. For an unseen class with $N_c$ test images, on which the 10 methods have mean accuracy $p_c$, the sampling variance of the accuracy difference between two methods is, on average over method pairs, at most $2p_c(1-p_c)/N_c$. The bound assumes that the errors of two methods on the same images are not negatively correlated. Dividing it by the observed variance of the method $\times$ class interaction gives an upper bound on the share of that disagreement that image sampling can explain; \supsec{app:variance_components} gives the estimators and derivations.

\section{Experimental Setup}\label{sec:setup}

\subsubsection{Datasets and Partitions}
We use the three standard GZSL benchmarks with their class attributes: AWA2~\cite{xian18ugly} (37,322 images, 50 animal classes, 85 attributes), CUB~\cite{wah2011cub} (11,788 images, 200 bird species, 312 attributes) and SUN~\cite{patterson2012sun} (14,340 images, 717 scene classes, 102 attributes). CS2CV is instantiated with $F=5$ outer folds, $q_{\mathrm{out}}=q_{\mathrm{in}}=0.2$ and $\rho=0.2$. Each outer fold then has 10 unseen classes on AWA2, 40 on CUB and 143--144 on SUN, against 10, 50 and 72 in the PS, and its inner problem holds out 8, 32 and 115 of the seen classes as inner unseen. Using $F=5$ across all three benchmarks gives an exhaustive 80/20 class rotation at a uniform cost of 10 trainings per method and dataset (matching AWA2's PS ratio, whereas matching SUN's 90/10 ratio would require $F=10$ and double the training budget). Across the five folds every class is unseen once, and the inner unseen sets cover 40, 160 and 575 distinct classes. All methods use the same partition of each dataset. \Suptab{tab:folds} gives the class and image counts of every fold.

\subsubsection{Methods}
We evaluate 22 inductive GZSL methods. We use the authors' implementations and dataset-specific configurations as the starting point. Repository adaptations, missing configuration choices and our inductive adaptation of f-VAEGAN-D2~\cite{fvaegan} are documented in \supsec{app:panels} and in the released code. We do not conduct an additional hyperparameter search for CS2CV. We select the model epoch by maximizing inner-validation $H$; for methods with an internal classifier, both the model and the classifier epochs are selected on that validation set. As a reference, our PS runs report the maximum test $H$ over the available epoch candidates, including the classifier epoch where applicable, as most releases do. This test-selected reference is kept distinct from the validation-selected CS2CV results. To isolate selection, we also re-select every CS2CV run on its outer test among the same stored candidates, keeping training fixed. OntoZSL requires ontology-based class embeddings, which its release provides for AWA2 but not for CUB or SUN~\cite{geng2021ontozsl}, so the comparisons cover 22 methods on AWA2 and 21 on CUB and SUN.

\subsubsection{Comparison Panels}
Four panels of methods recur in the analyses. Rankings, paired bands and class masks use \emph{all available methods}. Fold agreement, the class-choice share and the image-sampling bound use the \emph{10 best PS methods} of each dataset. The one-fold-versus-five comparison and the counts of resolved pairs among leaders use the \emph{five leaders}, the five best methods by $\Hcv$, which are held fixed across folds. Analyses of seen-to-unseen accuracy drops (role penalties) and of ImageNet-1K synset overlap (contrasting overlapping classes, \emph{IN}, against the rest, \emph{OUT}; Section~\ref{subsec:inflation}) target methods with non-collapsed performance in both roles ($S,U\geq 0.20$ on the PS); this leaves 20 methods on AWA2, 21 on CUB and 20 on SUN. \Supsec{app:panels} lists each panel's members.

\subsubsection{Statistical Settings}
Paired comparisons use 10,000 class-bootstrap replicates and simultaneous 95\% bands. Class masks use all five folds but retain only a subset of unseen classes in each fold, with 5,000 masks per retained size. We retain 10\%, 20\%, 25\%, 50\%, 75\%, 90\% and 100\% of each fold's unseen classes, rounding counts upwards, and also fixed counts of 1, 2, 5, 8, 10, 20, 40, 80 and 120 classes per fold, using only counts that fit in every fold of the dataset. Agreement averages 4,000 draws of fold pairs per class count, and we also compare every pair of disjoint two-fold aggregates. The single-fold and five-fold bands, the pairwise map and the class-mask checks share one bootstrap realization. We compare PS and CS2CV rankings with Kendall's $\tau_b$ and the number of methods whose position changes. In total, the 64 method--dataset combinations require 704 training runs: five inner, five outer and one PS run each.

\section{Results}\label{sec:results}

\subsection{Do Rankings Survive Rotation and Validation-Based Selection?}\label{subsec:comparison}

We first ask whether the order in which the literature places the methods survives CS2CV. For each dataset, we rank the methods by $H$ on the PS, at the epoch with the highest test $H$, and by $\Hcv$, with every epoch chosen on the inner validation set. Concordance is computed dataset by dataset over the methods available in each. Table~\ref{tab:ranking_H} gives the scores, and \supfig{fig:rank_shift} plots the change in position of every method. This comparison shows the effect of switching protocols as a whole: PS and CS2CV differ in class assignments, training sets, and epoch selection. To isolate epoch selection, we compare validation-based and test-based selection on the same CS2CV folds and trained models.

\begin{table*}[!t]
\centering
\caption{$H$ (\%) on the PS With the Epoch Selected on Test, and Under CS2CV With Every Epoch Selected on Validation}
\label{tab:ranking_H}
\footnotesize
\setlength{\tabcolsep}{6pt}
\begin{tabular}{@{}l rrr rrr rrr@{}}
\toprule
 & \multicolumn{3}{c}{AWA2} & \multicolumn{3}{c}{CUB} & \multicolumn{3}{c}{SUN} \\
\cmidrule(lr){2-4}\cmidrule(lr){5-7}\cmidrule(lr){8-10}
Method & PS & CS2CV & $\Delta$ & PS & CS2CV & $\Delta$ & PS & CS2CV & $\Delta$ \\
\midrule
ZeroMamba     & 72.6 & 74.0\,{\scriptsize$\pm$2.3} & $+1.4$ & 72.8 & 73.4\,{\scriptsize$\pm$1.8} & $+0.6$ & 46.0 & 41.8\,{\scriptsize$\pm$0.4} & $-4.2$ \\
PSVMA         & 71.5 & 71.3\,{\scriptsize$\pm$1.5} & $-0.2$ & 72.5 & 69.5\,{\scriptsize$\pm$3.1} & $-3.0$ & 54.0 & 47.0\,{\scriptsize$\pm$0.8} & $-7.0$ \\
DEDN          & 72.0 & 74.2\,{\scriptsize$\pm$2.8} & $+2.3$ & 70.4 & 71.8\,{\scriptsize$\pm$1.3} & $+1.5$ & 42.5 & 37.4\,{\scriptsize$\pm$0.5} & $-5.1$ \\
ZSLViT        & 71.1 & 71.2\,{\scriptsize$\pm$3.7} & $+0.1$ & 68.5\rlap{$^{\dagger}$} & 69.5\,{\scriptsize$\pm$1.7} & $+1.0$ & 45.1 & 41.3\,{\scriptsize$\pm$1.5} & $-3.8$ \\
TransZero++   & 71.7 & 67.3\,{\scriptsize$\pm$2.9} & $-4.5$ & 69.9 & 69.4\,{\scriptsize$\pm$1.5} & $-0.5$ & 42.1 & 35.8\,{\scriptsize$\pm$0.8} & $-6.3$ \\
DGZ           & 73.1 & 71.6\,{\scriptsize$\pm$2.5} & $-1.5$ & 68.7 & 69.2\,{\scriptsize$\pm$1.3} & $+0.5$ & 41.3 & 33.0\,{\scriptsize$\pm$0.4} & $-8.3$ \\
PSVMA+        & 59.2\rlap{$^{\dagger}$} & 69.9\,{\scriptsize$\pm$7.9} & $+10.7$ & 73.9 & 75.5\,{\scriptsize$\pm$2.8} & $+1.5$ & 52.0 & 45.4\,{\scriptsize$\pm$1.0} & $-6.6$ \\
ZeroDiff$^{\ddagger}$ & 71.8 & 72.6\,{\scriptsize$\pm$5.1} & $+0.8$ & 72.2 & 72.7\,{\scriptsize$\pm$1.2} & $+0.6$ & 39.5 & 35.4\,{\scriptsize$\pm$1.1} & $-4.1$ \\
MSDN          & 67.6 & 70.0\,{\scriptsize$\pm$0.8} & $+2.4$ & 68.0 & 68.8\,{\scriptsize$\pm$1.7} & $+0.9$ & 41.7 & 36.0\,{\scriptsize$\pm$0.9} & $-5.7$ \\
TransZero     & 69.5 & 69.8\,{\scriptsize$\pm$3.5} & $+0.3$ & 68.0 & 68.3\,{\scriptsize$\pm$1.5} & $+0.3$ & 39.8 & 33.3\,{\scriptsize$\pm$0.5} & $-6.5$ \\
tf-VAEGAN     & 65.8 & 66.4\,{\scriptsize$\pm$2.1} & $+0.6$ & 57.6 & 59.6\,{\scriptsize$\pm$1.2} & $+1.9$ & 42.7 & 35.5\,{\scriptsize$\pm$0.9} & $-7.2$ \\
HSVA          & 65.5 & 66.2\,{\scriptsize$\pm$4.8} & $+0.7$ & 55.1 & 56.1\,{\scriptsize$\pm$1.6} & $+1.0$ & 43.2 & 37.2\,{\scriptsize$\pm$0.6} & $-6.0$ \\
FREE          & 65.0 & 65.2\,{\scriptsize$\pm$4.0} & $+0.3$ & 57.3 & 59.1\,{\scriptsize$\pm$1.8} & $+1.8$ & 41.3 & 36.0\,{\scriptsize$\pm$0.6} & $-5.3$ \\
DAZLE         & 66.0 & 69.8\,{\scriptsize$\pm$3.2} & $+3.8$ & 58.2 & 61.3\,{\scriptsize$\pm$1.9} & $+3.0$ & 33.7 & 28.8\,{\scriptsize$\pm$0.8} & $-4.8$ \\
CE-GZSL       & 30.9\rlap{$^{\dagger}$} & 33.7\,{\scriptsize$\pm$6.9} & $+2.9$ & 63.1 & 63.2\,{\scriptsize$\pm$0.6} & $+0.1$ & 40.0 & 32.0\,{\scriptsize$\pm$1.0} & $-7.9$ \\
APN           & 62.5 & 67.7\,{\scriptsize$\pm$3.3} & $+5.2$ & 62.8 & 65.1\,{\scriptsize$\pm$1.6} & $+2.3$ & 37.0 & 33.3\,{\scriptsize$\pm$1.1} & $-3.7$ \\
Composer      & 68.2 & 67.6\,{\scriptsize$\pm$2.4} & $-0.6$ & 50.3\rlap{$^{\dagger}$} & 51.0\,{\scriptsize$\pm$1.0} & $+0.7$ & 14.4\rlap{$^{\dagger}$} & 11.0\,{\scriptsize$\pm$0.9} & $-3.4$ \\
f-CLSWGAN     & 59.8 & 59.9\,{\scriptsize$\pm$4.4} & $+0.1$ & 49.6 & 51.1\,{\scriptsize$\pm$1.7} & $+1.5$ & 39.2 & 32.3\,{\scriptsize$\pm$0.4} & $-6.9$ \\
LsrGAN        & 55.4 & 58.8\,{\scriptsize$\pm$6.7} & $+3.4$ & 46.5\rlap{$^{\dagger}$} & 47.6\,{\scriptsize$\pm$4.5} & $+1.1$ & 38.1 & 29.1\,{\scriptsize$\pm$2.9} & $-9.1$ \\
OntoZSL       & 50.5\rlap{$^{\dagger}$} & 42.6\,{\scriptsize$\pm$8.6} & $-7.9$ & --- & --- & --- & --- & --- & --- \\
f-VAEGAN-D2   & 14.4\rlap{$^{\dagger}$} & 9.3\,{\scriptsize$\pm$6.8} & $-5.1$ & 48.4\rlap{$^{\dagger}$} & 44.1\,{\scriptsize$\pm$7.8} & $-4.3$ & 39.1 & 33.6\,{\scriptsize$\pm$1.0} & $-5.5$ \\
ICIS$^{\ddagger}$ & 44.7 & 39.7\,{\scriptsize$\pm$5.5} & $-5.0$ & 40.0 & 40.1\,{\scriptsize$\pm$1.2} & $+0.1$ & 25.8 & 21.7\,{\scriptsize$\pm$1.7} & $-4.0$ \\
\midrule
Mean          & 61.3 & 61.8 & $+0.5$ & 61.6 & 62.2 & $+0.6$ & 39.9 & 34.1 & $-5.8$ \\
Median        & 65.9 & 67.6 & $+0.5$ & 63.1 & 65.1 & $+0.9$ & 41.3 & 35.4 & $-5.7$ \\
Mean $|\Delta|$   & & & $2.7$ & & & $1.3$ & & & $5.8$ \\
\midrule
$\tau_b$          & \multicolumn{3}{c}{0.766}  & \multicolumn{3}{c}{0.924} & \multicolumn{3}{c}{0.781} \\
Methods that move & \multicolumn{3}{c}{16/22}  & \multicolumn{3}{c}{14/21} & \multicolumn{3}{c}{14/21} \\
Largest move      & \multicolumn{3}{c}{9}      & \multicolumn{3}{c}{2}     & \multicolumn{3}{c}{5} \\
\bottomrule
\end{tabular}

\vspace{3pt}
\begin{minipage}{0.93\textwidth}
\scriptsize
PS values are our runs of the public implementations, not the published numbers ($^{\dagger}$differs by $>5$ points from the original paper's PS score under the same visual features; $^{\ddagger}$uses leak-free per-split GPaCo ViT-B/16 features for ZeroDiff and frozen \texttt{res101} features for ICIS instead of PS-fine-tuned features; full comparison and details in \supsec{app:panels}, \suptab{tab:published_vs_ps}). CS2CV: $\Hcv$ $\pm$ SD of the per-fold $H$ across the five outer folds. $\Delta=\Hcv-H_{\mathrm{PS}}$, in points. Rows are ordered by mean PS rank across the datasets. ---: no comparable run. Bottom rows: mean and median over methods, mean of $|\Delta|$, Kendall's $\tau_b$ between the two rankings, methods whose position changes, and largest change in position. Differences $\Delta$, untied ranks and $\tau_b$ are computed before rounding.
\end{minipage}
\end{table*}

Rankings change under CS2CV, although their overall order remains similar. CUB has the highest concordance ($\tau_b=0.924$), compared with 0.766 on AWA2 and 0.781 on SUN. Sixteen methods change position on AWA2 and 14 on CUB and SUN. On CUB, no method moves more than two places and the top two remain unchanged. On AWA2, DGZ falls from first to fourth while DEDN rises from third to first, and the largest movement is nine places. On SUN, the top four remain in the same order, while the largest movement is five places.

Despite selection on the PS test set, PS scores are not always higher. The mean change $\Hcv-H_{\mathrm{PS}}$ is $+0.5$ points on AWA2 and $+0.6$ on CUB, but $-5.8$ on SUN, where all 21 methods score lower under CS2CV. These differences cannot be attributed to epoch selection alone, because PS and CS2CV also differ in their class-to-role assignments and training sets. On SUN, for instance, each outer fold has twice as many unseen classes as the PS (143--144 against 72), all of them candidate labels, which is consistent with the lower scores. Selection on the test set favors the selected score among the candidates evaluated on that test; it does not guarantee a higher score than evaluation under a different protocol.

\subsubsection{Isolating Selection}
To measure the selection rule alone, we keep the CS2CV folds and trained models fixed and change only how checkpoints are chosen (\suptab{tab:controlled_selection}). Selecting on the outer test instead of the inner validation raises $H$ by 2.8, 1.7 and 1.3 points per fold on average on AWA2, CUB and SUN. This gain is uneven across methods: among AWA2's five leaders, ZeroDiff gains $+3.0$ points ($1{,}525$ generator-by-classifier candidates per fold) and DGZ $+2.7$ ($24{,}000$), versus $+0.2$ for ZeroMamba ($100$ epochs; ZeroDiff minus ZeroMamba conditional class-bootstrap difference $+2.74$ points, unadjusted 95\% CI $[+0.80,\,+4.93]$, while the 10-pair simultaneous band $[-0.09,\,+5.57]$ narrowly includes zero), while larger gains reach $+4.8$ among the 10 best PS methods (TransZero++, $201$ epochs) and $+9.5$ overall (OntoZSL, $5{,}000$ candidates). In the observed point-estimate ordering, this uneven inflation reverses three of the 10 leader pairs on AWA2 (Fig.~\ref{fig:thesis}(c)) and erases DEDN's 1.69-point validation-selected margin over ZeroDiff (none of which is resolved under simultaneous bands below). On CUB one leader pair reverses; on SUN none reverses. Where leaders are close, test-based selection can reshape the leaderboard. From here on, all results use validation-selected scores.

The numerical ranking thus depends on both the classes and the selection rule. A change in position, however, does not show which differences between methods are supported. We examine those differences next.

\subsection{Which Differences Are Supported?}\label{subsec:pairwise_results}

The comparison between the first and second methods shows why numerical order is not enough (Table~\ref{tab:pairwise}). On AWA2, DEDN leads ZeroMamba by 0.27 points, but the simultaneous band spans $[-5.67, 6.20]$. On CUB, PSVMA+ leads ZeroMamba by 2.03 points, with a band of $[-1.31, 5.37]$. On SUN, PSVMA leads PSVMA+ by 1.55 points, with a band of $[0.33, 2.77]$. Only this last comparison is resolved.

\begin{table*}[!t]
\centering
\caption{Paired Comparisons With Approximate Simultaneous 95\% Bands, in Points}
\label{tab:pairwise}
\footnotesize
\setlength{\tabcolsep}{2.5pt}
\resizebox{\textwidth}{!}{%
\begin{tabular}{@{}l lrc c ccccc c@{}}
\toprule
 & \multicolumn{3}{c}{First and second methods by $\Hcv$} & & \multicolumn{5}{c}{Ten pairs of the five leaders} & All pairs \\
\cmidrule(lr){2-4}\cmidrule(lr){6-10}\cmidrule(l){11-11}
Dataset & Pair & Diff. & 95\% band & \shortstack{Unseen\\per fold} & \shortstack{Resolved\\in each fold} & \shortstack{Resolved,\\five folds} & \shortstack{SE,\\one fold} & \shortstack{SE,\\five folds} & Narrowing & Resolved \\
\midrule
AWA2 & DEDN $-$ ZeroMamba & $+0.27$ & $[-5.67,\,+6.20]$ & 10 & 0, 0, 0, 0, 0 & 0/10 & 4.6 & 2.1 & 55\% & 107/231 \\
CUB & PSVMA+ $-$ ZeroMamba & $+2.03$ & $[-1.31,\,+5.37]$ & 40 & 1, 1, 2, 1, 0 & 2/10 & 2.1 & 1.0 & 53\% & 172/210 \\
SUN & PSVMA $-$ PSVMA+ & $+1.55$ & $[+0.33,\,+2.77]$ & 143--144 & 7, 6, 7, 8, 5 & 9/10 & 1.0 & 0.6 & 43\% & 172/210 \\
\bottomrule
\end{tabular}}

\vspace{3pt}
\begin{minipage}{0.93\textwidth}
\scriptsize
Middle block: the paired analysis is repeated on each outer fold alone and on the five-fold aggregate, with the same five leaders and the same bootstrap replicates. SE: \emph{median} standard error of a difference across the 10 pairs. Narrowing: reduction of the \emph{mean} band width (rather than the median SE) from one fold to five. Differences and bands are computed before rounding. Last column: pairs resolved among all methods, 22 on AWA2 and 21 on CUB and SUN. All bands are simultaneous over the full family of pairs of each dataset, including those of the five leaders.
\end{minipage}
\end{table*}

\begin{figure*}[!t]
\centering
\includegraphics[width=0.97\textwidth]{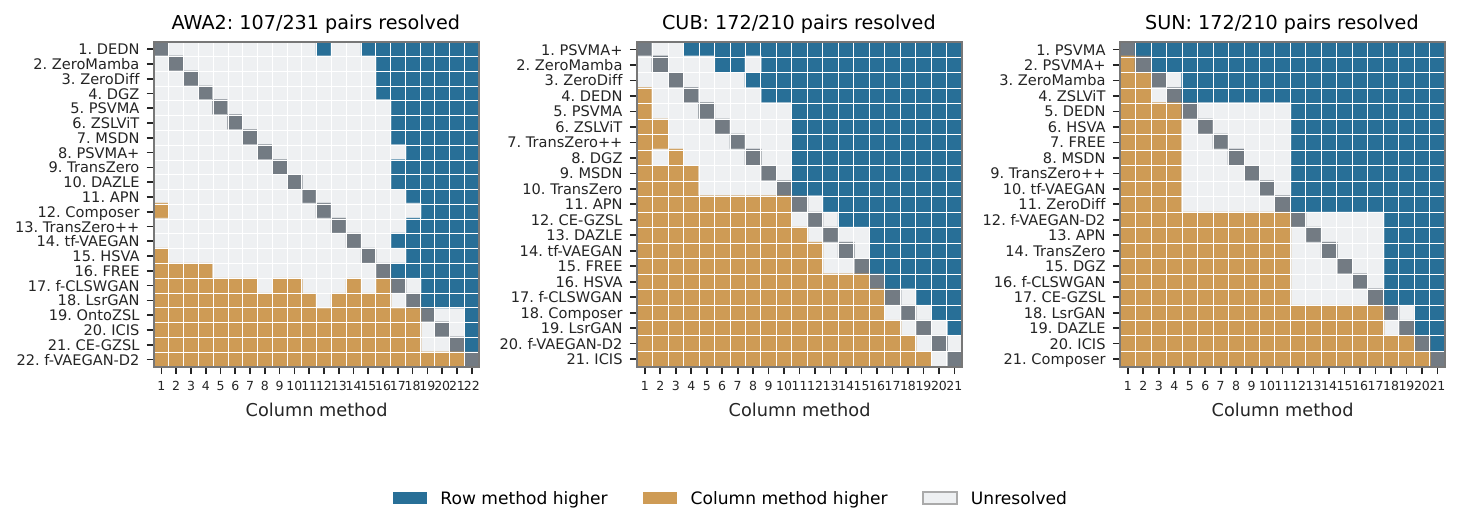}
\caption{Pairwise comparisons for 22 methods on AWA2 and 21 on CUB and SUN, ordered by observed $\Hcv$. Blue indicates that the row method is higher with a simultaneous band excluding zero, and orange the reverse. Light gray denotes an unresolved comparison, and dark gray the diagonal. Bands use the same bootstrap realization as Table~\ref{tab:pairwise}.}
\label{fig:pairwise_map}
\end{figure*}

The full pairwise map shows that resolution depends on the methods compared (Fig.~\ref{fig:pairwise_map}). Among the 10 pairs of the five leaders, none is resolved on AWA2, two on CUB and nine on SUN. On AWA2, even unadjusted 95\% intervals resolve no pair ($|\Delta_{mm'}|/s_{mm'}\leq 1.65<1.96$), and choosing the five leaders by PS $H$ instead gives the same five-fold counts (0/10, 2/10 and 9/10). Overall, 107 of 231, 172 of 210 and 172 of 210 pairs are resolved on AWA2, CUB and SUN, but these counts include methods far apart in the ranking. Below, resolution among the leaders refers to the count for the five leaders. The bands are consistent with how the ranking responds to the classes scored. When about half of the unseen classes are removed, every resolved pair keeps its order in all 5,000 masks on AWA2 and SUN. On CUB, one of the 172 resolved pairs, PSVMA $-$ APN, whose band barely excludes zero, reverses in a single mask. Unresolved pairs behave differently: 116 of 124 reverse in at least one mask on AWA2, 30 of 38 on CUB and 24 of 38 on SUN (\suptab{tab:sensitivity_reversals}).

\subsubsection{One Fold Against Five}
A single fold is a split of the same kind as the PS, so repeating the paired analysis on each fold alone shows what rotation adds (Table~\ref{tab:pairwise}, middle block). On AWA2, a fold scores 10 unseen classes, as the PS does. The median standard error of a difference between two leaders is then 4.6 points, three times their median gap of 1.6, and no fold resolves any of these comparisons. Aggregating the five folds narrows the bands by 55\% on AWA2, 53\% on CUB and 43\% on SUN. This narrowing is expected, because the aggregate scores five times as many unseen classes as a single fold; it is smaller on SUN because there the seen classes carry about half of the single-fold variance, and each class is seen in four of the five folds (\suptab{tab:seen_unseen}). The answer, however, also becomes stable. Single folds resolve five to eight SUN pairs and zero to two CUB pairs, depending on the fold, whereas the aggregate resolves nine and two. Every pair resolved in the aggregate is also resolved in at least one fold: rotation yields one stable answer where single folds disagree, rather than new differences.

Resolution among the leaders is therefore high on SUN, partial on CUB and absent on AWA2, even with rotation. The next subsection asks what sets this limit.

\subsection{What Limits Resolution?}\label{subsec:sensitivity_results}

We hypothesize that the resolution of a comparison is set by the number of unseen classes behind it and by how far apart the leading methods are. We test this by changing the number of scored classes, keeping splits, models and predictions fixed.

\subsubsection{Agreement Between Folds}
For Fig.~\ref{fig:thesis}(b), we draw $n$ unseen classes at random in each of two different folds and rank the 10 best PS methods in each. Agreement rises with $n$ in all three datasets. A full fold holds 10, 40 and about 143 unseen classes on AWA2, CUB and SUN. Scored on 10 classes, CUB ranks 64\% of pairs alike, the same as AWA2 with all 10 of its classes. SUN reaches 79\% with 10 classes and 90\% with all of them. What looks like a property of AWA2 is a property of scoring 10 classes.

The variance decomposition of (\ref{eq:fold_decomposition}) tells the same. On AWA2, the fold-specific deviations of the 10 best PS methods exceed their stable advantages, 2.8 against 2.0 points, so 66\% of the variance of a single-fold ranking comes from the choice of classes. The class-choice share is 34\% on CUB ($\sigma_m=2.3$, $\sigma_{mf}=1.6$) and 3\% on SUN (4.2 and 0.8). Averaging the five folds lowers these shares to about 28\%, 9\% and 1\% (\suptab{tab:decomposition}). On AWA2, the five folds have four different winners: DEDN, ZeroMamba, PSVMA+ and ZeroDiff. Across all methods, by contrast, the stable method component, $\alpha_m$, dominates in every dataset: the instability is concentrated among the leaders.

Two quantities account for the agreement curves. The first is how much leading methods disagree on individual unseen classes, measured as the standard deviation of the method $\times$ class interaction. It is 18, 16 and 15 points on AWA2, CUB and SUN, so it is similar across datasets. The second is the spread of these 10 methods, which does differ: the unadjusted sample standard deviation of their aggregate $\Hcv$ (before subtracting the fold-interaction component $\sigma_{mf}$) is 2.4 points on AWA2 and CUB, against 4.3 on SUN. With similar disagreement and the same spread, AWA2 and CUB reach the same agreement at the same $n$, and the wider spread of SUN keeps it ahead.

The number of test images does not explain these curves. Unseen classes have a median of 728 test images on AWA2 and about 60 on CUB, yet both datasets reach the same agreement with 10 classes. The bound of Section~\ref{subsec:limits} makes this precise: on AWA2, image sampling can explain at most 1\% of the method $\times$ class interaction, so the ranking of a fold rests on its 10 classes, not on its roughly 7,500 unseen images. The bound rises to 11\% on CUB and 48\% on SUN, whose classes have about 60 and 20 test images, so on SUN image sampling may account for up to half of this interaction.

Class relations also change unseen accuracy across folds. On AWA2, a class that is unseen in the same fold as its most similar class reaches an unseen accuracy of 0.31, against 0.63 when that class is seen (\supsec{app:twins}). With only 10 classes per fold, a single such pair weighs more on the ranking. Paired differences cancel these effects to the extent that methods share them.

\begin{figure}[!t]
\centering
\includegraphics[width=0.6\textwidth]{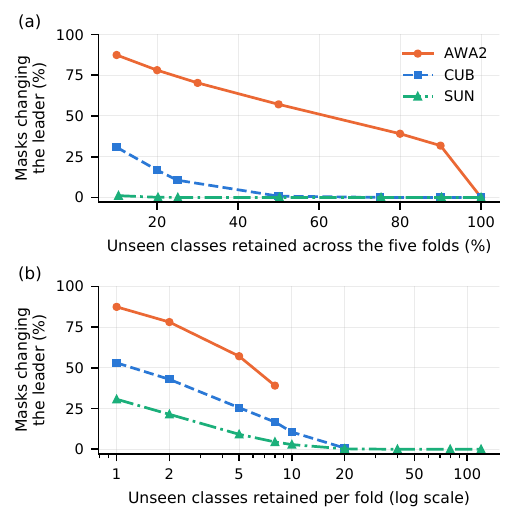}
\caption{Percentage of 5,000 common class masks per size that change the leader relative to the all-class, five-fold aggregate. (a)~Share of the unseen classes retained across the five folds. (b)~Number of unseen classes retained per fold; all-class counts are omitted. Models, configurations, candidate labels and $S$ remain fixed, and the leader is that of all available methods.}
\label{fig:sensitivity_leader}
\end{figure}

\subsubsection{The Leader}
The identity of the leader is more fragile than the order of a typical pair, because it hinges on a single gap (Fig.~\ref{fig:sensitivity_leader}). On AWA2, where the first two methods differ by 0.27 points, excluding one unseen class per fold changes the leader in 31.8\% of the masks. With the same number of classes per fold, the leader changes more often on AWA2 than on CUB, where it is 2.03 points ahead (Fig.~\ref{fig:sensitivity_leader}(b)). With about half the unseen classes retained, the leader changes in 57.1\% of masks on AWA2, 0.8\% on CUB, and never on SUN.

\subsubsection{What Rotation Buys}
If the number of classes sets the limit, adding classes should help, and rotation adds them without new data. Two direct checks, which need no variance model, confirm this. First, we split four of the five folds into two disjoint pairs, for example folds 1--2 and 3--4. In each pair we average $S$ and $U$ over its two folds, recompose $H$ and rank the 10 best PS methods. Over all 15 such splits (\supsec{app:disjoint_two_fold}), the two resulting rankings order 71\% of method pairs alike on AWA2, against 64\% for two single folds. On CUB and SUN, agreement rises from 76\% to 79\% and from 90\% to 91\%. Each two-fold aggregate scores two fifths of the unseen classes, whereas the five-fold result scores all of them, so these checks understate what the full rotation buys. Second, the leader matches the five-fold leader more often as more folds are averaged: on AWA2, only one of the five single folds picks DEDN, against four of the five four-fold subsets (\suptab{tab:additional_fold_sensitivity}).

\subsection{Does ImageNet-1K Overlap Bias Unseen Accuracy or Rankings?}\label{subsec:inflation}

Following Xian \textit{et al.}~\cite{xian18ugly}, we define IN classes by exact WordNet synset match to ImageNet-1K (24 on AWA2, 3 on CUB, and 53 on SUN; \supsec{app:sun_imagenet}). This rule leaves as OUT broader categories exposed through finer ImageNet-1K subtypes (such as \emph{horse}/\emph{sorrel} on AWA2), and recent methods adopting broader pretraining (such as the ImageNet-21K ViT backbone in PSVMA and PSVMA+) go beyond what an ImageNet-1K split can exclude. Under rotation, every IN class is unseen in one fold; if pretraining helped IN classes when unseen, $U$ would be inflated. We perform two analyses: we test whether IN classes gain an unseen-role advantage, and we mask them out of $U$ (keeping models and predictions fixed) to check whether scores or rankings change more than under 5,000 shared random masks of the same size. Notably, under this synset rule, where SUN splits scenes by indoor and outdoor viewpoint, three of the 72 unseen classes in the SUN PS already match ImageNet-1K (\supsec{app:sun_imagenet}): when their 20 SUN images are classified directly with the pretrained ImageNet-1K ResNet-101 head, \texttt{monastery\_outdoor} (\texttt{n03781244}) reaches 55\% top-1 and 90\% top-3 accuracy, \texttt{church\_indoor} (\texttt{n03028079}) reaches 25\% and 65\%, and \texttt{mosque\_indoor} (\texttt{n03788195}) reaches 0\% and 15\% (barely recognized because exterior views dominate the ImageNet synset).

We measure how much easier IN classes are in each role with $\Delta_{\mathrm{seen}}$ and $\Delta_{\mathrm{unseen}}$, the difference in mean per-class accuracy between IN and OUT classes when they are seen and when they are unseen. To check whether IN classes are protected when they move from the seen to the unseen role, we define the role penalty of each class and compare its mean in the two groups:
\begin{gather}
d_c=\acc_{\mathrm{unseen}}(c)-\acc_{\mathrm{seen}}(c),\label{eq:role_penalty}\\
\Delta_{\mathrm{DiD}}=\mathbb{E}(d_c\mid\mathrm{IN})-\mathbb{E}(d_c\mid\mathrm{OUT}).\label{eq:did}
\end{gather}
An unseen advantage for IN classes corresponds to $\Delta_{\mathrm{unseen}}>0$, while $\Delta_{\mathrm{DiD}}$ measures role asymmetry: $\Delta_{\mathrm{DiD}}<0$ means that any IN advantage is larger when seen than when unseen. Table~\ref{tab:inflation} gives the three differences with their tests.

\begin{table}[!t]
\centering
\caption{ImageNet-1K Overlap Checks: Role Contrasts and Masking}
\label{tab:inflation}
\scriptsize
\setlength{\tabcolsep}{1.7pt}
\begin{tabular*}{\columnwidth}{@{\extracolsep{\fill}}lc ccc c@{}}
\multicolumn{6}{@{}l}{\textit{(a) IN $-$ OUT difference in mean per-class accuracy (points)}}\\
\toprule
Dataset & IN/OUT & $\Delta_{\mathrm{seen}}$ & $\Delta_{\mathrm{unseen}}$ & $\Delta_{\mathrm{DiD}}$ & $U_{95}$ \\
\midrule
\multirow{2}{*}{AWA2} & \multirow{2}{*}{24/26} & $+7.2$ ($p$=0.096) & $+1.6$ ($p$=0.445) & $-5.6$ ($p$=0.753) & \multirow{2}{*}{12.0/6.9} \\
 & & $[-1.5,\,16.2]$ & $[-10.8,\,13.9]$ & $[-20.8,\,9.1]$ & \\
\multirow{2}{*}{CUB} & \multirow{2}{*}{3/197} & $+25.6$ ($p$=0.002) & $+10.8$ ($p$=0.107) & $-14.7$ ($p$=0.936) & \multirow{2}{*}{21.0/$-$2.2} \\
 & & $[20.5,\,31.8]$ & $[-1.3,\,22.8]$ & $[-30.2,\,-0.1]$ & \\
\multirow{2}{*}{SUN} & \multirow{2}{*}{53/664} & $+12.9$ ($p$$<$0.001) & $+0.2$ ($p$=0.475) & $-12.7$ ($p$=1.000) & \multirow{2}{*}{4.2/$-$7.6} \\
 & & $[6.6,\,19.2]$ & $[-4.4,\,4.9]$ & $[-19.0,\,-6.5]$ & \\
\bottomrule
\end{tabular*}

\vspace{6pt}
\begin{tabular*}{\columnwidth}{@{\extracolsep{\fill}}l cccccc@{}}
\multicolumn{7}{@{}l}{\textit{(b) Removing the IN classes from $U$ (masking)}}\\
\toprule
Dataset & $|H_{\mathrm{mask}}-H|$ & Moves & $\tau_b$, IN & $\tau_b$, random & Leader, random & $p$, $U$ \\
\midrule
AWA2 & 1.8 & 16/20 & 0.72 & 0.72--0.88 & 58\% & 0.89 \\
CUB  & 0.1 & 0/21  & 1.00 & 0.97--1.00 & 0\%  & 0.21 \\
SUN  & 0.1 & 0/20  & 1.00 & 0.97--1.00 & 0\%  & 0.94 \\
\bottomrule
\end{tabular*}

\vspace{3pt}
\begin{minipage}{\columnwidth}
\raggedright
(a)~Estimates with the one-sided permutation $p$-value (alternative IN $>$ OUT; 20,000 permutations stratified by fold) and the 95\% bootstrap interval, clustered by class and method. $U_{95}$: one-sided 95\% upper bounds of $\Delta_{\mathrm{unseen}}$ and $\Delta_{\mathrm{DiD}}$. $\Delta_{\mathrm{unseen}}>0$ tests unseen advantage; $\Delta_{\mathrm{DiD}}$ measures seen-versus-unseen role asymmetry. (b)~Mean change of $H$ over methods; methods whose position changes; Kendall's $\tau_b$ with the IN mask and the 5th--95th percentile range over 5,000 random masks that remove the same number of unseen classes per fold; share of random masks that change the leader; two-sided $p$-value of the change of $U$ with the IN mask against the random masks.
\end{minipage}
\end{table}

\begin{figure*}[!t]
\centering
\includegraphics[width=0.85\textwidth]{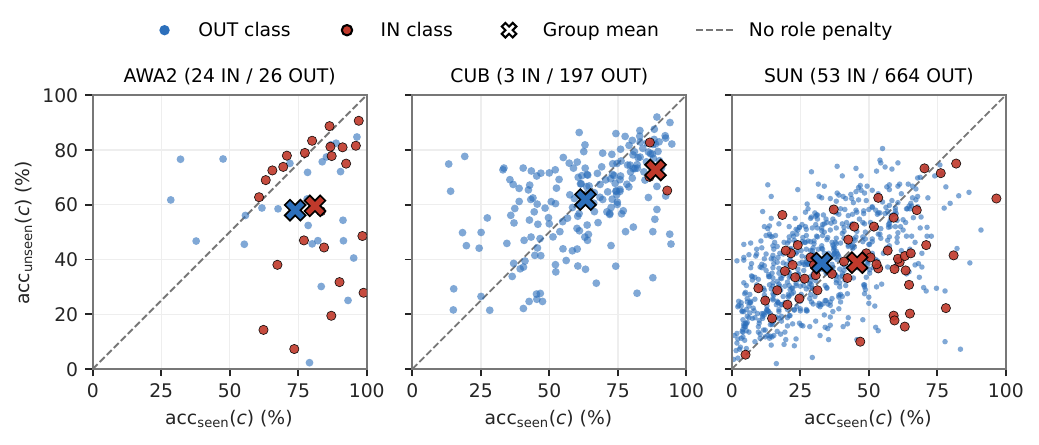}
\caption{Accuracy of each class when seen (averaged over the four folds where it is seen) against its accuracy in the fold where it is unseen, averaged over methods with $S,U\geq0.20$ on the PS. Red: IN classes; blue: OUT classes; crosses: mean of each group. The vertical distance of a point to the diagonal is its role penalty $d_c$ in (\ref{eq:role_penalty}), and $\Delta_{\mathrm{DiD}}$ is the difference between the role penalties of the two crosses. IN classes sit further below the diagonal than OUT classes, showing that their advantage concentrates in the seen role.}
\label{fig:inflation_scatter}
\end{figure*}

IN classes have higher seen accuracy, significantly so on CUB and SUN, but no significant unseen advantage. This is shown more clearly in Fig.~\ref{fig:inflation_scatter}, which places every class by its accuracy in the two roles. The seen advantage agrees with the features themselves: in a fully supervised setting without seen/unseen roles, backbones pretrained on ImageNet-1K also classify IN classes better than OUT classes (significantly on SUN, with positive but non-significant gaps on AWA2 and CUB; \supsec{app:inout_backbones}).

 Accordingly, $\Delta_{\mathrm{DiD}}$ is negative in all three datasets, with intervals below zero on SUN (and on CUB, though based on only three IN classes): IN classes lose more accuracy than OUT classes when they move from seen to unseen.

We repeated the analysis with a ResNet-101 retrained on ImageNet-1K without each benchmark's IN classes, using six representative methods spanning global 2048-d and regional $14\times 14$ ResNet-101 features: DGZ, FREE, HSVA, tf-VAEGAN, MSDN and TransZero++. With both backbones, masking IN classes leaves the within-backbone CUB and SUN rankings unchanged (\suptab{tab:strict_gzsl_masking}), and $\Delta_{\mathrm{unseen}}$ shows no statistically significant lead for IN classes. On SUN, however, for these six methods $\Delta_{\mathrm{unseen}}$ shifts from $+0.3$ (standard ResNet-101) to $-3.9$ $[-8.3,\,+0.5]$ on the IN-free backbone (\suptab{tab:strict_gzsl_roles}), while $\Delta_{\mathrm{seen}}$ drops from $+12.7$ to $+0.2$ (whereas on CUB $\Delta_{\mathrm{seen}}$ decreases only from $+23.0$ to $+18.5$). Together, these shifts are consistent with a pretraining effect on SUN features (strong when seen, with a smaller unseen effect still possible), even though IN classes show no statistically significant unseen advantage and masking them leaves within-backbone CUB and SUN rankings unchanged.

Beyond testing for a positive effect, we ask whether effects of five points or more can be excluded. On SUN, the one-sided 95\% upper bounds exclude positive effects of five points or more for both $\Delta_{\mathrm{unseen}}$ and $\Delta_{\mathrm{DiD}}$. AWA2 remains inconclusive because of limited sensitivity. CUB has only three IN classes (1.5\%), which limits inference; the masking analysis checks their impact on the scores directly.

In the second analysis, masking shows that the CUB and SUN rankings do not depend on scoring IN classes: removing them moves no method (Table~\ref{tab:inflation}(b); \supfig{fig:masking_ranks} shows the position of every method). AWA2 is sensitive to class composition even under random exclusions, which change its leader in 58\% of the masks, so its ranking changes cannot be attributed to ImageNet overlap alone. Although IN exclusion perturbs its ranking more than a typical random exclusion, its effect on mean $U$ is not unusual. The analysis therefore supports stability on CUB and SUN and identifies composition-sensitive comparisons on AWA2, without establishing that its unseen accuracy is inflated.

\section{Discussion and Limitations}\label{sec:discussion}

Taken together, our results show sharp differences across benchmarks: most leads among the top five methods hold on SUN, few on CUB, and none on AWA2, where test-based selection inflates close leaders unevenly.

The cause is the number of classes behind a comparison, relative to the gaps between the methods. What separates the three benchmarks is not how strongly leading methods disagree class by class, which is similar everywhere, but how many classes average those disagreements and how far apart the leaders stand. Rotation is the remedy this suggests, and it needs no new data. It narrows the bands by 43--55\% and makes rankings from different folds agree more. It cannot add classes that a dataset does not have. With all 50 classes, the standard error of a difference between two of AWA2's five leaders is 1.6 to 2.7 points. If it shrinks as $1/\sqrt{n}$, it would fall to one point only with roughly 130 to 360 unseen classes. This is an extrapolation, not a measurement, and it assumes that per-class disagreement stays constant; AWA2 has 50 classes in total.

Under class rotation, ImageNet-1K overlap shows a role asymmetry: IN classes score higher when seen (significantly on SUN and CUB, with the IN-free ResNet-101 control consistent with a contribution of ImageNet-1K pretraining to the seen gain on SUN but not on CUB, while AWA2's $+7.2$-point gap is not statistically significant), whereas we do not detect a statistically significant advantage when they are unseen. This neither rules out an unseen advantage nor implies the absence of pretraining effects. Our reading is that the exclusion built into the PS protects against an advantage we do not detect, while it fixes the small set of unseen classes that limits resolution. Multimodal studies show that pretraining concept frequency predicts zero-shot accuracy even after removing visually similar examples~\cite{udandarao2024nozeroshot}, though at the class level semantic similarity and label competition modulate this trend. Unlike frozen zero-shot tests, CS2CV also changes which related classes provide training examples: on AWA2, unseen accuracy averages 0.63 when a class's closest semantic neighbor is seen versus 0.31 when both are unseen (\supsec{app:twins}). Such neighborhood effects across folds help explain why average unseen pretraining gains are hard to isolate and why moderate, class-dependent effects remain possible on AWA2 and CUB. Although our experiments focus on traditional GZSL, as web-scale vision--language pretraining (e.g., CLIP~\cite{CLIP}) makes strict category disjointness increasingly difficult to guarantee, these observations also inform how zero-shot capabilities are interpreted in large-scale vision--language models: category overlap alone is an insufficient proxy without accounting for semantic neighborhoods and related classes seen during downstream training.

\subsection{What future GZSL papers should report}
We recommend that GZSL comparisons report three things, all of which CS2CV provides without new data:
\begin{enumerate}
  \item test scores, with checkpoints (and any tuned hyperparameters) selected using validation data only;
  \item the number of unseen classes behind each comparison;
  \item paired bands for the differences that are claimed.
\end{enumerate}
Paired bands also guard against overreading a ranking: across the 451 resolved comparisons pooled over the three datasets (107 on AWA2, 172 on CUB and 172 on SUN; Table~\ref{tab:pairwise}), all but one keep their order when half of the unseen classes are removed, whereas most unresolved pairs reverse. AWA2 still separates distant methods, but claims of state-of-the-art performance among its leaders need evidence that the benchmark cannot provide. As score gaps among leading methods narrow further, a fixed set of unseen classes may resolve fewer comparisons, so benchmarks will need more unseen classes rather than more images per class.

\subsection{Limitations}
Each method was trained once per fold on a single five-fold partition, inheriting published non-epoch hyperparameters and selecting checkpoints on one inner hold-out per fold, for 704 trainings in total (10 runs per method and dataset plus the PS reference). Because the bootstrap resamples classes without repeating partitioning, training, or checkpoint selection, adding those extra sources of variation would widen the bands~\cite{bengio2004no}: our counts of unresolved pairs on AWA2 are therefore conservative, whereas narrowly resolved pairs (such as PSVMA versus PSVMA+ on SUN) could lose significance across multiple seeds. Class masks vary only which unseen classes enter $\bar{U}$ while keeping training and candidate labels fixed, and our image-sampling bound assumes non-negative error covariance between methods. Finally, our primary comparisons focus on $H$ across three attribute benchmarks (excluding FLO, aPY, and AUSUC) and 22 inductive methods spanning ResNet-101 (17 methods, six re-evaluated on the IN-free backbone), ViT (PSVMA, PSVMA+, ZSLViT, and GPaCo ViT-B/16 in ZeroDiff), and VMamba (ZeroMamba) backbones (Table~\ref{tab:ranking_H}). CLIP and DINOv2 enter only the supervised probe analysis (\supsec{app:inout_backbones}), and we do not evaluate fine-tuned CLIP-based or transductive GZSL methods.

\section{Conclusion}\label{sec:conclusion}

In GZSL, a higher leaderboard score does not, on its own, establish that one method outperforms another. Selecting checkpoints on test can favor some methods more than others, while scoring too few unseen classes can leave small differences unresolved even when checkpoints are selected on validation. CS2CV addresses both problems with the data that benchmarks already have: it selects checkpoints on inner validation splits and rotates class roles so that every class contributes to the comparison as unseen. Paired comparisons then show which differences the data support.

The controlled comparison on AWA2 shows why the distinction matters. With class assignments and trained models held fixed, choosing checkpoints on test raises some methods' scores more than others. Those unequal gains are enough to overturn narrow observed leads on the leaderboard. But selecting on validation is only part of the solution. Rotating class roles narrows the paired bands by 43--55\%, yet the resulting comparisons support most leads on SUN, some on CUB, and none among AWA2's five leaders.

The contribution is therefore not another ranking, but a way to establish which differences the data support. For future GZSL studies, a small gain over a strong baseline should be backed by a paired comparison on the same classes, with checkpoint selection kept separate from evaluation. For benchmark design, the implication is different: as gaps between leading methods narrow, collecting more images of the same classes is not necessarily the answer. Benchmarks may need more unseen classes to distinguish those methods.



\section*{Acknowledgments}
This work was supported by the Knowledge Generation Project PID2023-149128NB-I00, funded by MICIU/AEI/10.13039/501100011033 and by ERDF, EU, and by the European Union's Horizon Europe program under grant agreement No.~101298802 (KnoWare). However, views and opinions expressed are those of the author(s) only and do not necessarily reflect those of the European Union or the granting authority. J.~J.~Herrera-Aranda is supported by a predoctoral contract from the Consejer\'ia de Universidad, Investigaci\'on e Innovaci\'on de la Junta de Andaluc\'ia (DGP\_PRED\_2024\_02289), co-funded by the European Social Fund Plus (ESF+). Zihan Ye is supported by the National Natural Science Foundation of China under Grant No.~62606506.

\bibliographystyle{IEEEtran}
\bibliography{biblio}

\clearpage
\FloatBarrier

\setcounter{section}{0}
\setcounter{subsection}{0}
\setcounter{table}{0}
\setcounter{figure}{0}
\setcounter{equation}{0}

\renewcommand{\thesection}{S\arabic{section}}
\renewcommand{\thetable}{S\arabic{table}}
\renewcommand{\thefigure}{S\arabic{figure}}
\renewcommand{\theequation}{S\arabic{equation}}

\renewcommand{\theHsection}{S\arabic{section}}
\renewcommand{\theHtable}{S\arabic{table}}
\renewcommand{\theHfigure}{S\arabic{figure}}
\renewcommand{\theHequation}{S\arabic{equation}}

\begin{center}
  \vspace*{0.1in}
  \hrule height 2pt
  \vspace{0.2in}
  {\LARGE\sc Supplementary Material for\\[4pt]
  ``Every Class Unseen Once: Nested Cross-Validation in Model Selection for Benchmarking Generalized Zero-Shot Learning''\par}
  \vspace{0.2in}
  \hrule height 2pt
  \vspace{0.15in}
  {\bf J.~J.~Herrera-Aranda,\ \ G.~Gomez-Trenado,\ \ Zihan Ye,\ \ Shreyank N.~Gowda,\ \ I.~Triguero\par}
\end{center}
\vspace{10pt}

\noindent This document supports the manuscript with implementation details, complete results and additional controls. It can be read on its own: the notation below summarizes what the main text defines, and every analysis states its panel of methods and what it keeps fixed.

\paragraph{Notation and conventions.} Each dataset has $K$ classes, split into $F=5$ disjoint groups. In outer fold $i$, group $\mathcal{G}_i$ is unseen ($\mathcal{U}^i_{\mathrm{out}}$) and the remaining classes are seen ($\mathcal{S}^i_{\mathrm{out}}$). Inside each fold, a fraction $\rho=0.2$ of the seen classes is held out as inner unseen classes ($\mathcal{U}^i_{\mathrm{in}}$), disjoint across folds, and the epoch is selected by maximizing $H$ on this inner validation problem. $S$ and $U$ are mean per-class accuracies on seen and unseen classes, and $H=2SU/(S+U)$. The aggregate $\Hcv$ is the harmonic mean of $S$ and $U$ averaged over the five folds. The PS is the Proposed Split of Xian \textit{et al.}~\cite{xian18ugly}; PS results are our runs with the epoch selected on test. A pairwise comparison is\hspace{0.33em}\emph{resolved} when its simultaneous 95\% class-bootstrap band excludes zero. IN classes are those whose WordNet synset is one of the 1,000 ImageNet-1K categories, and OUT classes are the rest. Unless stated otherwise, all analyses use the observed partition (seed 0), the fitted models and the validation-selected configurations, and no new training or model selection is performed.

\section{Additional notes on the checkpoint-selection audit}\label{app:audit}

Table~\ref{tab:audit_releases} lists the 26 public GZSL releases summarized in \maintab{tab:epoch_selection_audit}, ordered as in that table, with the audited repository URL, commit identifier and test-based selection scope. These 26 audited releases cover representative inductive visual GZSL methods published between 2018 and 2025 in major computer vision and machine learning venues (CVPR, ICCV, ECCV, NeurIPS, ICLR, ICML, AAAI, IJCAI, WWW, and IEEE TPAMI) with an official public repository for AWA2, CUB, or SUN. Among the 24 releases that select on test-set $H$, 13 select only the main model epoch (or batch checkpoint), nine generative or hybrid releases select both the model epoch and an internal softmax-classifier epoch retrained at each model epoch, and two make additional non-epoch test choices: ZeroDiff selects between its standard and \emph{pro} synthetic-feature variants within each feature representation (alongside model and classifier epochs), and SVIP sweeps 200 calibration offsets in $[-1,1)$ using test $H$ computed from per-image rather than mean per-class accuracies (alongside the model epoch). Neither of the two remaining releases is free of unverified or test-dependent choices: CADA-VAE trains its VAE for 100 fixed epochs and reports the final step of a hardcoded per-dataset classifier budget, while ICIS evaluates its main weight regressor once at the final epoch (\texttt{-{}-strict\_eval}) but selects its shared base-classifier checkpoint using seen-class test accuracy (\texttt{test\_seen\_loc}).

None of the 26 releases uses the PS validation split to tune epochs or hyperparameters in its published execution path. For the 24 releases without $^{\ddagger}$, static inspection of the released code cannot determine whether fixed dataset- or task-specific hyperparameters were tuned on test data. CADA-VAE and HSVA include code comments stating that their hardcoded classifier step counts were determined on a validation split, but neither release includes the search code or logs (and HSVA still returns the maximum test $H$ across those classifier steps). Finally, f-VAEGAN-D2~\cite{fvaegan} is excluded from the 26 audited releases because its official v1.0 archive (\url{http://datasets.d2.mpi-inf.mpg.de/xian/fvaegan.zip}) implements only few-shot and generalized few-shot learning with a transductive unconditional discriminator $D_2$, without an official ZSL/GZSL script; our CS2CV and PS runs evaluate our local inductive adaptation (Section~\ref{app:panels}).

\begin{table}[htbp]
\centering
\caption{Per-release registry of the 26 audited public GZSL implementations (\maintab{tab:epoch_selection_audit}). \emph{Code}: maximum test $H$ tracked in code; \emph{log}: per-epoch test $H$ printed without an in-code tracker. Symbols $^{*}$ and $^{\ddagger}$ match \maintab{tab:epoch_selection_audit}.}
\label{tab:audit_releases}
\footnotesize
\setlength{\tabcolsep}{3.5pt}
\renewcommand{\arraystretch}{1.08}
\resizebox{\textwidth}{!}{%
\begin{tabular}{@{}lllll@{}}
\toprule
Method & Venue & Public repository (\texttt{github.com/...}) & Commit & Test-based selection in published GZSL path \\
\midrule
f-CLSWGAN~\cite{fclswgan} & CVPR'18 & \href{http://datasets.d2.mpi-inf.mpg.de/xian/cvpr18xian.zip}{\texttt{mpi-inf.mpg.de/.../cvpr18xian.zip}} & \texttt{69da982}$^{\dagger}$ & Model (log) + internal classifier (code) \\
CADA-VAE~\cite{schonfeld2019cadavae} & CVPR'19 & \href{https://github.com/edgarschnfld/CADA-VAE-PyTorch}{\texttt{edgarschnfld/CADA-VAE-PyTorch}} & \href{https://github.com/edgarschnfld/CADA-VAE-PyTorch/tree/26f0085fe5e5911dc06fe767f90965c47885dee1}{\texttt{26f0085}} & None on test $H$ (fixed epochs/steps)$^{\S}$ \\
DAZLE~\cite{huynh2020dazle} & CVPR'20 & \href{https://github.com/hbdat/cvpr20_DAZLE}{\texttt{hbdat/cvpr20\_DAZLE}} & \href{https://github.com/hbdat/cvpr20_DAZLE/tree/e5a04601d8368903008fd96dee3d95dde398aa51}{\texttt{e5a0460}} & Model epoch only (code; notebook) \\
APN~\cite{xu2020apn} & NeurIPS'20 & \href{https://github.com/wenjiaXu/APN-ZSL}{\texttt{wenjiaXu/APN-ZSL}} & \href{https://github.com/wenjiaXu/APN-ZSL/tree/e5976f79444cd0b7f996822b886f0707230ec5d8}{\texttt{e5976f7}} & Model epoch only (code) \\
tf-VAEGAN~\cite{narayan2020tfvaegan} & ECCV'20 & \href{https://github.com/akshitac8/tfvaegan}{\texttt{akshitac8/tfvaegan}} & \href{https://github.com/akshitac8/tfvaegan/tree/a0de81c963b3a6672ebc064ebf1071e52095a6b1}{\texttt{a0de81c}} & Model + internal classifier (code) \\
LsrGAN~\cite{lsrgan} & ECCV'20 & \href{https://github.com/Maunil/LsrGAN}{\texttt{Maunil/LsrGAN}} & \href{https://github.com/Maunil/LsrGAN/tree/95394db5b0df11b36cc5c3d12e615c99698d2edb}{\texttt{95394db}} & Model epoch only (log)$^{\P}$ \\
Composer~\cite{huynh2020compositional} & NeurIPS'20 & \href{https://github.com/hbdat/neurIPS20_CompositionZSL}{\texttt{hbdat/neurIPS20\_CompositionZSL}} & \href{https://github.com/hbdat/neurIPS20_CompositionZSL/tree/86527b744cb70a08543ba695c38aa8db9202e307}{\texttt{86527b7}} & Model epoch only (code; notebook) \\
CE-GZSL~\cite{han2021cegzsl} & CVPR'21 & \href{https://github.com/Hanzy1996/CE-GZSL}{\texttt{Hanzy1996/CE-GZSL}} & \href{https://github.com/Hanzy1996/CE-GZSL/tree/7bf5358ac4727ea1dc2dc9dec2f453b014500bd8}{\texttt{7bf5358}} & Model (log) + internal classifier (code) \\
FREE~\cite{chen2021free} & ICCV'21 & \href{https://github.com/shiming-chen/FREE}{\texttt{shiming-chen/FREE}} & \href{https://github.com/shiming-chen/FREE/tree/3578a6a73a3f5b38c970b5e2c23674a232a5f6d9}{\texttt{3578a6a}} & Model + internal classifier (code) \\
OntoZSL~\cite{geng2021ontozsl} & WWW'21 & \href{https://github.com/genggengcss/OntoZSL}{\texttt{genggengcss/OntoZSL}} & \href{https://github.com/genggengcss/OntoZSL/tree/ec9d5db6bdc8a65c9f4ba141ebc9efe558a0dfff}{\texttt{ec9d5db}} & Model (log) + internal classifier (code) \\
HSVA~\cite{chen2021hsva} & NeurIPS'21 & \href{https://github.com/shiming-chen/HSVA}{\texttt{shiming-chen/HSVA}} & \href{https://github.com/shiming-chen/HSVA/tree/add15f35425c1e57fdf7b21c473c5e84fbce5793}{\texttt{add15f3}} & Model + internal classifier (code)$^{\S}$ \\
TransZero~\cite{chen2022transzero} & AAAI'22 & \href{https://github.com/shiming-chen/TransZero}{\texttt{shiming-chen/TransZero}} & \href{https://github.com/shiming-chen/TransZero/tree/7c10cdbe76d36ec209b59127a6b1bb02fbd93852}{\texttt{7c10cdb}} & Model epoch only (code) \\
MSDN~\cite{chen2022msdn} & CVPR'22 & \href{https://github.com/shiming-chen/MSDN}{\texttt{shiming-chen/MSDN}} & \href{https://github.com/shiming-chen/MSDN/tree/ec3598bc6639732dfc46205de0e4cb4958774a1e}{\texttt{ec3598b}} & Model epoch only (code) \\
TransZero++~\cite{transzero+} & TPAMI'23 & \href{https://github.com/shiming-chen/TransZero_pp}{\texttt{shiming-chen/TransZero\_pp}} & \href{https://github.com/shiming-chen/TransZero_pp/tree/c045f73d5133d14774393b9c2ab17d890a5eb35f}{\texttt{c045f73}} & Model epoch only (code) \\
DGZ~\cite{chen2023deconstructed} & AAAI'23 & \href{https://github.com/cdb342/DGZ}{\texttt{cdb342/DGZ}} & \href{https://github.com/cdb342/DGZ/tree/0993e9d851a4afdb8baa8ed4a8c72630d42b3bf1}{\texttt{0993e9d}} & Model (log) + internal classifier (code) \\
DUET~\cite{chen2023duet} & AAAI'23 & \href{https://github.com/zjukg/DUET}{\texttt{zjukg/DUET}} & \href{https://github.com/zjukg/DUET/tree/116602717d93b96150c4971467ecb036f337b042}{\texttt{1166027}} & Model step only (code; test-$H$ early stop) \\
PSVMA~\cite{liu2023psvma} & CVPR'23 & \href{https://github.com/ManLiuCoder/PSVMA}{\texttt{ManLiuCoder/PSVMA}} & \href{https://github.com/ManLiuCoder/PSVMA/tree/abd282a51db14dc14e74c582870909f2e1c47bb1}{\texttt{abd282a}} & Model epoch only (code) \\
ICIS$^{*}$~\cite{icis} & ICCV'23 & \href{https://github.com/ExplainableML/ImageFreeZSL}{\texttt{ExplainableML/ImageFreeZSL}} & \href{https://github.com/ExplainableML/ImageFreeZSL/tree/f009293a2886e0123ac938b6b0df8c16d8c2328d}{\texttt{f009293}} & None on $H$; base clf.\ on seen test acc.$^{*}$ \\
VADS~\cite{hou2024vads} & CVPR'24 & \href{https://github.com/Houwenjin/VADS}{\texttt{Houwenjin/VADS}} & \href{https://github.com/Houwenjin/VADS/tree/a9f1adf5bdf7c9748793bca7cb4dc5a11522dacb}{\texttt{a9f1adf}} & Model + internal classifier (code) \\
ZSLViT~\cite{chen2024zslvit} & CVPR'24 & \href{https://github.com/shiming-chen/ZSLViT}{\texttt{shiming-chen/ZSLViT}} & \href{https://github.com/shiming-chen/ZSLViT/tree/e81434b0f6b1ddd1b9cec9737d364be89dd3d16d}{\texttt{e81434b}} & Model epoch only (code) \\
DEDN~\cite{dedn} & IJCAI'24 & \href{https://github.com/zjrao/DEDN}{\texttt{zjrao/DEDN}} & \href{https://github.com/zjrao/DEDN/tree/8b118daf0856d6b59e93f5952cd3bfe59f8d03fb}{\texttt{8b118da}} & Model epoch only (code) \\
ZeroMamba~\cite{hou2025zeromamba} & AAAI'25 & \href{https://github.com/DingjieFu/ZeroMamba}{\texttt{DingjieFu/ZeroMamba}} & \href{https://github.com/DingjieFu/ZeroMamba/tree/31f77eda9bc6c74efa4a56dadf0fce97f89f321e}{\texttt{31f77ed}} & Model epoch only (code) \\
ZeroDiff$^{\ddagger}$~\cite{ye2025zerodiff} & ICLR'25 & \href{https://github.com/FouriYe/ZeroDiff_ICLR25}{\texttt{FouriYe/ZeroDiff\_ICLR25}} & \href{https://github.com/FouriYe/ZeroDiff_ICLR25/tree/f34750ddca2696b3fd15b7effab8080f28fc48aa}{\texttt{f34750d}} & Model + classifier + synth.\ variant$^{\ddagger}$ \\
GenZSL~\cite{chen2025genzsl} & ICML'25 & \href{https://github.com/shiming-chen/GenZSL}{\texttt{shiming-chen/GenZSL}} & \href{https://github.com/shiming-chen/GenZSL/tree/5968afc81b69da08432add85e834b717525c7d8e}{\texttt{5968afc}} & Model + classifier (code; test-$H$ early stop) \\
SVIP$^{\ddagger}$~\cite{chen2025svip} & ICCV'25 & \href{https://github.com/uqzhichen/SVIP}{\texttt{uqzhichen/SVIP}} & \href{https://github.com/uqzhichen/SVIP/tree/a3499f653bf590867f70e1b294e2100a09a998b1}{\texttt{a3499f6}} & Model epoch + 200 cal.\ offsets$^{\ddagger}$ \\
PSVMA+~\cite{psvma+} & TPAMI'25 & \href{https://github.com/ManLiuCoder/PSVMAP}{\texttt{ManLiuCoder/PSVMAP}} & \href{https://github.com/ManLiuCoder/PSVMAP/tree/065ab74d35b3cb6133afe3c03e2f57f5399a6c55}{\texttt{065ab74}} & Model epoch only (code) \\
\bottomrule
\end{tabular}}

\vspace{3pt}
\begin{minipage}{\textwidth}
\scriptsize\raggedright
$^{\dagger}$No official Git repository; audited on the official MPI-INF release archive (SHA-256: \texttt{69da98209a5be75fa1ebddc6909180c81fdfc9859d02fe840bf7041667d29796}).
$^{\S}$Comments claim validation tuning of classifier step counts, without search code or logs; HSVA still selects the maximum test $H$ across those steps.
$^{\P}$Published GZSL scripts pass \texttt{-{}-no\_classifier True} (pretrained classifier, single epoch level).
$^{*}$Base classifier selected on seen-class test accuracy.
$^{\ddagger}$Additional test-based selection: ZeroDiff picks standard vs.\ \emph{pro} synthetic features per representation; SVIP picks among 200 calibration offsets on per-image test $H$.
\end{minipage}
\end{table}

\section{Fold composition}\label{app:folds}

Table~\ref{tab:folds} gives the class and image counts of every fold. CUB and SUN do not keep the PS proportions under five folds: each SUN fold has 143--144 unseen classes, twice the 72 of the PS.

\begin{table}[htbp]
\centering
\caption{Classes and images per role in each fold of CS2CV, with the PS for reference. Outer level: seen classes $\mathcal{S}_{\mathrm{out}}$ and unseen classes $\mathcal{U}_{\mathrm{out}}$; training set $\mathcal{D}_{\mathrm{out}}$ and test sets $\mathcal{T}^{s}_{\mathrm{out}}$, $\mathcal{T}^{u}_{\mathrm{out}}$. Inner level: training classes $\mathcal{S}_{\mathrm{in}}$ and validation unseen classes $\mathcal{U}_{\mathrm{in}}$; training set $\mathcal{D}_{\mathrm{in}}$ and validation sets $\mathcal{V}^{s}$, $\mathcal{V}^{u}$, which together make up $\mathcal{D}_{\mathrm{out}}$. In the PS rows, the inner columns show the ZSL validation split of Xian \textit{et al.}~\cite{xian18ugly} (no $\mathcal{V}^{s}$), which is not used in our test-selected PS runs.}
\label{tab:folds}
\small
\setlength{\tabcolsep}{4pt}
\begin{tabular}{llrrrrrrrrrr}
\toprule
 & & \multicolumn{5}{c}{Outer level (evaluation)} & \multicolumn{5}{c}{Inner level (selection)} \\
\cmidrule(lr){3-7}\cmidrule(lr){8-12}
Dataset & Fold & $|\mathcal{S}_{\mathrm{out}}|$ & $|\mathcal{U}_{\mathrm{out}}|$ & $|\mathcal{D}_{\mathrm{out}}|$ & $|\mathcal{T}^{s}_{\mathrm{out}}|$ & $|\mathcal{T}^{u}_{\mathrm{out}}|$ & $|\mathcal{S}_{\mathrm{in}}|$ & $|\mathcal{U}_{\mathrm{in}}|$ & $|\mathcal{D}_{\mathrm{in}}|$ & $|\mathcal{V}^{s}|$ & $|\mathcal{V}^{u}|$ \\
\midrule
\multirow{6}{*}{AWA2}
 & PS & 40 & 10 & 23{,}527 & 5{,}882 & 7{,}913 & 27 & 13 & 16{,}187 & -- & 7{,}340 \\
 & 1 & 40 & 10 & 23{,}197 & 5{,}803 & 8{,}322 & 32 & 8 & 14{,}633 & 3{,}656 & 4{,}908 \\
 & 2 & 40 & 10 & 24{,}783 & 6{,}199 & 6{,}340 & 32 & 8 & 16{,}250 & 4{,}061 & 4{,}472 \\
 & 3 & 40 & 10 & 24{,}032 & 6{,}012 & 7{,}278 & 32 & 8 & 15{,}539 & 3{,}883 & 4{,}610 \\
 & 4 & 40 & 10 & 23{,}739 & 5{,}939 & 7{,}644 & 32 & 8 & 14{,}622 & 3{,}655 & 5{,}462 \\
 & 5 & 40 & 10 & 23{,}665 & 5{,}919 & 7{,}738 & 32 & 8 & 14{,}513 & 3{,}628 & 5{,}524 \\
\midrule
\multirow{6}{*}{CUB}
 & PS & 150 & 50 & 7{,}057 & 1{,}764 & 2{,}967 & 100 & 50 & 4{,}702 & -- & 2{,}355 \\
 & 1 & 160 & 40 & 7{,}556 & 1{,}873 & 2{,}359 & 128 & 32 & 4{,}822 & 1{,}203 & 1{,}531 \\
 & 2 & 160 & 40 & 7{,}565 & 1{,}853 & 2{,}370 & 128 & 32 & 4{,}829 & 1{,}216 & 1{,}520 \\
 & 3 & 160 & 40 & 7{,}579 & 1{,}838 & 2{,}371 & 128 & 32 & 4{,}847 & 1{,}215 & 1{,}517 \\
 & 4 & 160 & 40 & 7{,}571 & 1{,}859 & 2{,}358 & 128 & 32 & 4{,}849 & 1{,}219 & 1{,}503 \\
 & 5 & 160 & 40 & 7{,}609 & 1{,}849 & 2{,}330 & 128 & 32 & 4{,}893 & 1{,}225 & 1{,}491 \\
\midrule
\multirow{6}{*}{SUN}
 & PS & 645 & 72 & 10{,}320 & 2{,}580 & 1{,}440 & 580 & 65 & 9{,}280 & -- & 1{,}040 \\
 & 1 & 573 & 144 & 9{,}168 & 2{,}292 & 2{,}880 & 458 & 115 & 5{,}954 & 1{,}374 & 1{,}840 \\
 & 2 & 573 & 144 & 9{,}168 & 2{,}292 & 2{,}880 & 458 & 115 & 5{,}954 & 1{,}374 & 1{,}840 \\
 & 3 & 574 & 143 & 9{,}184 & 2{,}296 & 2{,}860 & 459 & 115 & 5{,}967 & 1{,}377 & 1{,}840 \\
 & 4 & 574 & 143 & 9{,}184 & 2{,}296 & 2{,}860 & 459 & 115 & 5{,}967 & 1{,}377 & 1{,}840 \\
 & 5 & 574 & 143 & 9{,}184 & 2{,}296 & 2{,}860 & 459 & 115 & 5{,}967 & 1{,}377 & 1{,}840 \\
\bottomrule
\end{tabular}
\end{table}

\section{Method panels, provenance and implementation}\label{app:panels}

Rankings, paired comparisons, class-subset sensitivity and fold variability include 22 inductive methods on AWA2 and 21 on CUB and SUN. Low performance on the PS does not remove a method from these comparisons. 

Role-penalty and class-relation analyses target methods with non-collapsed performance in both roles, using the predefined PS criterion $S,U\geq0.20$. Class-relation analyses include twin-class summaries, correlations and prediction-confusion illustrations. The IN-masking analysis uses the same panel to assess these methods' ranking sensitivity to ImageNet overlap. This restriction defines the population studied, rather than a mathematical requirement for computing the statistics. The restricted panels contain 20 methods on AWA2, 21 on CUB and 20 on SUN. Table~\ref{tab:panel_exceptions} lists the exceptions.

\begin{table}[htbp]
\centering
\caption{Methods outside the restricted panels for role-penalty, class-relation and IN-masking analyses. They remain in scalar rankings and benchmark comparisons.}
\label{tab:panel_exceptions}
\begin{tabular}{@{}llrr@{}}
\toprule
Dataset & Method & PS $S$ (\%) & PS $U$ (\%) \\
\midrule
AWA2 & CE-GZSL & 91.6 & 18.6 \\
AWA2 & f-VAEGAN-D2 (inductive) & 92.6 & 7.8 \\
SUN & Composer & 8.3 & 55.6 \\
\bottomrule
\end{tabular}
\end{table}

The common set of 21 methods is DGZ, APN, CE-GZSL, Composer, DAZLE, DEDN, f-CLSWGAN, FREE, f-VAEGAN-D2, HSVA, ICIS, LsrGAN, MSDN, PSVMA, PSVMA+, tf-VAEGAN, TransZero, TransZero++, ZeroDiff, ZeroMamba and ZSLViT. AWA2 additionally includes OntoZSL. Only the inductive implementation of f-VAEGAN-D2 enters the analyses.

The 22 methods we run are not the same set as the 26 releases audited for checkpoint selection. Five audited releases are not run: CADA-VAE, DUET, VADS, GenZSL and SVIP. One method is run but not audited: f-VAEGAN-D2, in our inductive adaptation.

Every method starts from the authors' implementation and dataset-specific configuration, and no additional hyperparameter search is run for CS2CV. Only epochs are put under selection: the model epoch and, for methods with an internal classifier, the classifier epoch. On the PS, the reference run reports the maximum test $H$ over the same kind of candidates, and Table~\ref{tab:controlled_selection} compares inner-validation and outer-test selection on the CS2CV folds. DGZ, FREE, HSVA and tf-VAEGAN read the global 2048-d ResNet-101 vector, and MSDN and TransZero++ read the $2048\times14\times14$ region maps.

Protocol and compatibility adaptations are kept minimal and documented in full in the released code (\url{https://github.com/Kiedie/Every-Class-Unseen-Once}). For f-VAEGAN-D2~\cite{fvaegan}, whose official v1.0 release implements only transductive few-shot learning, we disable the unconditional discriminator $D_2$ for inductive GZSL, retain the published CUB command, and use code defaults for AWA2 and SUN where no ZSL configuration was released. To prevent cross-fold feature leakage, ZeroDiff's fine-tuned cross-entropy and contrastive features (replacing the unavailable \texttt{paco\_r101.pth} checkpoint with GPaCo ViT-B/16) are re-extracted separately within every outer and inner training split, and ICIS is run on standard frozen \texttt{res101} features rather than PS-fine-tuned features, logging per-epoch curves up to 400 epochs. During inner validation, embedding methods that score all $K$ dataset classes mask out the inactive outer-unseen classes $\mathcal{U}_{\mathrm{out}}^{i}$ before the $\arg\max$, matching $\mathcal{C}_{\mathrm{in}}^{i}=\mathcal{S}_{\mathrm{out}}^{i}$ in \maineq{eq:inner} (as PSVMA and PSVMA+ already do). Where upstream releases omit AWA2/SUN training configurations, ZSLViT reuses its published CUB optimization settings (after reconstructing its incomplete upstream training script) and CE-GZSL uses code defaults; epoch budgets are capped at 401 for FREE and 300 for CE-GZSL, ZeroMamba halves its learning rate in one diverging outer AWA2 fold (still evaluated at its unmodified inner-selected epoch), and APN uses mean per-class accuracy on all three datasets (avoiding its AWA2 \texttt{-{}-all} per-image flag). In addition, Composer runs a Python training script converted from its official Jupyter notebooks, OntoZSL updates deprecated PyTorch calls (\texttt{volatile=True} to \texttt{torch.no\_grad()}), and our LsrGAN runs retrain its internal softmax classifier at each saved generator epoch on both the PS and CS2CV splits (rather than passing the published script's \texttt{-{}-no\_classifier True} flag).

Table~\ref{tab:published_vs_ps} compares our PS runs with the inductive PS $H$ scores reported in the original papers. Most implementations reproduce their published numbers closely (47 of 56 comparable runs under the same visual features lie within 5 points). Where larger differences have a clear source in the setup or released code, they follow directly from the adaptations above: replacing PS-fine-tuned features with leak-free per-split GPaCo ViT-B/16 features in ZeroDiff and standard frozen \texttt{res101} features in ICIS ($^{\ddagger}$); lacking official ZSL configurations in our inductive adaptation of f-VAEGAN-D2 (especially on AWA2) and on AWA2 in CE-GZSL (whose epoch budget is also capped at 300); and reconstructing the incomplete upstream training entrypoint in ZSLViT. For the remaining runs marked with $^{\dagger}$ (PSVMA+ and OntoZSL on AWA2, Composer on CUB and SUN, and LsrGAN on CUB), we used the published dataset hyperparameters without intentional objective changes (aside from the compatibility adaptations above, with PSVMA+ executing its upstream entrypoint unmodified and reaching $69.9\pm7.9$ across the five CS2CV folds on AWA2), and the exact cause of the difference from the published PS score cannot be fully determined from the public release alone.

\begin{table}[htbp]
\centering
\caption{Comparison between inductive GZSL $H$ (\%) on the PS reported in the original papers (Paper) and our runs of the public implementations with the epoch selected on test (PS, matching \maintab{tab:ranking_H}). Diff.\ is $\mathrm{PS}-\mathrm{Paper}$ in points, computed from the one-decimal values shown. Rows follow the order of \maintab{tab:ranking_H}.}
\label{tab:published_vs_ps}
\vspace{2pt}
\footnotesize
\setlength{\tabcolsep}{5.2pt}
\begin{tabular}{@{}l rrr rrr rrr@{}}
\toprule
 & \multicolumn{3}{c}{AWA2} & \multicolumn{3}{c}{CUB} & \multicolumn{3}{c}{SUN} \\
\cmidrule(lr){2-4}\cmidrule(lr){5-7}\cmidrule(l){8-10}
Method & Paper & PS & Diff. & Paper & PS & Diff. & Paper & PS & Diff. \\
\midrule
ZeroMamba~\cite{hou2025zeromamba}       & 76.5 & 72.6 & $-3.9$ & 74.2 & 72.8 & $-1.4$ & 47.7 & 46.0 & $-1.7$ \\
PSVMA~\cite{liu2023psvma}               & 75.4 & 71.5 & $-3.9$ & 73.8 & 72.5 & $-1.3$ & 52.3 & 54.0 & $+1.7$ \\
DEDN~\cite{dedn}                        & 72.0 & 72.0 & $0.0$  & 70.4 & 70.4 & $0.0$  & 43.5 & 42.5 & $-1.0$ \\
ZSLViT~\cite{chen2024zslvit}            & 74.2 & 71.1 & $-3.1$ & 73.6 & 68.5\rlap{$^{\dagger}$} & $-5.1$ & 47.3 & 45.1 & $-2.2$ \\
TransZero++~\cite{transzero+}           & 72.5 & 71.7 & $-0.8$ & 70.4 & 69.9 & $-0.5$ & 42.5 & 42.1 & $-0.4$ \\
DGZ~\cite{chen2023deconstructed}        & 73.6 & 73.1 & $-0.5$ & 69.2 & 68.7 & $-0.5$ & 43.5 & 41.3 & $-2.2$ \\
PSVMA+~\cite{psvma+}                    & 79.8 & 59.2\rlap{$^{\dagger}$} & $-20.6$ & 74.6 & 73.9 & $-0.7$ & 54.8 & 52.0 & $-2.8$ \\
ZeroDiff$^{\ddagger}$~\cite{ye2025zerodiff} & 81.4 & 71.8 & $-9.6$ & 81.6 & 72.2 & $-9.4$ & 59.8 & 39.5 & $-20.3$ \\
MSDN~\cite{chen2022msdn}                & 67.7 & 67.6 & $-0.1$ & 68.1 & 68.0 & $-0.1$ & 41.3 & 41.7 & $+0.4$ \\
TransZero~\cite{chen2022transzero}      & 70.2 & 69.5 & $-0.7$ & 68.8 & 68.0 & $-0.8$ & 40.8 & 39.8 & $-1.0$ \\
tf-VAEGAN~\cite{narayan2020tfvaegan}    & 66.6 & 65.8 & $-0.8$ & 58.1 & 57.6 & $-0.5$ & 43.0 & 42.7 & $-0.3$ \\
HSVA~\cite{chen2021hsva}                & 66.8 & 65.5 & $-1.3$ & 55.3 & 55.1 & $-0.2$ & 43.3 & 43.2 & $-0.1$ \\
FREE~\cite{chen2021free}                & 67.1 & 65.0 & $-2.1$ & 57.7 & 57.3 & $-0.4$ & 41.7 & 41.3 & $-0.4$ \\
DAZLE~\cite{huynh2020dazle}             & 67.1 & 66.0 & $-1.1$ & 58.1 & 58.2 & $+0.1$ & 33.2 & 33.7 & $+0.5$ \\
CE-GZSL~\cite{han2021cegzsl}            & 70.0 & 30.9\rlap{$^{\dagger}$} & $-39.1$ & 65.3 & 63.1 & $-2.2$ & 43.1 & 40.0 & $-3.1$ \\
APN~\cite{xu2020apn}                    & 65.5 & 62.5 & $-3.0$ & 67.2 & 62.8 & $-4.4$ & 37.6 & 37.0 & $-0.6$ \\
Composer~\cite{huynh2020compositional}  & 68.8 & 68.2 & $-0.6$ & 59.9 & 50.3\rlap{$^{\dagger}$} & $-9.6$ & 31.4 & 14.4\rlap{$^{\dagger}$} & $-17.0$ \\
f-CLSWGAN~\cite{fclswgan}               & ---\rlap{$^{*}$} & 59.8 & --- & 49.7 & 49.6 & $-0.1$ & 39.4 & 39.2 & $-0.2$ \\
LsrGAN~\cite{lsrgan}                    & ---\rlap{$^{*}$} & 55.4 & --- & 53.0 & 46.5\rlap{$^{\dagger}$} & $-6.5$ & 40.9 & 38.1 & $-2.8$ \\
OntoZSL~\cite{geng2021ontozsl}          & 56.1 & 50.5\rlap{$^{\dagger}$} & $-5.6$ & --- & --- & --- & --- & --- & --- \\
f-VAEGAN-D2~\cite{fvaegan}              & 63.5 & 14.4\rlap{$^{\dagger}$} & $-49.1$ & 53.6 & 48.4\rlap{$^{\dagger}$} & $-5.2$ & 41.3 & 39.1 & $-2.2$ \\
ICIS$^{\ddagger}$~\cite{icis}           & 51.6 & 44.7 & $-6.9$ & 56.5 & 40.0 & $-16.5$ & 32.7 & 25.8 & $-6.9$ \\
\bottomrule
\end{tabular}

\vspace{3pt}
\begin{minipage}{0.95\textwidth}
\scriptsize\raggedright
Paper entries use the non-finetuned inductive GZSL setting where papers report both frozen and fine-tuned variants. $^{\dagger}$Differs by more than 5 points from Paper under the same visual features. $^{\ddagger}$Paper reports PS-fine-tuned backbone features, whereas our runs use leak-free per-split GPaCo ViT-B/16 features (ZeroDiff) or standard frozen \texttt{res101} features (ICIS). $^{*}$Original paper reports AWA1 (59.6 for f-CLSWGAN; 63.0 for LsrGAN) rather than AWA2. ---: no comparable run.
\end{minipage}
\end{table}

Agreement, the variance decomposition among leaders and the image-sampling bound use the 10 best PS methods in each comparison panel. On AWA2 these are DGZ, ZeroMamba, DEDN, ZeroDiff, TransZero++, PSVMA, ZSLViT, TransZero, Composer and MSDN. On CUB they are PSVMA+, ZeroMamba, PSVMA, ZeroDiff, DEDN, TransZero++, DGZ, ZSLViT, TransZero and MSDN. On SUN they are PSVMA, PSVMA+, ZeroMamba, ZSLViT, HSVA, tf-VAEGAN, DEDN, TransZero++, MSDN and FREE.

The five leaders are selected by validation-selected aggregate $H_{\mathrm{CV}}$ and held fixed in the single-fold and aggregate comparisons. They are DEDN, ZeroMamba, ZeroDiff, DGZ and PSVMA on AWA2; PSVMA+, ZeroMamba, ZeroDiff, DEDN and PSVMA on CUB; and PSVMA, PSVMA+, ZeroMamba, ZSLViT and DEDN on SUN. Selecting the five leaders by PS $H$ instead (replacing PSVMA with TransZero++ on AWA2, keeping the same five on CUB, and replacing DEDN with HSVA on SUN) gives the same five-fold counts: 0/10, 2/10 and 9/10. The pairwise map, summary and one-fold-versus-five analysis use the same bootstrap realization.

\section{Ranking changes and controlled epoch selection}\label{app:rank_shift}

\begin{figure}[htbp]
\centering
\begin{minipage}{0.32\textwidth}\centering\includegraphics[width=\linewidth]{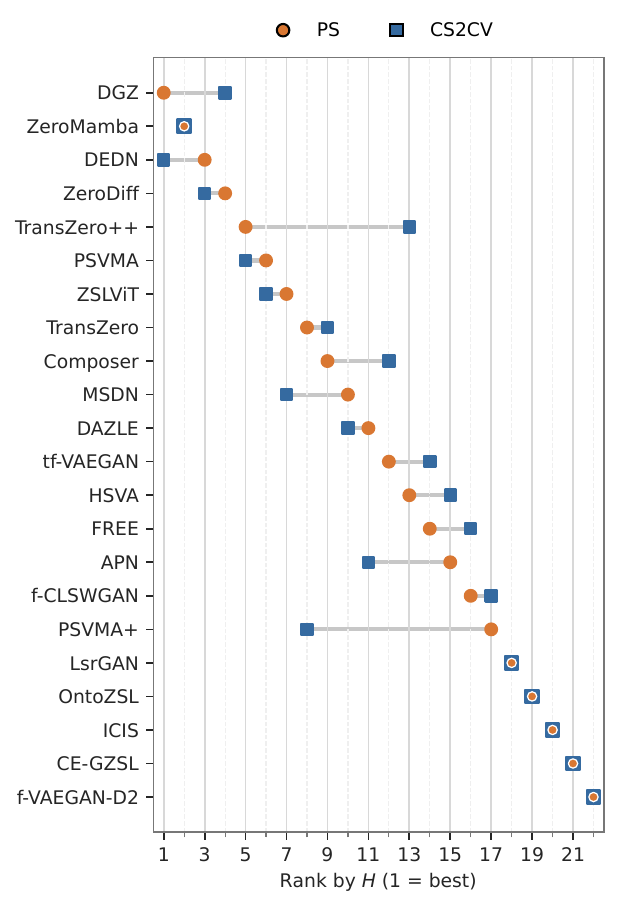}\\{\small AWA2}\end{minipage}\hfill
\begin{minipage}{0.32\textwidth}\centering\includegraphics[width=\linewidth]{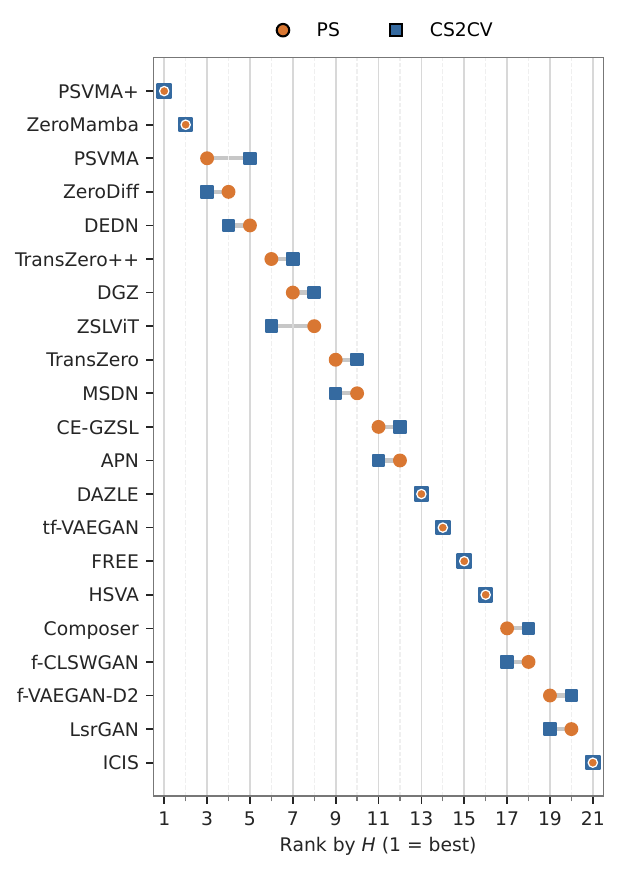}\\{\small CUB}\end{minipage}\hfill
\begin{minipage}{0.32\textwidth}\centering\includegraphics[width=\linewidth]{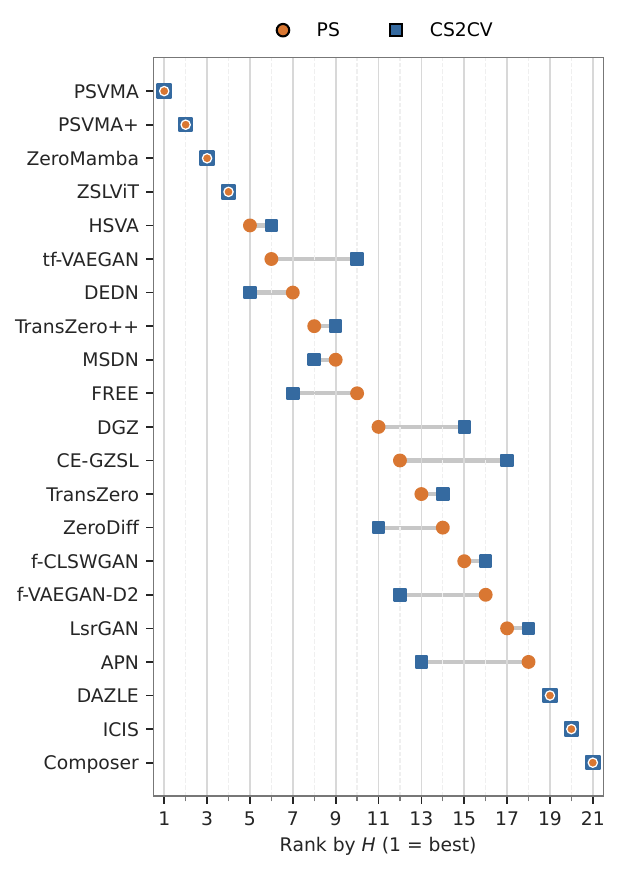}\\{\small SUN}\end{minipage}
\caption{Position of each method on the PS (circles) and under CS2CV (squares). Long segments mark large changes in position.}
\label{fig:rank_shift}
\end{figure}

Fig.~\ref{fig:rank_shift} shows the position of each method on the PS and under CS2CV, complementing the scores and rank summaries of \maintab{tab:ranking_H}. To isolate the selection rule on the CS2CV folds and trained models (\mainsec{subsec:comparison}; Fig.~\ref{fig:thesis}(c)), Table~\ref{tab:controlled_selection} gives each method's $\bar S$, $\bar U$ and $\Hcv$ when epochs are selected on inner validation versus on the outer test.

\begin{table}[htbp]
\centering
\caption{Controlled selection under CS2CV: inner-validation versus outer-test selection (\%), keeping folds and trained models fixed. For each dataset, $\bar S$, $\bar U$ and $\Hcv$ are given under validation selection (Val.) and outer-test selection (Test), with $\Delta=\Hcv^{\mathrm{test}}-\Hcv^{\mathrm{val}}$ in points (computed before rounding). Rows follow the order of \maintab{tab:ranking_H}. ---: no comparable run.}
\label{tab:controlled_selection}
\scriptsize
\setlength{\tabcolsep}{1.5pt}
\begin{tabular*}{\textwidth}{@{\extracolsep{\fill}}l rrr rrr r rrr rrr r rrr rrr r@{}}
\toprule
 & \multicolumn{7}{c}{AWA2} & \multicolumn{7}{c}{CUB} & \multicolumn{7}{c}{SUN} \\
\cmidrule(lr){2-8}\cmidrule(lr){9-15}\cmidrule(l){16-22}
 & \multicolumn{3}{c}{Val.} & \multicolumn{3}{c}{Test} & & \multicolumn{3}{c}{Val.} & \multicolumn{3}{c}{Test} & & \multicolumn{3}{c}{Val.} & \multicolumn{3}{c}{Test} & \\
\cmidrule(lr){2-4}\cmidrule(lr){5-7}\cmidrule(lr){9-11}\cmidrule(lr){12-14}\cmidrule(lr){16-18}\cmidrule(lr){19-21}
Method & $\bar S$ & $\bar U$ & $\Hcv$ & $\bar S$ & $\bar U$ & $\Hcv$ & $\Delta$ & $\bar S$ & $\bar U$ & $\Hcv$ & $\bar S$ & $\bar U$ & $\Hcv$ & $\Delta$ & $\bar S$ & $\bar U$ & $\Hcv$ & $\bar S$ & $\bar U$ & $\Hcv$ & $\Delta$ \\
\midrule
ZeroMamba     & 77.1 & 71.1 & 74.0 & 76.7 & 71.9 & 74.2 & $+0.2$ & 76.5 & 70.6 & 73.4 & 76.6 & 70.8 & 73.6 & $+0.1$ & 36.3 & 49.2 & 41.8 & 36.4 & 49.6 & 42.0 & $+0.2$ \\
PSVMA         & 74.4 & 68.5 & 71.3 & 74.5 & 70.4 & 72.4 & $+1.1$ & 78.4 & 62.5 & 69.5 & 82.0 & 62.4 & 70.9 & $+1.4$ & 43.2 & 51.5 & 47.0 & 43.5 & 51.5 & 47.1 & $+0.2$ \\
DEDN          & 78.2 & 70.7 & 74.2 & 79.7 & 71.8 & 75.5 & $+1.3$ & 71.6 & 72.1 & 71.8 & 72.8 & 72.1 & 72.4 & $+0.6$ & 31.1 & 47.1 & 37.4 & 31.2 & 47.5 & 37.6 & $+0.2$ \\
ZSLViT        & 73.2 & 69.3 & 71.2 & 73.7 & 71.6 & 72.6 & $+1.4$ & 75.9 & 64.1 & 69.5 & 76.0 & 64.9 & 70.0 & $+0.5$ & 41.7 & 40.8 & 41.3 & 41.5 & 42.1 & 41.8 & $+0.6$ \\
TransZero++   & 78.2 & 59.0 & 67.3 & 79.1 & 66.2 & 72.1 & $+4.8$ & 71.7 & 67.3 & 69.4 & 73.0 & 70.8 & 71.9 & $+2.5$ & 35.7 & 35.9 & 35.8 & 35.0 & 39.2 & 37.0 & $+1.2$ \\
DGZ           & 78.2 & 66.1 & 71.6 & 76.4 & 72.4 & 74.3 & $+2.7$ & 63.7 & 75.7 & 69.2 & 65.0 & 76.5 & 70.3 & $+1.1$ & 24.9 & 49.0 & 33.0 & 25.9 & 49.2 & 33.9 & $+0.9$ \\
PSVMA+        & 79.3 & 62.5 & 69.9 & 81.8 & 62.3 & 70.7 & $+0.8$ & 79.3 & 72.0 & 75.5 & 79.3 & 72.2 & 75.6 & $+0.1$ & 39.4 & 53.6 & 45.4 & 39.9 & 53.8 & 45.8 & $+0.4$ \\
ZeroDiff      & 88.1 & 61.7 & 72.6 & 83.6 & 68.9 & 75.5 & $+3.0$ & 75.8 & 70.0 & 72.7 & 73.0 & 75.6 & 74.3 & $+1.5$ & 34.7 & 36.1 & 35.4 & 35.0 & 37.1 & 36.0 & $+0.6$ \\
MSDN          & 69.6 & 70.4 & 70.0 & 70.2 & 72.9 & 71.5 & $+1.5$ & 66.5 & 71.4 & 68.8 & 68.0 & 71.8 & 69.8 & $+1.0$ & 31.0 & 42.8 & 36.0 & 32.1 & 42.7 & 36.6 & $+0.7$ \\
TransZero     & 78.1 & 63.1 & 69.8 & 77.8 & 67.6 & 72.4 & $+2.6$ & 66.1 & 70.6 & 68.3 & 69.8 & 72.5 & 71.2 & $+2.9$ & 30.8 & 36.2 & 33.3 & 32.8 & 38.7 & 35.5 & $+2.2$ \\
tf-VAEGAN     & 83.5 & 55.1 & 66.4 & 78.1 & 62.5 & 69.4 & $+3.0$ & 64.4 & 55.4 & 59.6 & 63.5 & 59.1 & 61.2 & $+1.7$ & 40.5 & 31.6 & 35.5 & 37.1 & 38.9 & 38.0 & $+2.5$ \\
HSVA          & 75.9 & 58.7 & 66.2 & 76.1 & 61.9 & 68.2 & $+2.0$ & 57.3 & 54.9 & 56.1 & 59.0 & 56.9 & 57.9 & $+1.8$ & 32.3 & 43.8 & 37.2 & 39.1 & 40.4 & 39.8 & $+2.6$ \\
FREE          & 82.8 & 53.8 & 65.2 & 77.6 & 62.8 & 69.4 & $+4.2$ & 63.6 & 55.2 & 59.1 & 61.9 & 59.5 & 60.7 & $+1.6$ & 36.7 & 35.3 & 36.0 & 35.4 & 39.7 & 37.4 & $+1.5$ \\
DAZLE         & 78.1 & 63.0 & 69.8 & 78.4 & 65.7 & 71.5 & $+1.7$ & 59.5 & 63.1 & 61.3 & 60.2 & 64.0 & 62.0 & $+0.8$ & 23.1 & 38.3 & 28.8 & 23.6 & 39.6 & 29.6 & $+0.8$ \\
CE-GZSL       & 91.1 & 20.7 & 33.7 & 91.2 & 23.2 & 37.0 & $+3.3$ & 67.2 & 59.6 & 63.2 & 65.4 & 64.7 & 65.0 & $+1.8$ & 27.0 & 39.4 & 32.0 & 33.1 & 36.7 & 34.8 & $+2.8$ \\
APN           & 78.9 & 59.3 & 67.7 & 77.7 & 61.2 & 68.5 & $+0.8$ & 63.8 & 66.4 & 65.1 & 63.3 & 68.2 & 65.7 & $+0.6$ & 29.7 & 38.0 & 33.3 & 30.0 & 38.3 & 33.7 & $+0.3$ \\
Composer      & 66.4 & 68.9 & 67.6 & 66.8 & 72.2 & 69.4 & $+1.8$ & 41.4 & 66.4 & 51.0 & 41.9 & 66.4 & 51.4 & $+0.4$ & 6.3 & 43.2 & 11.0 & 6.5 & 43.3 & 11.3 & $+0.3$ \\
f-CLSWGAN     & 76.6 & 49.2 & 59.9 & 68.7 & 58.8 & 63.4 & $+3.5$ & 60.5 & 44.2 & 51.1 & 57.5 & 49.4 & 53.2 & $+2.1$ & 38.9 & 27.7 & 32.3 & 34.8 & 35.4 & 35.1 & $+2.8$ \\
LsrGAN        & 75.3 & 48.3 & 58.8 & 66.6 & 57.6 & 61.8 & $+2.9$ & 58.8 & 39.9 & 47.6 & 52.7 & 48.4 & 50.5 & $+2.9$ & 40.6 & 22.6 & 29.1 & 34.4 & 33.0 & 33.7 & $+4.6$ \\
OntoZSL       & 71.0 & 30.4 & 42.6 & 59.6 & 46.3 & 52.1 & $+9.5$ & --- & --- & --- & --- & --- & --- & --- & --- & --- & --- & --- & --- & --- & --- \\
f-VAEGAN-D2   & 91.6 & 4.9 & 9.3 & 91.3 & 10.0 & 18.1 & $+8.7$ & 34.8 & 60.0 & 44.1 & 50.2 & 53.8 & 51.9 & $+7.9$ & 38.6 & 29.7 & 33.6 & 37.2 & 33.6 & 35.3 & $+1.8$ \\
ICIS          & 84.5 & 26.0 & 39.7 & 84.5 & 26.0 & 39.7 & $+0.0$ & 39.1 & 41.0 & 40.1 & 40.6 & 40.6 & 40.6 & $+0.5$ & 19.4 & 24.7 & 21.7 & 22.0 & 22.5 & 22.2 & $+0.5$ \\
\midrule
Mean          & 78.6 & 54.6 & 61.8 & 76.8 & 59.3 & 64.5 & $+2.8$ & 63.6 & 62.0 & 62.2 & 64.4 & 63.8 & 63.8 & $+1.6$ & 32.5 & 38.9 & 34.1 & 32.7 & 40.6 & 35.4 & $+1.3$ \\
Median        & 78.2 & 60.5 & 67.6 & 77.6 & 64.2 & 70.1 & $+2.3$ & 64.4 & 64.1 & 65.1 & 65.0 & 64.9 & 65.7 & $+1.4$ & 34.7 & 38.3 & 35.4 & 34.8 & 39.6 & 36.0 & $+0.8$ \\
Mean fold $\Delta H$ & \multicolumn{6}{c}{} & $+2.8$ & \multicolumn{6}{c}{} & $+1.7$ & \multicolumn{6}{c}{} & $+1.3$ \\
\midrule
$\tau_b$ (Val.\ vs.\ Test) & \multicolumn{7}{c}{0.844} & \multicolumn{7}{c}{0.905} & \multicolumn{7}{c}{0.867} \\
Methods that move & \multicolumn{7}{c}{15/22} & \multicolumn{7}{c}{10/21} & \multicolumn{7}{c}{12/21} \\
Pairs reversed (top 5 / all) & \multicolumn{7}{c}{3/10, 18/231} & \multicolumn{7}{c}{1/10, 10/210} & \multicolumn{7}{c}{0/10, 14/210} \\
\bottomrule
\end{tabular*}
\end{table}

\section{Shared class variation and paired differences}\label{app:shared_class}

This section supports the paired comparison of \mainsec{subsec:paired}. We examine the class component shared across methods and check how preserving between-method covariance affects the estimated variability of their differences. We use the comparison panels listed in Section~\ref{app:panels}: 22 methods on AWA2 and 21 on CUB and SUN. All results reuse the observed seed-0 partition, fitted models and validation-selected configurations.

\subsection{Shared variation across classes}

We combine the five folds into one method-by-class matrix, using each class's accuracy only in the fold where it is unseen. Its four seen-role observations are not used here. We decompose this accuracy $\acc_{mc}$ for method $m$ and class $c$ as
\begin{equation}
\acc_{mc}=\mu+\alpha_m+\beta_c+r_{mc},
\qquad
\mu=\overline{\mathrm{acc}}_{\cdot\cdot},
\qquad
\alpha_m=\overline{\mathrm{acc}}_{m\cdot}-\mu,
\qquad
\beta_c=\overline{\mathrm{acc}}_{\cdot c}-\mu.
\end{equation}
Here, $\mu$ is the mean over all methods and classes. The means $\overline{\mathrm{acc}}_{m\cdot}$ and $\overline{\mathrm{acc}}_{\cdot c}$ average over classes and methods, respectively. Thus, $\alpha_m$ describes the method's average level, $\beta_c$ the class effect shared across methods, and $r_{mc}$ their remaining interaction. With $M$ methods, the sums of squares (SS) quantify shared class variation and interaction:
\begin{equation}
SS_{\mathrm{class}}=M\sum_c\beta_c^2,
\qquad
SS_{\mathrm{interaction}}=\sum_{m,c}r_{mc}^2,
\qquad
R_{\mathrm{class}}=\frac{SS_{\mathrm{class}}}{SS_{\mathrm{class}}+SS_{\mathrm{interaction}}}.
\end{equation}

The shared class component, $100R_{\mathrm{class}}$, is the percentage of variation remaining after removing mean method effects that is associated with the common class effect. It exceeds $50\%$ in every dataset (Table~\ref{tab:shared_class}). The common term $\beta_c$ cancels in $\acc_{mc}-\acc_{m'c}$, motivating paired comparisons. This describes unseen-class accuracies, not the variance of $H$; class effects may also reflect their fold context, rather than intrinsic difficulty alone.

\begin{table}[htbp]
\centering
\caption{Shared class component of unseen-class accuracy. These are descriptive sums of squares for the observed classes, methods and partition.}
\label{tab:shared_class}
\begin{tabular}{@{}lrrr@{}}
\toprule
Dataset & Methods & Classes & Shared class component \\
\midrule
AWA2 & 22 & 50 & $57.5\%$ \\
CUB & 21 & 200 & $50.9\%$ \\
SUN & 21 & 717 & $53.8\%$ \\
\bottomrule
\end{tabular}
\end{table}

\subsection{Effect of preserving between-method covariance}

For each method pair, we compare two first-order approximations to the SD of its difference in $H_{\mathrm{CV}}$. Both retain the dependence between $S$ and $U$ within each method. The paired approximation also retains the covariance between methods; the control removes only this between-method covariance.

For $h(S,U)=2SU/(S+U)$, the derivatives are $\partial h/\partial S=2U^2/(S+U)^2$ and $\partial h/\partial U=2S^2/(S+U)^2$. We combine these derivatives with the class contributions to the aggregate $S$ and $U$. Centering the resulting class influences within each outer-unseen group gives the first-order covariance matrix $C$ under the stratified bootstrap. The two approximations for pair $(m,m')$ are
\begin{equation}
\widehat{\mathrm{SD}}_{\mathrm{paired}}(\Delta_{mm'})
=\sqrt{C_{mm}+C_{m'm'}-2C_{mm'}},
\qquad
\widehat{\mathrm{SD}}_{\mathrm{no\ cross\ covariance}}(\Delta_{mm'})
=\sqrt{C_{mm}+C_{m'm'}}.
\end{equation}

The reference is the empirical SD of the exact, nonlinear differences from the 10,000 saved bootstrap replicates. Each replicate uses common class weights across methods and across each class's seen and unseen observations, recomputes $S$ and $U$, and recomposes $H$. We measure each approximation's absolute error against that reference and average over the 231, 210 and 210 pairs in AWA2, CUB and SUN, respectively.

\begin{figure}[htbp]
\centering
\includegraphics[width=0.85\textwidth]{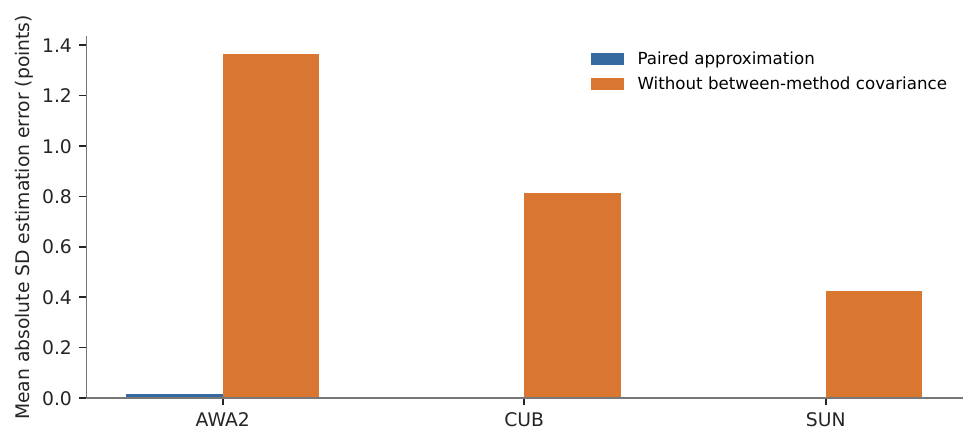}
\caption{Mean absolute error, in percentage points, of first-order estimates of the bootstrap SD of pairwise $H_{\mathrm{CV}}$ differences. The reference uses the same 10,000 joint seen/unseen class-bootstrap replicates as the main paired analysis. The paired approximation preserves between-method covariance; the control omits it while retaining within-method seen/unseen dependence. Values are estimation errors, not the SDs themselves. Panels contain 22, 21 and 21 methods on AWA2, CUB and SUN.}
\label{fig:shared_class_e03}
\end{figure}

Preserving covariance gives a smaller estimation error for every pair in this check. Its mean absolute error is $0.015$ versus $1.364$ points on AWA2, $0.006$ versus $0.814$ on CUB and $0.003$ versus $0.424$ on SUN (Fig.~\ref{fig:shared_class_e03}). Across the saved nonlinear bootstrap replicates themselves, preserving between-method covariance reduces pairwise standard errors by $1 - s_{mm'}/\sqrt{s_m^2+s_{m'}^2}$, averaging $35.2\%$ on AWA2, $43.2\%$ on CUB and $41.2\%$ on SUN ($35\%$, $43\%$ and $41\%$ in \mainsec{subsec:paired}), where $s_{mm'}$ is the paired bootstrap SD of $\Hcv^m-\Hcv^{m'}$ and $s_m, s_{m'}$ are the marginal bootstrap SDs of $\Hcv^m$ and $\Hcv^{m'}$. Thus, accounting for dependence both narrows the paired bands and approximates the observed bootstrap variability accurately.

This is an internal check: the approximations and the bootstrap reference use the same observed accuracies, so it does not validate the coverage of the simultaneous bands. The results use the same joint seen/unseen resampling and comparison panels as the main simultaneous-band analysis.

\section{\texorpdfstring{Variance components and image sampling}{Variance components and image sampling}}\label{app:variance_components}

This section details the class-choice share and the image-sampling bound of \mainsec{subsec:limits}. Both use the 10 best PS methods of each dataset (Section~\ref{app:panels}), the observed seed-0 partition and the validation-selected configurations.

\subsection{\texorpdfstring{Class-choice share}{Class-choice share}}

Let $H_m^i$ be the score of method $m=1,\ldots,M$ on fold $i=1,\ldots,F$, with $M=10$ and $F=5$, and let $\bar H_{m\cdot}$, $\bar H_{\cdot i}$ and $\bar H$ denote its means over folds, over methods and over both. The decomposition $H_m^i=\mu+\alpha_m+\phi_i+r_{mi}$ in \maineq{eq:fold_decomposition} is a two-way layout with one observation per cell, so the interaction $r_{mi}$ cannot be separated from residual error. The mean squares for methods and for the interaction are
\begin{equation}
\mathrm{MS}_{m}=\frac{F}{M-1}\sum_{m}\left(\bar H_{m\cdot}-\bar H\right)^2,
\qquad
\mathrm{MS}_{mf}=\frac{1}{(M-1)(F-1)}\sum_{m,i}\left(H_m^i-\bar H_{m\cdot}-\bar H_{\cdot i}+\bar H\right)^2,
\end{equation}
and the usual expected-mean-square estimators of the two variance components are
\begin{equation}
\hat\sigma^2_{mf}=\mathrm{MS}_{mf},
\qquad
\hat\sigma^2_{m}=\max\left\{\frac{\mathrm{MS}_{m}-\mathrm{MS}_{mf}}{F},\,0\right\}.
\end{equation}
When $\mathrm{MS}_{m}>\mathrm{MS}_{mf}$, substituting them in $\lambda=\sigma^2_{mf}/(\sigma^2_{m}+\sigma^2_{mf})$ gives
\begin{equation}
1-\hat\lambda=\frac{\mathrm{MS}_{m}-\mathrm{MS}_{mf}}{\mathrm{MS}_{m}+(F-1)\,\mathrm{MS}_{mf}},
\end{equation}
the single-measure consistency intraclass correlation, ICC(3,1) in the notation of Shrout and Fleiss~\cite{shrout1979intraclass} and ICC(C,1) in that of McGraw and Wong~\cite{mcgraw1996forming}, with methods as targets and folds as judges. In generalizability theory, $1-\lambda$ is the coefficient for relative decisions, here the ordering of methods, based on a single condition of the fold facet~\cite{brennan2001generalizability}. The fold effect $\phi_i$ does not enter it because it does not affect relative decisions.

A ranking based on the average of $F'$ folds divides the fold-specific variance by $F'$, which gives the projection
\begin{equation}
\lambda(F')=\frac{\sigma^2_{mf}/F'}{\sigma^2_{m}+\sigma^2_{mf}/F'}.
\end{equation}
With $F'=5$, the projected class-choice share $\lambda(5)$ falls from 66\% to 28\% on AWA2, from 34\% to 9\% on CUB and from 3\% to 0.7\% on SUN (Table~\ref{tab:decomposition}). The projection is approximate for two reasons. It averages per-fold $H$, whereas $H_{\mathrm{CV}}$ recomposes $H$ from averaged accuracies, and it treats folds as independent draws of class sets, whereas our folds partition the same classes. The estimates also rest on few observations, with $M-1=9$ and $(M-1)(F-1)=36$ degrees of freedom, and should be read as indicative.

\begin{table}[htbp]
\centering
\caption{Variance components of the per-fold $H$ of the 10 best PS methods, in points. $\sigma_{m}$: SD of the stable method advantages; $\sigma_{mf}$: SD of the fold-specific deviations; $\lambda$: class-choice share of a single-fold ranking; $\lambda(5)$: its projection to the average of five folds.}
\label{tab:decomposition}
\begin{tabular}{@{}lrrrr@{}}
\toprule
Dataset & $\sigma_{m}$ & $\sigma_{mf}$ & $\lambda$ & $\lambda(5)$ \\
\midrule
AWA2 & 2.0 & 2.8 & 66\% & 28\% \\
CUB  & 2.3 & 1.6 & 34\% & 9\% \\
SUN  & 4.2 & 0.8 &  3\% & 0.7\% \\
\bottomrule
\end{tabular}
\end{table}

\subsection{\texorpdfstring{Bound on image-sampling variance}{Bound on image-sampling variance}}

Let $\acc_m(c)$ be the accuracy of method $m$ on an unseen class $c$ with $N_c$ test images, and $p_{mc}$ its expected value. If the images are independent draws, $\operatorname{Var}\{\acc_m(c)\}=p_{mc}(1-p_{mc})/N_c$, and for two methods
\begin{equation}
\operatorname{Var}\{\acc_m(c)-\acc_n(c)\}=\frac{p_{mc}(1-p_{mc})+p_{nc}(1-p_{nc})}{N_c}-2\operatorname{Cov}\{\acc_m(c),\acc_n(c)\}.
\end{equation}
If the covariance is non-negative, dropping it gives an upper bound. Averaged over the $M(M-1)/2$ method pairs, the remaining term equals $2\overline{p(1-p)}/N_c$, where the bar denotes the mean over methods. Because $p(1-p)$ is concave, this is at most $2p_c(1-p_c)/N_c$, with $p_c$ the mean accuracy of the methods on class $c$, which we evaluate at its observed value.

We compare this bound with the method $\times$ class interaction within each fold. For fold $i$, we decompose the matrix of accuracies of the $M$ methods on the classes of $\mathcal{U}_{\mathrm{out}}^i$ as in Section~\ref{app:shared_class}, and take the residual mean square $\hat\sigma^2_{mc,i}$ (with $(M-1)(|\mathcal{U}_{\mathrm{out}}^i|-1)$ degrees of freedom) as the interaction variance. The interaction enters the difference between two methods as $r_{mc}-r_{nc}$, whose variance is $2\sigma^2_{mc}$. Canceling the common factor of $2$, the reported share is
\begin{equation}
\frac{\displaystyle\frac{1}{F}\sum_{i}\frac{1}{|\mathcal{U}_{\mathrm{out}}^i|}\sum_{c\in\mathcal{U}_{\mathrm{out}}^i}\frac{p_c(1-p_c)}{N_c}}{\displaystyle\frac{1}{F}\sum_{i}\hat\sigma^2_{mc,i}}.
\end{equation}
The residual mean square already contains the sampling noise, so this ratio bounds the share of the interaction that image sampling can explain. Under positive error covariance the bound is conservative and overstates that share; under negative covariance it is not a bound. Table~\ref{tab:image_bound} gives the result for each dataset.

\begin{table}[htbp]
\centering
\caption{Upper bound on the share of the method $\times$ class interaction among the 10 best PS methods that image sampling can explain, under non-negative error covariance.}
\label{tab:image_bound}
\begin{tabular}{@{}lrr@{}}
\toprule
Dataset & Test images per unseen class (median) & Bound \\
\midrule
AWA2 & 728 & 1\% \\
CUB  & about 60 & 11\% \\
SUN  & about 20 & 48\% \\
\bottomrule
\end{tabular}
\end{table}

\section{Additional sensitivity to evaluation composition}\label{app:additional_sensitivity}

We complement the paired comparison and the class-count analysis of \mainsec{subsec:pairwise_results} and \mainsec{subsec:sensitivity_results} with a class-mask consistency check and two summaries of evaluation composition. The summaries measure average ranking and score changes under class masks, and the effect of aggregating fewer outer folds. All analyses use the comparison panels listed in Section~\ref{app:panels} and the observed seed-0 partition. Models, predictions and validation-selected configurations remain fixed; no new training or model selection is performed.

\subsection{\texorpdfstring{Consistency of paired bands under class masks}{Consistency of paired bands under class masks}}

We compare each pairwise difference with its direction in the full, five-fold evaluation. We use 5,000 common masks that retain about half of the unseen classes, with $S$, models and candidate labels fixed. We check only the direction of the differences, without recomputing the bands.

\begin{table}[htbp]
\centering
\caption{Order reversals under 5,000 common class masks that retain about half of the unseen classes (25/50 on AWA2, 100/200 on CUB, 360/717 on SUN). Pairs are split by whether their original simultaneous band excludes zero. Each cell gives the number of distinct pairs reversing in at least one mask, divided by the number in that group. Parentheses give the percentage within the group. The bands are not recomputed.}
\label{tab:sensitivity_reversals}
\small
\setlength{\tabcolsep}{5pt}
\begin{tabular}{@{}lrr@{}}
\toprule
 & \multicolumn{2}{c}{Pairs reversing in at least one mask} \\
\cmidrule(l){2-3}
Dataset & Resolved & Unresolved \\
\midrule
AWA2 & 0/107 (0.0\%) & 116/124 (93.5\%) \\
CUB & 1/172 (0.6\%) & 30/38 (78.9\%) \\
SUN & 0/172 (0.0\%) & 24/38 (63.2\%) \\
\bottomrule
\end{tabular}
\end{table}

Table~\ref{tab:sensitivity_reversals} separates pairs resolved by the original simultaneous bands from those left unresolved. On AWA2 and SUN, no resolved pair reverses in any mask. On CUB, one resolved pair reverses in one of the 5,000 masks: PSVMA $-$ APN, a difference of $+4.42$ points whose band, $[+0.02, +8.82]$, barely excludes zero. In that mask, APN leads by $0.88$ points. Among unresolved pairs, 116 of 124 reverse at least once on AWA2, 30 of 38 on CUB and 24 of 38 on SUN.

This is a descriptive consistency check, not a validation of the bands\textquotesingle{} coverage. The masks reuse the observed classes and fitted models, and the original bands are not recomputed. The check only asks whether a difference changes sign; it does not require that masked differences remain resolved.

\FloatBarrier
\subsection{Average ranking and score changes under class masks}

We reuse the 5,000 common masks per size described in \mainsec{subsec:method_sensitivity}. For each mask, we compute the fraction of all method pairs whose order reverses relative to the full evaluation. We average this fraction over masks. Unlike Table~\ref{tab:sensitivity_reversals}, which counts distinct pairs reversing at least once, this quantity measures how much of the ranking changes in an average mask. We also average $|H_m^{(b)}-H_m^{\mathrm{full}}|$ over methods $m$ and masks $b$, where $H_m^{(b)}$ is the recomposed score under mask $b$.

\begin{table}[htbp]
\centering
\caption{Average sensitivity under common unseen-class masks. Retained: target percentage retained within each fold, rounded upwards; classes: total retained across the five folds. Reversed pairs: percentage of all method pairs reversing order, averaged over 5,000 masks. Mean $|\Delta H|$: absolute score change averaged over methods and masks, in percentage points. All five folds contribute; $S$ and candidate labels remain unchanged.}
\label{tab:additional_class_sensitivity}
\small
\begin{tabular}{@{}lrrrr@{}}
\toprule
Dataset & Retained (\%) & Classes & Reversed pairs (\%) & Mean $|\Delta H|$ \\
\midrule
AWA2 & 10 & 5 & 17.83 & 6.68 \\
AWA2 & 20 & 10 & 13.87 & 4.37 \\
AWA2 & 25 & 15 & 11.33 & 3.41 \\
AWA2 & 50 & 25 & 7.87 & 2.18 \\
AWA2 & 75 & 40 & 4.00 & 1.10 \\
AWA2 & 90 & 45 & 2.76 & 0.73 \\
\midrule
CUB & 10 & 20 & 5.74 & 1.95 \\
CUB & 20 & 40 & 4.08 & 1.30 \\
CUB & 25 & 50 & 3.64 & 1.12 \\
CUB & 50 & 100 & 2.51 & 0.64 \\
CUB & 75 & 150 & 1.74 & 0.37 \\
CUB & 90 & 180 & 1.16 & 0.21 \\
\midrule
SUN & 10 & 75 & 4.35 & 0.78 \\
SUN & 20 & 145 & 3.31 & 0.53 \\
SUN & 25 & 180 & 3.00 & 0.46 \\
SUN & 50 & 360 & 1.90 & 0.26 \\
SUN & 75 & 540 & 1.10 & 0.15 \\
SUN & 90 & 647 & 0.60 & 0.09 \\
\bottomrule
\end{tabular}
\end{table}

AWA2 shows larger average ranking and score changes than CUB and SUN (Table~\ref{tab:additional_class_sensitivity}). With approximately half of the unseen classes retained, the mean fraction of reversed pairs is $7.87\%$ on AWA2, $2.51\%$ on CUB and $1.90\%$ on SUN. The corresponding mean absolute changes in $H$ are $2.18$, $0.64$ and $0.26$ points. These summaries describe the extent of changes, whereas the main paired analysis establishes which original differences are supported. Smaller score changes do not by themselves imply that a comparison is resolved.

\FloatBarrier
\subsection{Aggregating fewer outer folds}

We retain every class within each selected fold and enumerate all non-empty subsets $I\subseteq\{1,\ldots,5\}$. There are five single folds, 10 pairs, 10 triples, five groups of four and the full set. For each method, we average $S$ and $U$ over the selected folds and recompose $H$:
\begin{equation}\label{eq:subset_H}
S_m(I)=\frac{1}{|I|}\sum_{i\in I}S_m^{\,i},
\qquad
U_m(I)=\frac{1}{|I|}\sum_{i\in I}U_m^{\,i},
\qquad
H_m(I)=\frac{2S_m(I)U_m(I)}{S_m(I)+U_m(I)}.
\end{equation}
We set $H_m(I)=0$ when the denominator is zero. This is not the mean of the fold-specific harmonic means. For each subset size, we count how often its leader matches the leader of the full five-fold aggregate. No ties occur.

We also check whether any pair resolved by the original simultaneous bands of \mainsec{subsec:pairwise_results} reverses its order in at least one fold subset. We check only the direction of its score difference; we do not recompute the bands or test whether resolution persists.

\begin{table}[htbp]
\centering
\caption{Sensitivity to the folds aggregated. Leader agreement: number of subsets whose leader matches the full five-fold leader, divided by the number of subsets of that size. Reversing resolved pairs: distinct pairs whose original simultaneous band excluded zero but whose order reverses in at least one subset. The original numbers of resolved pairs are 107, 172 and 172 on AWA2, CUB and SUN. The five-fold row agrees with the reference by construction.}
\label{tab:additional_fold_sensitivity}
\small
\begin{tabular}{@{}rcccccc@{}}
\toprule
& \multicolumn{3}{c}{Leader agreement} & \multicolumn{3}{c}{Reversing resolved pairs} \\
\cmidrule(lr){2-4}\cmidrule(lr){5-7}
Folds & AWA2 & CUB & SUN & AWA2 & CUB & SUN \\
\midrule
1 & 1/5 & 4/5 & 4/5 & 4 & 3 & 3 \\
2 & 3/10 & 9/10 & 10/10 & 1 & 1 & 0 \\
3 & 4/10 & 10/10 & 10/10 & 0 & 0 & 0 \\
4 & 4/5 & 5/5 & 5/5 & 0 & 0 & 0 \\
5 & 1/1 & 1/1 & 1/1 & 0 & 0 & 0 \\
\bottomrule
\end{tabular}
\end{table}

Agreement with the full-aggregate leader increases with the number of folds in these observed subsets (Table~\ref{tab:additional_fold_sensitivity}). On AWA2, only one individual fold selects DEDN, the full-aggregate leader, and one of the five four-fold subsets still selects another method. CUB and SUN reach complete leader agreement across all three-fold subsets. Some originally resolved pairs reverse in individual folds: four on AWA2 and three each on CUB and SUN. With two folds, one pair reverses on AWA2, one on CUB and none on SUN; no such pair reverses with three or four folds. Thus, aggregation affects both the identity of the leader and the direction of some pairwise differences.

These are descriptive comparisons among overlapping subsets of existing folds, not independent repetitions. The full aggregate is an observed reference, not ground truth. Unlike the class-mask analysis, selecting fewer folds changes which fitted models contribute and omits their complete seen/unseen evaluations. The results therefore describe different perturbations and do not establish a universal minimum number of folds, guarantees for new partitions, or the persistence of statistical separation.

\FloatBarrier
\subsection{Disjoint two-fold aggregates}\label{app:disjoint_two_fold}

\mainsec{subsec:sensitivity_results} compares single-fold rankings against disjoint two-fold aggregates without relying on a variance-component model. Formally, omitting each outer fold $k\in\{1,\ldots,5\}$ in turn leaves four folds that admit $\frac{1}{2}\binom{4}{2}=3$ unordered partitions into two disjoint pairs $\{I,J\}$ with $|I|=|J|=2$ and $I\cap J=\varnothing$, giving $\binom{5}{1}\times 3=15$ non-overlapping two-fold splits in total (for instance, $I=\{1,2\}$ against $J=\{3,4\}$ when $k=5$). Within each pair, every method $m$ in the 10-best-PS panel is scored by its recomposed aggregate $H_m(I)$ and $H_m(J)$ from (\ref{eq:subset_H}), and concordance is measured as the fraction of the $\binom{10}{2}=45$ method pairs placed in the same order by $H_{\cdot}(I)$ and $H_{\cdot}(J)$. Averaged across all 15 splits---and contrasted with the average pairwise concordance across all $\binom{5}{2}=10$ pairs of single outer folds ($|I|=|J|=1$)---concordance increases from 64\% to 71\% on AWA2 ($+7$ points), from 76\% to 79\% on CUB ($+3$ points) and from 90\% to 91\% on SUN ($+1$ point). Because each two-fold subset evaluates only $2/5$ of the dataset's classes in the unseen role (20, 80 and 286--288 unseen classes on AWA2, CUB and SUN, respectively), whereas $\Hcv$ evaluates all $K$ classes, this comparison provides a conservative model-free check on the stability gained from full five-fold rotation.

\FloatBarrier
\subsection{Seen and unseen contributions to paired uncertainty}

Aggregating five folds narrows the paired bands less on SUN (43\%) than on AWA2 (55\%) and CUB (53\%). We split the bootstrap variance of each difference between leaders into a seen part, an unseen part and their covariance. We recompute $H$ in each replicate while holding $S$ or $U$ at its observed value (Table~\ref{tab:seen_unseen}).

In a single fold, the seen part carries 10\% of the variance on AWA2 and CUB, but 53\% on SUN. With $S$ held fixed, the aggregate standard error falls to 0.44--0.45 of the single-fold one in all three datasets. This is expected for disjoint unseen groups under this resampling scheme, since $1/\sqrt{5}=0.447$. With $U$ held fixed, it falls only to 0.58--0.66. Each class is seen in four of the five folds, so its seen contributions are correlated across folds. On SUN, a positive seen--unseen covariance adds 16\% of the aggregate variance. Both effects explain why rotation helps SUN less.

\begin{table}[htbp]
\centering
\caption{Seen and unseen contributions to the bootstrap variance of a difference in $H$ between two of the five leaders. Ratio: median over the 10 pairs of the five-fold standard error divided by the mean single-fold standard error.}
\label{tab:seen_unseen}
\small
\begin{tabular}{@{}lrrrr@{}}
\toprule
 & Seen share & Ratio & Ratio, & Ratio, \\
Dataset & (one fold) & (full) & $S$ fixed & $U$ fixed \\
\midrule
AWA2 & 9.7\%  & 0.449 & 0.437 & 0.663 \\
CUB  & 10.4\% & 0.477 & 0.442 & 0.623 \\
SUN  & 53.2\% & 0.570 & 0.447 & 0.584 \\
\bottomrule
\end{tabular}
\end{table}

\section{Class relations in AWA2}\label{app:twins}

This appendix examines what makes an AWA2 class easy or hard in the unseen role. With only 10 unseen classes per fold, the role of a class's most similar class can change its unseen accuracy from fold to fold. We use each class's accuracy in its unseen fold and its mean accuracy across the four folds where it is seen.

We define a class's \textbf{semantic twin} as the most similar of the other 49 classes, measured by cosine similarity between their attribute vectors. Its \textbf{visual twin} is defined using cosine similarity between class-mean ResNet-101 features. Two classes are \textbf{reciprocal twins} in a given space if each is the other's twin. These definitions use all 50 classes, independently of their fold assignments.

Semantic and visual twins coincide for 24 of the 50 classes. Among the remaining 26, the semantic twin is still among the five nearest visual neighbors for 18 classes. Thus, the two spaces show substantial neighborhood agreement, although their nearest neighbors do not always coincide. The results below hold in both spaces. We report them with the semantic twin.

\begin{figure}[htbp]
\centering
\includegraphics[width=\textwidth]{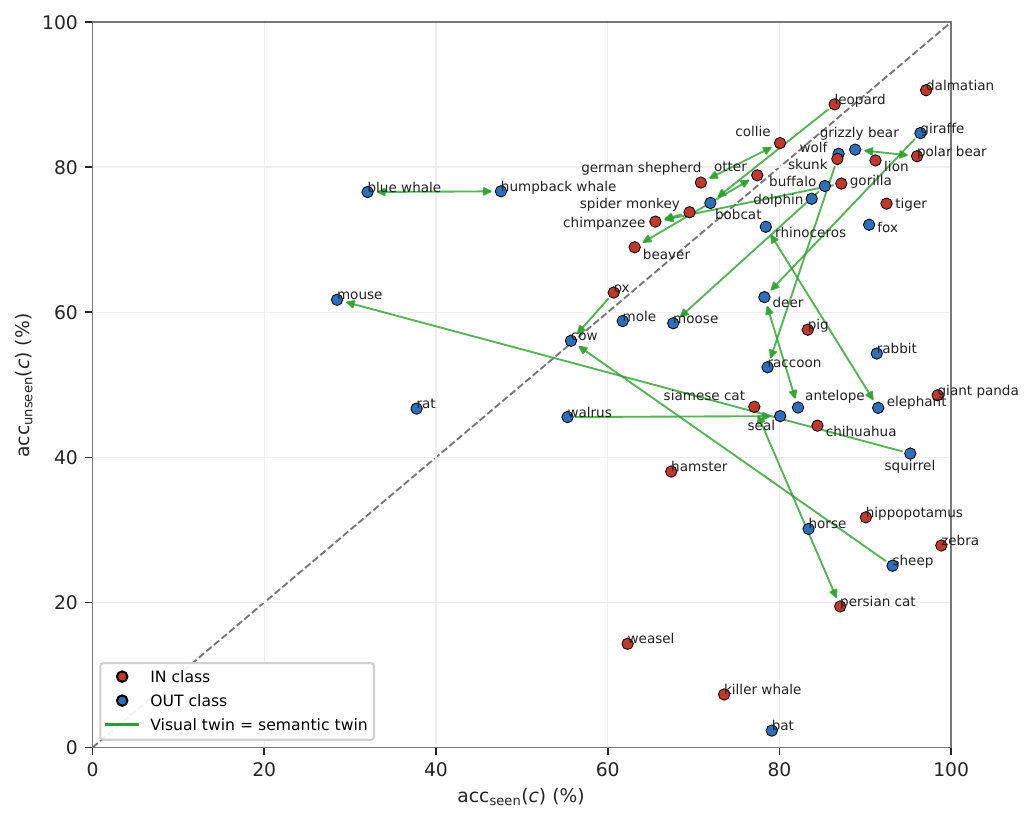}
\caption{AWA2. Accuracy of each class when seen against its accuracy when unseen, averaged over methods, as in \mainfig{fig:inflation_scatter}. An arrow joins a class to its twin when its visual twin and its semantic twin are the same class (24 of 50). A double arrow marks reciprocal twins. }
\label{fig:twins}
\end{figure}

\begin{figure}[htbp]
\centering
\includegraphics[width=\textwidth]{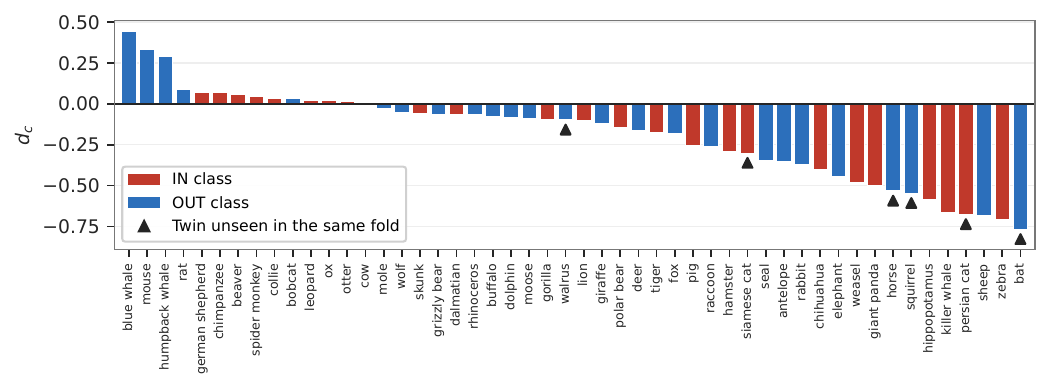}
\caption{AWA2. Role penalty $d_c$ of the 50 classes, sorted. Triangles: the six classes that are unseen in the same fold as their semantic twin.}
\label{fig:dc_bars}
\end{figure}

\paragraph{Unseen accuracy is higher for classes whose semantic twin is seen.}
For 44 classes, the twin has the opposite role in the fold where the class is unseen. For the other 6 classes, the twin is also unseen in that fold, so the two are unseen together. The first group has an unseen accuracy of $0.63$, and the second only $0.31$ ($+0.32$, 95\% CI $[0.18, 0.46]$, $p<0.001$). These six classes are not harder in general: when seen, both groups have about the same accuracy ($0.77$ and $0.80$). In Fig.~\ref{fig:dc_bars}, four of the six classes are among the 10 largest role penalties, and five of the six are in the worse half.

\begin{figure}[htbp]
\centering
\includegraphics[width=\textwidth]{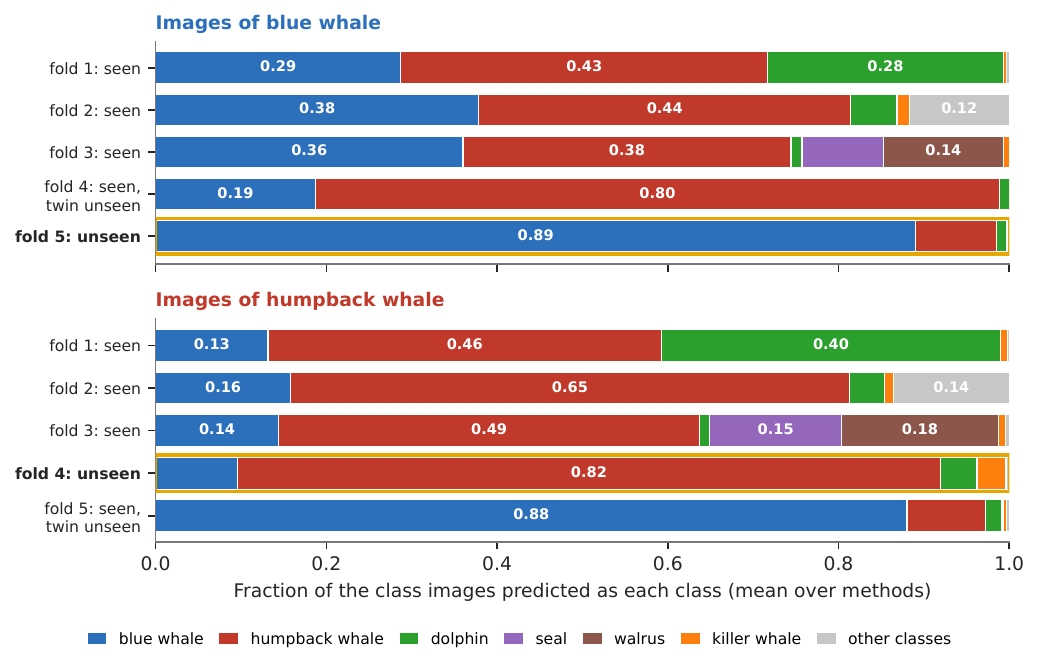}
\caption{AWA2. Classes predicted for the images of blue whale (top) and humpback whale (bottom) in each fold, averaged over methods. Framed: the fold where that whale is unseen. Epochs are selected by the highest test $H$ (see text for the validation-selected check).}
\label{fig:whales}
\end{figure}

\paragraph{The unseen twin takes images from the seen twin.}
With validation-selected models, the accuracy of the seen twin is $0.77$ in its other seen folds and $0.63$ when its twin is unseen. The predictions show where those images go. As in public GZSL releases, here we select each method's epoch by its highest test $H$. GZSL methods tend to predict unseen classes: $81\%$ of the errors on seen classes go to the 10 unseen classes of the fold, while only $20\%$ would go there without this bias. Validation-selected models show the same pattern. The two whales are a clear example (Fig.~\ref{fig:whales}): high unseen accuracy coexists with substantial confusion of the seen twin with the unseen class, which reduces seen accuracy.

\begin{table}[htbp]
\centering
\caption{AWA2. Spearman correlation between the similarity of each class to its twin and its accuracy (50 classes), in semantic and visual space. $p$-values in parentheses.}
\label{tab:twin_similarity}
\small
\begin{tabular}{@{}lcc@{}}
\toprule
Similarity to the twin vs. & Semantic & Visual \\
\midrule
$d_c$ & $+0.44$ ($0.001$) & $+0.22$ ($0.117$) \\
$\operatorname{acc}_{\mathrm{unseen}}(c)$ & $+0.21$ ($0.145$) & $-0.29$ ($0.041$) \\
$\operatorname{acc}_{\mathrm{seen}}(c)$ & $-0.39$ ($0.005$) & $-0.71$ ($<0.001$) \\
\bottomrule
\end{tabular}
\end{table}

\paragraph{The more similar the twin, the lower the seen accuracy.} In both spaces, classes with a more similar twin have a lower accuracy when seen, and the effect is strong in visual space (Table~\ref{tab:twin_similarity}). Two very similar classes compete for the same images. In semantic space, a more similar twin also means a smaller role penalty.%

In short, twin relations shape which classes are easy in the unseen role and why unseen accuracy varies across folds. Unseen classes whose semantic twin is seen achieve higher unseen accuracy than those whose twin is also unseen. Seen twins, in turn, lose images to their unseen counterpart. These effects do not by themselves explain why AWA2 cannot rank its leaders. The same instability appears in CUB when it is scored on 10 classes, as \mainsec{subsec:sensitivity_results} shows. Role rotation makes these relations visible, because every class is observed in both roles.

\section{ImageNet-1K synset mapping and overlap of SUN unseen classes}
\label{app:sun_imagenet}

ImageNet-1K~\cite{deng2009imagenet} contains three scene categories that overlap the unseen set of the SUN PS, there split by viewpoint: \emph{church} (SUN: church\_indoor, church\_outdoor), \emph{monastery} (SUN: monastery\_outdoor) and \emph{mosque} (SUN: mosque\_indoor, mosque\_outdoor). The PS assigns church\_indoor, monastery\_outdoor and mosque\_indoor to the unseen set, while church\_outdoor and mosque\_outdoor are seen. Since the ResNet-101 backbone that produces the standard features was trained on ImageNet-1K, the backbone may already recognize these ``unseen'' classes.

To measure this overlap, we classify the 20 SUN images of each class with the ImageNet-1K classifier of a ResNet-101~\cite{he2016deep} (torchvision \texttt{IMAGENET1K\_V1}, resize 256, center crop 224) and count a hit when the corresponding ImageNet synset is among the top-$k$ predictions (Table~\ref{tab:sun_imagenet}).

\begin{table}[htbp]
\centering
\caption{Top-$k$ accuracy (\%) of the ImageNet-1K ResNet-101 classifier on the five SUN viewpoint classes corresponding to the three ImageNet-1K synsets that overlap the SUN PS unseen set ($n=20$ images per class). The last column gives the most frequent top-1 prediction.}
\label{tab:sun_imagenet}
\begin{tabular}{llcccl}
\toprule
SUN class & PS role & Top-1 & Top-3 & Top-5 & Most frequent top-1 \\
\midrule
church\_indoor     & unseen & 25.0 & 65.0  & 90.0  & altar \\
church\_outdoor    & seen   & 70.0 & 100.0 & 100.0 & church \\
monastery\_outdoor & unseen & 55.0 & 90.0  & 90.0  & monastery \\
mosque\_indoor     & unseen & 0.0  & 15.0  & 55.0  & vault \\
mosque\_outdoor    & seen   & 80.0 & 85.0  & 85.0  & mosque \\
\bottomrule
\end{tabular}
\end{table}

\paragraph{church\_indoor.} The PS places church\_indoor in the unseen set, but the ImageNet \emph{church} synset (\texttt{n03028079}) contains both exterior and interior views. The overlap is visible in the table: \emph{church} is in the top-5 for 90\% of the church\_indoor images and in the top-3 for 65\%, even though the most frequent top-1 is a related interior object (\emph{altar}).

\paragraph{monastery\_outdoor.} ImageNet's \emph{monastery} synset (\texttt{n03781244}) has no viewpoint suffix, but most of its images are exterior views and therefore match SUN's monastery\_outdoor. This is the clearest case of overlap: 55\% top-1 and 90\% top-3 accuracy on a class that is supposed to be unseen.

\paragraph{mosque\_indoor.} Most images of the ImageNet \emph{mosque} synset (\texttt{n03788195}) are exterior views, which matches the seen class mosque\_outdoor (80\% top-1). Interior views are not recognized: mosque\_indoor gets 0\% top-1 and 15\% top-3, and its most frequent prediction is an architectural element (\emph{vault}). The backbone therefore has little prior knowledge of this class: mosque\_indoor is IN under the synset criterion we adopt, but its overlap is weak in practice.

\paragraph{Complete IN synset mapping.} Table~\ref{tab:in_synsets} lists all benchmark classes classified as IN under exact WordNet synset match to ImageNet-1K (24 on AWA2, 3 on CUB, and 53 across 42 synsets on SUN), which also defines the synsets excluded when retraining the IN-free ResNet-101 backbones of Sections~\ref{app:inout_backbones} and~\ref{app:strict_gzsl}. Among our 22 evaluated methods, 20 use visual backbones pretrained exclusively on ImageNet-1K (17 ResNet-101 methods plus DeiT-B/16 in ZSLViT, GPaCo ViT-B/16 with ResNet-101 in ZeroDiff, and VMamba-S in ZeroMamba), whereas PSVMA and PSVMA+ initialize their ViT-B/16 from ImageNet-21K weights fine-tuned on ImageNet-1K.

\begin{table}[htbp]
\centering
\caption{Benchmark classes matching ImageNet-1K WordNet synsets (IN group). Slashes group multiple SUN viewpoint classes sharing one ImageNet-1K synset; $^{*}$ marks classes assigned to the unseen set in the PS of Xian \textit{et al.}~\cite{xian18ugly}.}
\label{tab:in_synsets}
\footnotesize
\renewcommand{\arraystretch}{1.25}
\begin{tabular}{@{}lc p{0.74\textwidth}@{}}
\toprule
Dataset & Classes / Synsets & Matching benchmark classes (ImageNet-1K WordNet ID) \\
\midrule
AWA2 & 24 / 24 & \raggedright \texttt{killer whale} (\texttt{n02071294}), \texttt{chihuahua} (\texttt{n02085620}), \texttt{collie} (\texttt{n02106030}), \texttt{german shepherd} (\texttt{n02106662}), \texttt{dalmatian} (\texttt{n02110341}), \texttt{persian cat} (\texttt{n02123394}), \texttt{siamese cat} (\texttt{n02123597}), \texttt{leopard} (\texttt{n02128385}), \texttt{lion} (\texttt{n02129165}), \texttt{tiger} (\texttt{n02129604}), \texttt{polar bear} (\texttt{n02134084}), \texttt{hamster} (\texttt{n02342885}), \texttt{beaver} (\texttt{n02363005}), \texttt{zebra} (\texttt{n02391049}), \texttt{pig} (\texttt{n02395406}), \texttt{hippopotamus} (\texttt{n02398521}), \texttt{ox} (\texttt{n02403003}), \texttt{weasel} (\texttt{n02441942}), \texttt{otter} (\texttt{n02444819}), \texttt{skunk} (\texttt{n02445715}), \texttt{gorilla} (\texttt{n02480855}), \texttt{chimpanzee} (\texttt{n02481823}), \texttt{spider monkey} (\texttt{n02493793}), \texttt{giant panda} (\texttt{n02510455}). \tabularnewline
CUB & 3 / 3 & \raggedright \texttt{European\_Goldfinch} (\texttt{n01531178}), \texttt{Indigo\_Bunting} (\texttt{n01537544}), \texttt{Red\_breasted\_Merganser} (\texttt{n01855032}). \tabularnewline
SUN & 53 / 42 & \raggedright \texttt{bakery\_shop} (\texttt{n02776631}), \texttt{barn} (\texttt{n02793495}), \texttt{lighthouse} (\texttt{n02814860}), \texttt{boathouse} (\texttt{n02859443}), \texttt{bookstore} (\texttt{n02871525}), \texttt{seawall} (\texttt{n02894605}), \texttt{butchers\_shop} (\texttt{n02927161}), \texttt{carrousel} (\texttt{n02966193}), \texttt{castle} (\texttt{n02980441}), \texttt{church\_indoor}$^{*}$/\allowbreak\texttt{church\_outdoor} (\texttt{n03028079}), \texttt{movie\_theater\_indoor}/\allowbreak\texttt{movie\_theater\_outdoor} (\texttt{n03032252}), \texttt{candy\_store} (\texttt{n03089624}), \texttt{dam} (\texttt{n03160309}), \texttt{dock} (\texttt{n03216828}), \texttt{oilrig} (\texttt{n03240683}), \texttt{fountain} (\texttt{n03388043}), \texttt{greenhouse\_indoor}/\allowbreak\texttt{greenhouse\_outdoor} (\texttt{n03457902}), \texttt{market\_indoor}/\allowbreak\texttt{market\_outdoor} (\texttt{n03461385}), \texttt{home\_theater} (\texttt{n03529860}), \texttt{library\_indoor}/\allowbreak\texttt{library\_outdoor} (\texttt{n03661043}), \texttt{sawmill} (\texttt{n03697007}), \texttt{hedge\_maze}/\allowbreak\texttt{labyrinth\_indoor}/\allowbreak\texttt{labyrinth\_outdoor} (\texttt{n03733281}), \texttt{manufactured\_home}/\allowbreak\texttt{mobile\_home} (\texttt{n03776460}), \texttt{monastery\_outdoor}$^{*}$ (\texttt{n03781244}), \texttt{mosque\_indoor}$^{*}$/\allowbreak\texttt{mosque\_outdoor} (\texttt{n03788195}), \texttt{palace} (\texttt{n03877845}), \texttt{patio} (\texttt{n03899768}), \texttt{pier} (\texttt{n03933933}), \texttt{planetarium\_indoor}/\allowbreak\texttt{planetarium\_outdoor} (\texttt{n03956157}), \texttt{restaurant} (\texttt{n04081281}), \texttt{shoe\_shop} (\texttt{n04200800}), \texttt{stage\_indoor}/\allowbreak\texttt{stage\_outdoor} (\texttt{n04296562}), \texttt{toyshop} (\texttt{n04462240}), \texttt{viaduct} (\texttt{n04532670}), \texttt{water\_tower} (\texttt{n04562935}), \texttt{underwater\_wreck} (\texttt{n04606251}), \texttt{cliff} (\texttt{n09246464}), \texttt{underwater\_coral\_reef} (\texttt{n09256479}), \texttt{sandbar} (\texttt{n09421951}), \texttt{coast} (\texttt{n09428293}), \texttt{valley} (\texttt{n09468604}), \texttt{volcano} (\texttt{n09472597}). \tabularnewline
\bottomrule
\end{tabular}
\end{table}

\section{Role contrasts and masking: additional figures}\label{app:inflation_figures}

\begin{figure}[htbp]
\centering
\includegraphics[width=\textwidth]{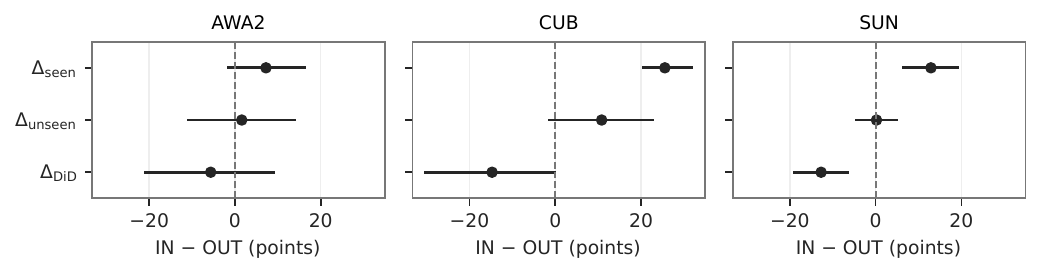}
\caption{$\Delta_{\mathrm{seen}}$, $\Delta_{\mathrm{unseen}}$ and $\Delta_{\mathrm{DiD}}$ (points) with 95\% bootstrap confidence intervals, clustered by class and method (10,000 replicates). Dashed line: no difference between IN and OUT classes.}
\label{fig:deltas_ci}
\end{figure}

\begin{figure}[htbp]
\centering
\includegraphics[width=\textwidth]{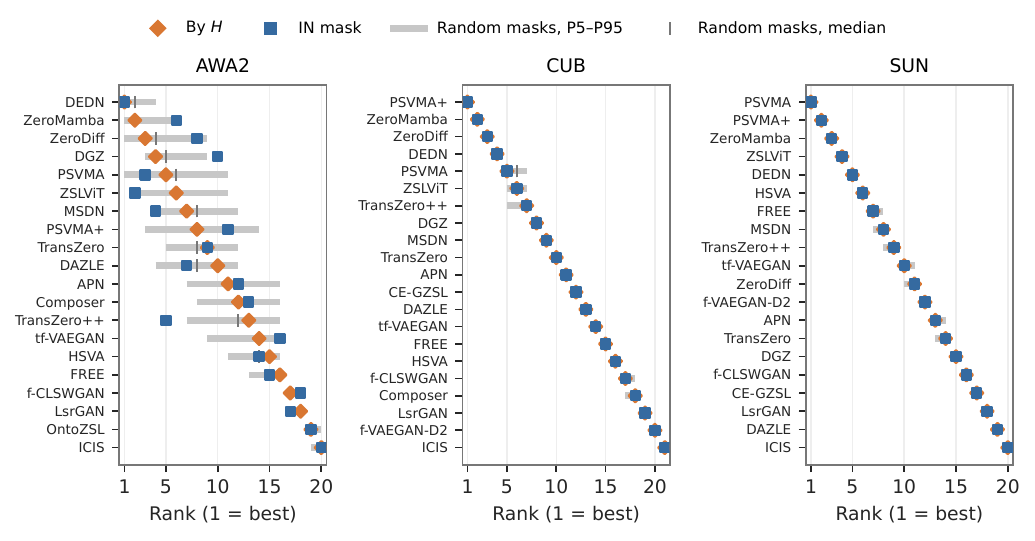}
\caption{Position of each method in the ranking by $H$ (diamonds), after removing the IN classes from $U$ (squares), and with 5,000 random masks that remove the same number of unseen classes per fold (gray bar: 5th to 95th percentile; tick: median).}
\label{fig:masking_ranks}
\end{figure}

Fig.~\ref{fig:deltas_ci} and Fig.~\ref{fig:masking_ranks} complement the role contrast and masking analyses in \mainsec{subsec:inflation},  which use the methods with $S,U\geq0.20$ on the PS. Fig.~\ref{fig:deltas_ci} shows the IN--OUT contrasts and their 95\% confidence intervals. Fig.~\ref{fig:masking_ranks} shows how each method's rank changes when IN classes are excluded from the unseen accuracy average, compared with random exclusions of the same size.

\section{Supervised separability across backbones}
\label{app:inout_backbones}

This section asks three questions about the representation, independently of any GZSL method. (i) Do backbones trained with ImageNet-1K labels, ResNet-101 and ViT-B/16, favor the classes that belong to ImageNet-1K (IN) over those that do not (OUT)? (ii) Do backbones not trained with ImageNet-1K labels, CLIP and DINOv2~\cite{dinov2}, also favor IN classes, and is that advantage diluted with respect to ResNet-101? (iii) Does the advantage of IN classes disappear when those categories are removed from pretraining? The last question is answered with a ResNet-101 pretrained on ImageNet-1K without the IN classes.

\subsection{IN/OUT gap across backbones}
\label{app:inout_across_backbones}

\paragraph{Setup and rationale.} A class is IN when its WordNet synset is one of the 1{,}000 ImageNet-1K categories, and OUT otherwise. The question concerns the representation, not any GZSL method, so we measure it in the setting where nothing but the representation intervenes: a fully supervised classification problem over all the classes of each dataset, with no seen/unseen distinction. Each PS partition is merged, every class is trained, and all of them compete in the same argmax. ImageNet membership does not intervene in training either: it is used only afterwards, to aggregate the per-class accuracies by label. To make the estimate robust we use conventional supervised fold cross-validation: 5 repetitions (seeds) of stratified 5-fold cross-validation, so every image receives an out-of-fold prediction from a model that did not see it. Image-level folds are appropriate here because this problem has no seen/unseen roles. For each class we compute its accuracy, average it over the 5 seeds, and report $Acc_{in}$ and $Acc_{out}$ as the mean per-class accuracy of each group (one class counts as one observation) and $\Delta = Acc_{in} - Acc_{out}$. The backbones are frozen: ResNet-101 and ViT-B/16 pretrained on ImageNet-1K-v1, CLIP ViT-L/14 and DINOv2 ViT-L/14 (2048-d, the class token concatenated with the mean of the patch tokens, as in the linear evaluation protocol of DINOv2); CLIP and DINOv2 features are L2-normalized.

\paragraph{Probes and tests.} To avoid tying the result to one classifier, we use five probes, three linear (logistic regression, ridge classifier, and an MLP with one hidden layer and no non-linearity) and two non-linear (SVM with RBF kernel and an MLP with ReLU). Per-class accuracies are averaged over the five probes with equal weight before computing $\Delta$. For each $\Delta$ we report a 95\% confidence interval from a bootstrap over classes (20{,}000 replicates, IN and OUT classes resampled separately) and a two-sided permutation test (20{,}000 permutations of the IN/OUT labels across classes, keeping group sizes).
When obtaining a non-significant $p$, we additionally report the minimum detectable effect at 80\% power (MDE), the smallest $\Delta$ the design would detect given the number of classes and their dispersion, and a TOST equivalence test~\cite{schuirmann1987tost} with margin $\pm 5$ points, which declares the difference negligible only if the 90\% interval of $\Delta$ lies entirely within the margin.

\begin{figure}[htbp]
\centering
\includegraphics[width=\linewidth]{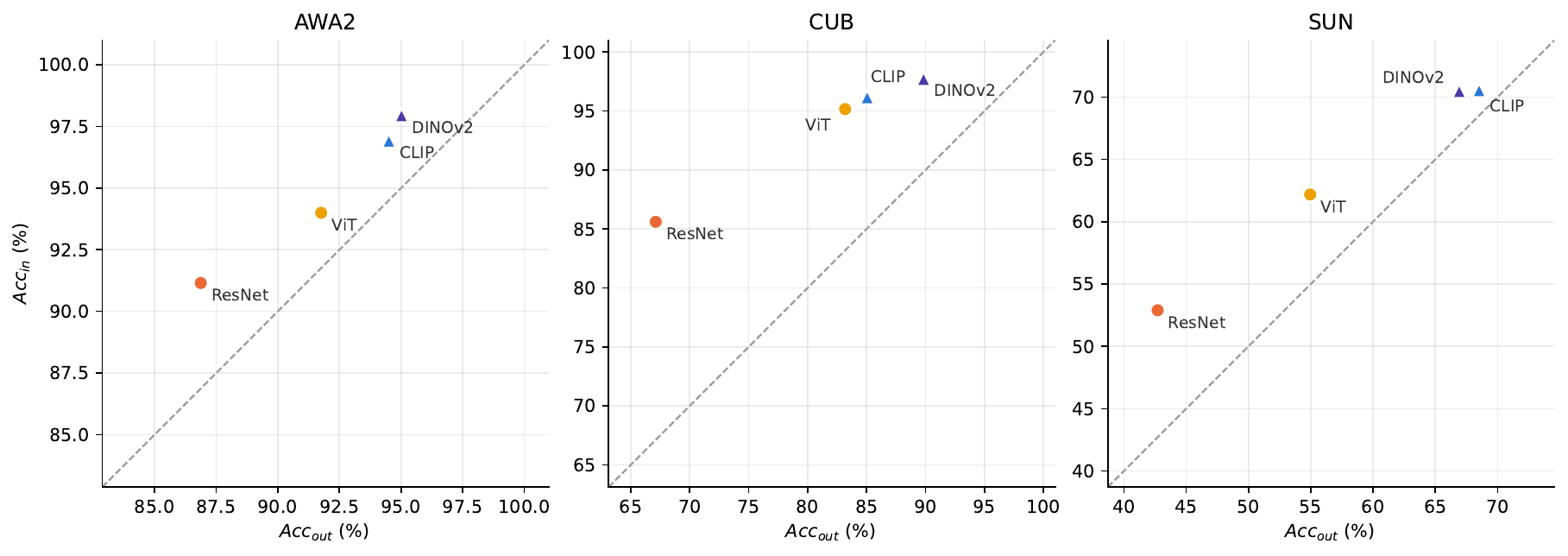}
\caption{Mean per-class accuracy of IN classes ($Acc_{in}$) against OUT classes ($Acc_{out}$) for each backbone, averaged over five probes and five seeds of stratified 5-fold cross-validation. Circles in warm colors are the backbones trained with ImageNet-1K labels; triangles in cool colors, those that are not. The vertical distance from the points to the dashed line $y=x$ is $\Delta$.}
\label{fig:inout_scatter}
\end{figure}

\begin{table}[htbp]
\centering
\caption{Dilution of the IN/OUT gap with respect to the backbones trained with ImageNet-1K labels. $\Delta$ in points; ``vs.\ ResNet'' and ``vs.\ ViT'' give the relative change of $\Delta$ with respect to ResNet-101 and ViT; ``gain IN/OUT'' is the increase in $Acc_{in}$ and $Acc_{out}$ (points) with respect to ResNet.}
\label{tab:inout_dilution}
\small
\begin{tabular}{llccccc}
\toprule
Dataset & Backbone & $\Delta$ & vs.\ ResNet & vs.\ ViT & gain IN & gain OUT \\
\midrule
\multirow{4}{*}{AWA2} & ResNet-101 & 4.3 & -- & -- & -- & -- \\
 & ViT-B/16 & 2.2 & $-48\%$ & -- & +2.8 & +4.9 \\
 & CLIP & 2.4 & $-43\%$ & $+8\%$ & +5.8 & +7.6 \\
 & DINOv2 & 2.9 & $-31\%$ & $+32\%$ & +6.8 & +8.1 \\
\midrule
\multirow{4}{*}{CUB} & ResNet-101 & 18.5 & -- & -- & -- & -- \\
 & ViT-B/16 & 12.0 & $-35\%$ & -- & +9.6 & +16.1 \\
 & CLIP & 11.1 & $-40\%$ & $-7\%$ & +10.6 & +17.9 \\
 & DINOv2 & 7.9 & $-57\%$ & $-34\%$ & +12.1 & +22.7 \\
\midrule
\multirow{4}{*}{SUN} & ResNet-101 & 10.2 & -- & -- & -- & -- \\
 & ViT-B/16 & 7.2 & $-29\%$ & -- & +9.3 & +12.2 \\
 & CLIP & 2.1 & $-80\%$ & $-72\%$ & +17.7 & +25.8 \\
 & DINOv2 & 3.6 & $-65\%$ & $-51\%$ & +17.6 & +24.2 \\
\bottomrule
\end{tabular}
\end{table}

\begin{figure}[htbp]
\centering
\includegraphics[width=\linewidth]{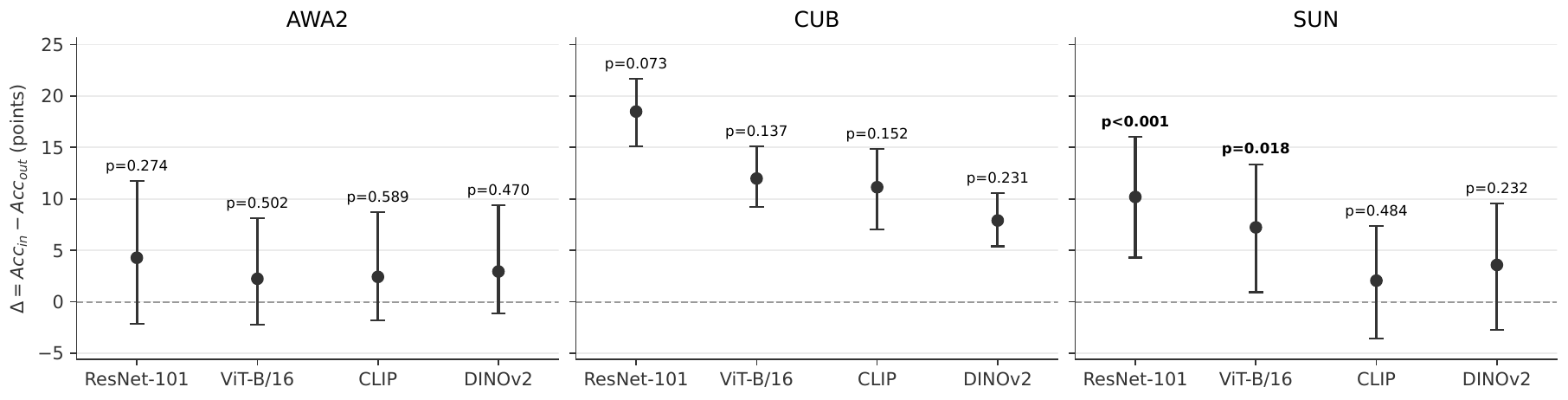}
\caption{$\Delta = Acc_{in} - Acc_{out}$ (points) per backbone with its 95\% bootstrap interval over classes; above each interval, the two-sided permutation $p$-value (bold if $p<0.05$). The five probes are averaged.}
\label{fig:inout_ci}
\end{figure}

\begin{figure}[htbp]
\centering
\includegraphics[width=\linewidth]{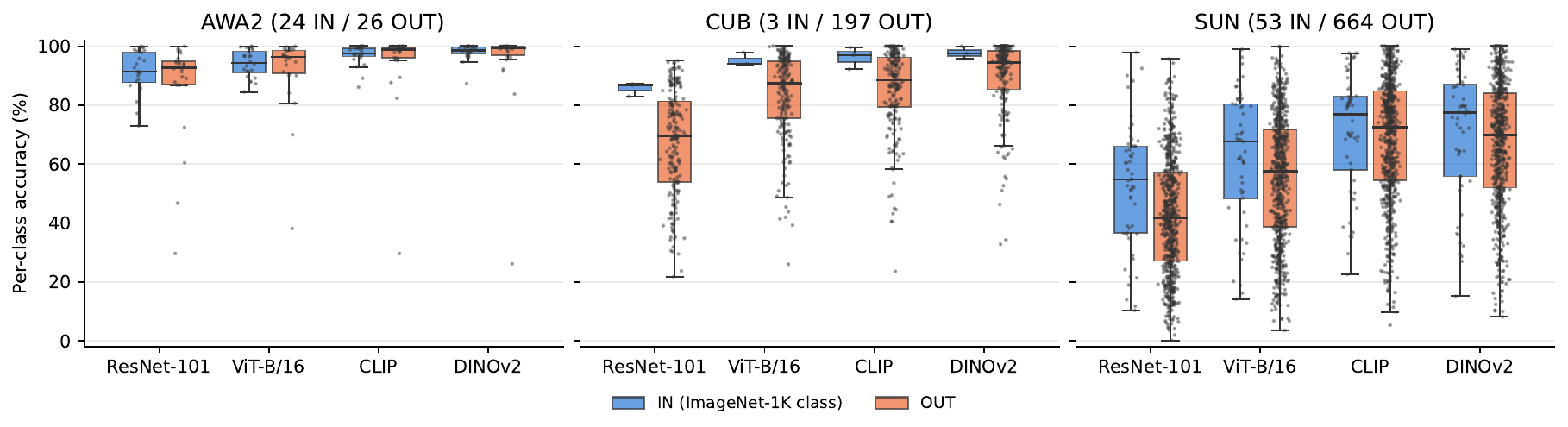}
\caption{Distribution of per-class accuracy of IN and OUT classes per backbone; each point is a class, averaged over the five probes and five seeds. Boxes span the interquartile range and the black line is the median.}
\label{fig:inout_box}
\end{figure}

\paragraph{Results.} Figures~\ref{fig:inout_scatter}, \ref{fig:inout_ci} and~\ref{fig:inout_box} and Table~\ref{tab:inout_dilution} summarize the results; we answer both questions for each dataset.

\textbf{AWA2.} (i) Neither ImageNet-1K backbone favors IN classes significantly, but the test is not conclusive: the MDE (9.0 points for ResNet, 6.7 for ViT) exceeds the observed gap and TOST fails, so an advantage of up to 10 points cannot be excluded. (ii) CLIP and DINOv2 do not favor IN classes significantly either (TOST fails; MDE 7.0 and 7.2), and their gap is diluted with respect to ResNet-101, down to the level of ViT. With CLIP and DINOv2 both groups reach about 95\%, so AWA2 is close to its ceiling and leaves little room for the effect to show.

\textbf{CUB.} (i) ResNet-101 shows the largest gap of the study, yet it is not significant, nor is ViT's: there are only three IN classes, and three classes drawn at random from the OUT group, whose accuracies range from 20\% to 95\%, often reach a gap of that size. With three classes the bootstrap interval and the MDE (4.6 and 4.2 points) understate the uncertainty, while TOST fails clearly, with the 90\% interval entirely above the margin: the data point to a large advantage that the design cannot confirm. (ii) CLIP and DINOv2 do not favor IN classes significantly (TOST fails; MDE 5.9 and 3.7, with the same caveat), and their gap is clearly diluted with respect to ResNet-101, most of all with DINOv2.

\textbf{SUN.} (i) Both ImageNet-1K backbones significantly favor IN classes; this is the only dataset where the effect is established. (ii) With CLIP and DINOv2 the advantage is no longer significant: it is diluted with respect to ResNet-101 more than in any other dataset, and clearly beyond what ViT already achieves. The effect is not shown to be zero, since TOST fails for CLIP and DINOv2, but their MDEs (7.1 and 7.9 points) are below the gap of ResNet-101: an advantage of that size would have been detected, while a residual one of a few points cannot be ruled out.

In all three datasets the advantage of IN classes is smaller with CLIP and DINOv2 than with ResNet-101, the backbone of the standard features. The dilution comes from OUT classes catching up, not from IN classes getting worse: both groups improve, but OUT classes improve more (Table~\ref{tab:inout_dilution}). Finally, the analysis aggregates linear and non-linear probes; repeating it separately for each family gives the same verdict.

Pretraining exposure is not determined by the IN/OUT label. DINOv2's training collection includes ImageNet-22K and about 41M images retrieved using ImageNet-1K training images as queries, plus images retrieved using CUB-200-2011 and SUN397 training splits~\cite{dinov2}. Querying with a dataset does not establish that all its images or classes occur in the retrieved collection. CLIP was trained on web image--text pairs collected with a query list including all WordNet synsets~\cite{CLIP}; this likewise does not establish coverage of every benchmark class. These sources therefore do not justify assuming equal exposure of IN and OUT classes. The smaller gap is consistent with differences in supervision and data coverage, but the cross-backbone comparison does not isolate their effects. Here $\Delta$ measures the relative separability of IN and OUT classes, not whether a backbone has encountered a class during pretraining.

\FloatBarrier
\subsection{ResNet-101 pretrained without the IN classes}
\label{app:inout_strict_backbone}

\begin{figure}[htbp]
\centering
\includegraphics[width=0.8\linewidth]{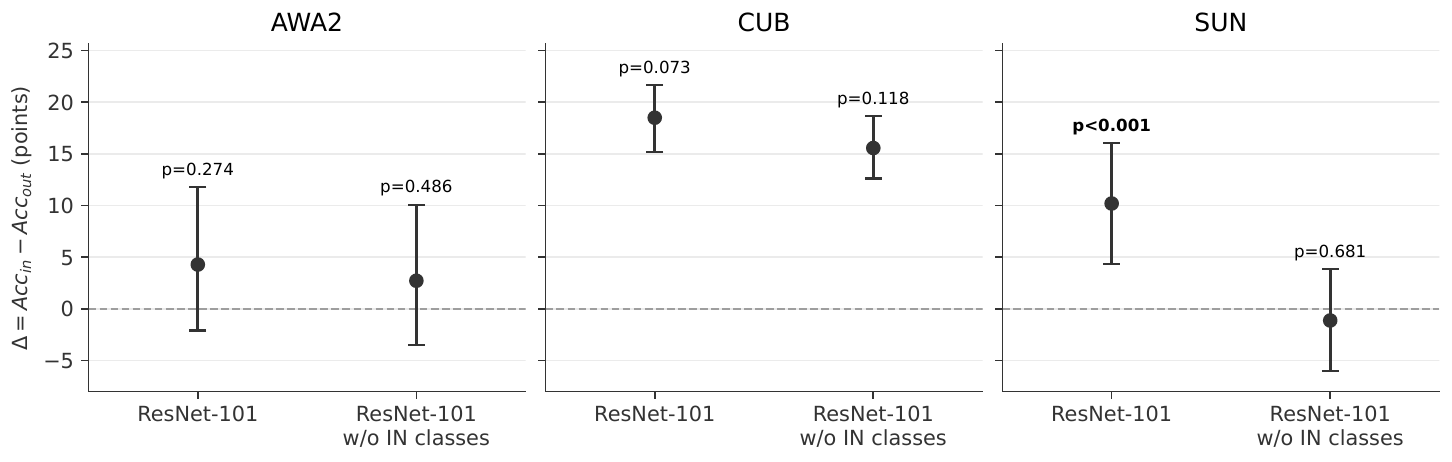}
\caption{$\Delta = Acc_{in} - Acc_{out}$ (points) of ResNet-101 pretrained on the full ImageNet-1K and without the IN classes, with its 95\% bootstrap interval over classes; above each interval, the two-sided permutation $p$-value (bold if $p<0.05$). The five probes are averaged.}
\label{fig:inout_strict_backbone}
\end{figure}

The comparison above is observational, and the pretraining coverage of each benchmark class is not fully known. We ask whether the conclusion changes when training the backbone on ImageNet-1K after removing the IN classes. For each benchmark, we train a separate ResNet-101 from scratch on the remaining ImageNet-1K categories (976 for AWA2, 997 for CUB, and 958 for SUN; Table~\ref{tab:in_synsets}) using the standard torchvision \texttt{IMAGENET1K\_V1} recipe: 90 epochs of SGD (momentum $0.9$, weight decay $10^{-4}$, effective batch size $256$, initial learning rate $0.1$ multiplied by $0.1$ every 30 epochs, and standard random-resized-crop and horizontal-flip augmentation). On the retained ImageNet-1K validation classes, the selected checkpoints reach $77.6\%$, $77.5\%$, and $78.1\%$ top-1 accuracy ($93.7\%$, $93.6\%$, and $94.0\%$ top-5) for the AWA2, CUB, and SUN backbones, matching the $77.4\%$ top-1 ($93.5\%$ top-5) of the standard 1,000-class \texttt{IMAGENET1K\_V1} weights. Repeating the probe analysis on these backbones (Fig.~\ref{fig:inout_strict_backbone}) tests the contribution of supervised pretraining on the excluded categories. Since both backbones share classes and folds, we compare them paired by class: $\mathrm{dif} = \Delta_{\text{w/o IN}} - \Delta_{\text{ResNet}}$, with a bootstrap 95\% interval over classes and a two-sided permutation test (Table~\ref{tab:inout_strict_backbone}).

\begin{table}[htbp]
\centering
\caption{IN/OUT gap of ResNet-101 pretrained on the full ImageNet-1K and on ImageNet-1K without the IN classes. $\Delta$ and dif in points, five probes and five seeds averaged; ``change IN/OUT'' is the change of $Acc_{in}$ and $Acc_{out}$ (points) when the IN classes are removed from pretraining.}
\label{tab:inout_strict_backbone}
\small
\begin{tabular}{lcccccc}
\toprule
Dataset & $\Delta$ ResNet & $\Delta$ w/o IN & dif [95\% CI] & $p$ & change IN & change OUT \\
\midrule
AWA2 & 4.3 & 2.7 & $-1.6$ [$-2.6$, $-0.4$] & 0.007 & $-0.1$ & $+1.4$ \\
CUB  & 18.5 & 15.6 & $-2.9$ [$-5.7$, $-1.0$] & 0.305 & $+0.3$ & $+3.2$ \\
SUN  & 10.2 & $-1.1$ & $-11.3$ [$-14.6$, $-8.1$] & $<0.001$ & $-15.6$ & $-4.2$ \\
\bottomrule
\end{tabular}
\end{table}

\textbf{AWA2.} Removing the IN classes from pretraining has a significant effect: the gap shrinks by 1.6 points ($p=0.007$). The change comes from the OUT classes, which improve by 1.4 points, while the IN classes keep their accuracy without having been seen. The conclusion of the comparison with the original backbone does not change: the gap remains non-significant (4.3 and 2.7 points).

\textbf{CUB.} Removing the IN classes does not change the gap significantly ($-2.9$ points, $p=0.305$), and the IN classes keep their accuracy. As with the original backbone, the gap is large but not significant with only three IN classes, so the conclusion does not change either.

\textbf{SUN.} The gap disappears: from a significant 10.2 points to $-1.1$ (non-significant). The IN classes lose 15.6 points against 4.2 for the OUT classes, so the damage is concentrated on the classes removed from pretraining. The SUN advantage found above with ResNet-101 is therefore consistent with supervised exposure to those ImageNet-1K categories, in line with its dilution in CLIP and DINOv2, trained without the ImageNet-1K labels.

\section{GZSL methods on a ResNet-101 pretrained without the IN classes}
\label{app:strict_gzsl}

This section studies the impact on GZSL methods of using a ResNet-101 pretrained on ImageNet-1K without the IN classes of each dataset. We ask two questions. First, how $S$, $U$, $H$ and the ranking of the methods change. Second, whether the conclusions on unseen inflation of \mainsec{subsec:inflation} still hold when we repeat the same analyses with this backbone.

\paragraph{Setup.} We use the backbone of Section~\ref{app:inout_strict_backbone} and extract from it the same features as the standard ones. Folds, hyperparameters and epoch selection on validation are unchanged. We evaluate six representative methods spanning global 2048-d ResNet-101 features (DGZ~\cite{chen2023deconstructed}, FREE~\cite{chen2021free}, HSVA~\cite{chen2021hsva} and tf-VAEGAN~\cite{narayan2020tfvaegan}) and regional $2048\times14\times14$ maps (MSDN~\cite{chen2022msdn} and TransZero++~\cite{transzero+}). For each backbone we compute $\Delta_{\mathrm{seen}}$, $\Delta_{\mathrm{unseen}}$, $\Delta_{\mathrm{DiD}}$ and the masking analysis exactly as in \mainsec{subsec:inflation}.

\begin{table}[htbp]
\centering
\caption{$H$ (\%) with the standard ResNet-101 and with the ResNet-101 pretrained without the IN classes (w/o IN), and change of $S$, $U$ and $H$ (points). The last row of each dataset is the mean over methods.}
\label{tab:strict_gzsl_metrics}
\small
\begin{tabular}{llccrrr}
\toprule
Dataset & Method & $H$ ResNet & $H$ w/o IN & $\Delta S$ & $\Delta U$ & $\Delta H$ \\
\midrule
\multirow{7}{*}{AWA2}
 & DGZ         & 71.6 & 71.9 & $-4.4$ & $+4.0$ & $+0.3$ \\
 & FREE        & 65.2 & 64.6 & $-2.3$ & $+0.1$ & $-0.6$ \\
 & HSVA        & 66.2 & 67.4 & $-1.0$ & $+2.5$ & $+1.2$ \\
 & MSDN        & 70.0 & 67.0 & $-3.9$ & $-2.1$ & $-3.0$ \\
 & tf-VAEGAN   & 66.4 & 65.3 & $+0.3$ & $-1.6$ & $-1.1$ \\
 & TransZero++ & 67.3 & 66.6 & $-3.5$ & $+1.1$ & $-0.6$ \\
 & \emph{mean} &      &      & $-2.5$ & $+0.7$ & $-0.7$ \\
\midrule
\multirow{7}{*}{CUB}
 & DGZ         & 69.2 & 69.5 & $+2.3$ & $-2.2$ & $+0.4$ \\
 & FREE        & 59.1 & 59.1 & $+3.3$ & $-2.3$ & $0.0$ \\
 & HSVA        & 56.1 & 57.5 & $-0.2$ & $+3.0$ & $+1.4$ \\
 & MSDN        & 68.8 & 67.9 & $-0.8$ & $-1.2$ & $-0.9$ \\
 & tf-VAEGAN   & 59.6 & 59.9 & $+1.9$ & $-0.8$ & $+0.3$ \\
 & TransZero++ & 69.4 & 69.1 & $-0.5$ & $-0.2$ & $-0.3$ \\
 & \emph{mean} &      &      & $+1.0$ & $-0.6$ & $+0.1$ \\
\midrule
\multirow{7}{*}{SUN}
 & DGZ         & 33.0 & 22.5 & $-10.2$ & $-0.4$ & $-10.5$ \\
 & FREE        & 36.0 & 32.4 & $-3.5$  & $-3.6$ & $-3.6$ \\
 & HSVA        & 37.2 & 33.7 & $-2.6$  & $-4.7$ & $-3.4$ \\
 & MSDN        & 36.0 & 33.8 & $-2.7$  & $-1.1$ & $-2.2$ \\
 & tf-VAEGAN   & 35.5 & 31.1 & $-6.2$  & $-3.2$ & $-4.4$ \\
 & TransZero++ & 35.8 & 34.1 & $-2.8$  & $-0.7$ & $-1.7$ \\
 & \emph{mean} &      &      & $-4.7$  & $-2.3$ & $-4.3$ \\
\bottomrule
\end{tabular}
\end{table}

\begin{table}[htbp]
\centering
\caption{Role contrast with each backbone: estimate and 95\% interval (points), one-sided permutation $p$. Last column: whether an unseen inflation of at least 5 points is excluded with both backbones.}
\label{tab:strict_gzsl_roles}
\small
\setlength{\tabcolsep}{3pt}
\begin{tabular}{llccc}
\toprule
Dataset & Statistic & ResNet & w/o IN & $\geq5$ excluded \\
\midrule
\multirow{3}{*}{AWA2}
 & $\Delta_{\mathrm{seen}}$   & $+8.1$ [$-0.5$, $+16.9$]; $p=0.064$  & $+3.8$ [$-5.7$, $+13.3$]; $p=0.295$ & \\
 & $\Delta_{\mathrm{unseen}}$ & $+1.0$ [$-13.9$, $+15.6$]; $p=0.501$ & $-0.3$ [$-13.3$, $+12.8$]; $p=0.557$ & \\
 & $\Delta_{\mathrm{DiD}}$    & $-7.2$ [$-25.3$, $+10.3$]; $p=0.795$ & $-4.1$ [$-20.1$, $+11.9$]; $p=0.669$ & no \\
\midrule
\multirow{3}{*}{CUB}
 & $\Delta_{\mathrm{seen}}$   & $+23.0$ [$+17.2$, $+30.9$]; $p=0.007$ & $+18.5$ [$+12.9$, $+24.0$]; $p=0.028$ & \\
 & $\Delta_{\mathrm{unseen}}$ & $+4.3$ [$-20.7$, $+22.6$]; $p=0.327$  & $+2.6$ [$-27.0$, $+20.8$]; $p=0.408$  & \\
 & $\Delta_{\mathrm{DiD}}$    & $-18.7$ [$-49.7$, $+3.4$]; $p=0.976$  & $-15.8$ [$-47.8$, $+3.6$]; $p=0.963$  & no \\
\midrule
\multirow{3}{*}{SUN}
 & $\Delta_{\mathrm{seen}}$   & $+12.7$ [$+6.3$, $+19.3$]; $p<0.001$ & $+0.2$ [$-5.2$, $+5.9$]; $p=0.466$ & \\
 & $\Delta_{\mathrm{unseen}}$ & $+0.3$ [$-4.6$, $+5.3$]; $p=0.471$   & $-3.9$ [$-8.3$, $+0.5$]; $p=0.957$ & \\
 & $\Delta_{\mathrm{DiD}}$    & $-12.4$ [$-19.5$, $-5.9$]; $p=1.000$ & $-4.1$ [$-10.4$, $+1.7$]; $p=0.946$ & yes \\
\bottomrule
\end{tabular}
\end{table}

\begin{table}[htbp]
\centering
\caption{Masking analysis with each backbone. $\max|H_{\mathrm{masked}}-H|$: largest change over the six methods; SE: fold-jackknife standard error of $H$, averaged over the six methods (points). Inv.: pairwise swaps in the ranking of methods. $p$, $U$: two-sided $p$-value of the mean change in $U$ against 5{,}000 random masks of the same size, as in Table~\ref{tab:inflation}(b) of the main text.}
\label{tab:strict_gzsl_masking}
\small
\setlength{\tabcolsep}{5pt}
\begin{tabular}{lcccccc}
\toprule
 & \multicolumn{3}{c}{ResNet} & \multicolumn{3}{c}{w/o IN} \\
\cmidrule(lr){2-4}\cmidrule(lr){5-7}
Dataset & $\max|H_{\mathrm{masked}}-H|$ / SE & Inv. & $p$, $U$ & $\max|H_{\mathrm{masked}}-H|$ / SE & Inv. & $p$, $U$ \\
\midrule
AWA2 & 4.17 / 1.27 & 4 & 0.99 & 2.17 / 1.20 & 0 & 0.99 \\
CUB  & 0.18 / 0.68 & 0 & 0.64 & 0.09 / 0.64 & 0 & 0.81 \\
SUN  & 0.06 / 0.32 & 0 & 0.96 & 0.26 / 0.52 & 0 & 0.09 \\
\bottomrule
\end{tabular}
\end{table}

\begin{figure}[htbp]
\centering
\includegraphics[width=\linewidth]{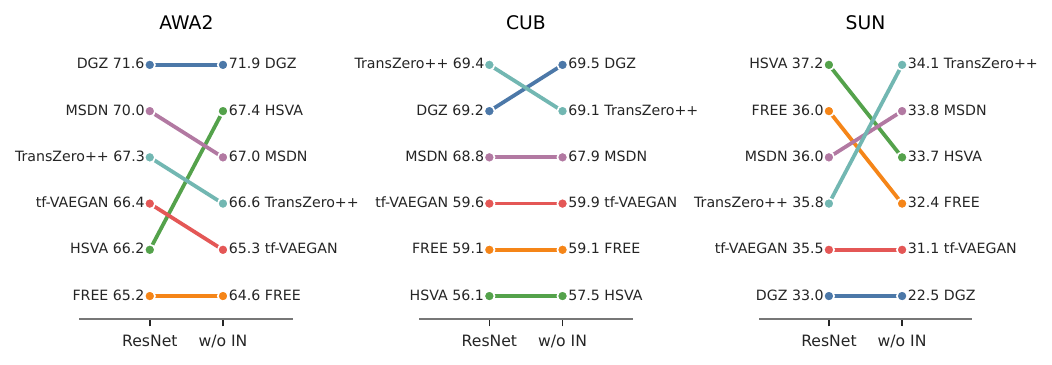}
\caption{Position of each method by $H$ with the standard ResNet-101 (left) and with the ResNet-101 pretrained without the IN classes (right). Numbers: $H$ (\%).}
\label{fig:strict_gzsl_ranks}
\end{figure}

\paragraph{Results.} Table~\ref{tab:strict_gzsl_metrics} gives $H$ with each backbone and the changes $\Delta S$, $\Delta U$ and $\Delta H$, and Fig.~\ref{fig:strict_gzsl_ranks} shows the change of ranking. On AWA2 and CUB, $H$ changes by less than one point on average. On SUN all methods lose, 4.3 points on average and mostly in $S$, as the features of Section~\ref{app:inout_strict_backbone} already suggested. Kendall's $\tau_b$ between the two rankings is 0.60, 0.87 and 0.33 on AWA2, CUB and SUN, and every change of position involves methods that are within one point of $H$ with one of the two backbones.

Tables~\ref{tab:strict_gzsl_roles} and~\ref{tab:strict_gzsl_masking} repeat the analyses of \mainsec{subsec:inflation} for both backbones. In Table~\ref{tab:strict_gzsl_roles}, $\Delta_{\mathrm{unseen}}$ shows no statistically significant lead for IN classes with either backbone (its 95\% interval includes zero in all cases, and $\Delta_{\mathrm{DiD}}$ is never positive), although on SUN $\Delta_{\mathrm{unseen}}$ shifts from $+0.3$ to $-3.9$ $[-8.3,\,+0.5]$ without IN pretraining, so a modest unseen pretraining effect cannot be ruled out. The clear advantage is in the seen role: on SUN $\Delta_{\mathrm{seen}}$ drops from $+12.7$ to $+0.2$ points without IN pretraining (consistent with an ImageNet-1K pretraining effect), whereas on CUB it decreases only from $+23.0$ to $+18.5$ points (so ImageNet-1K synset overlap does not account for most of it there). Masking gives the same picture (Table~\ref{tab:strict_gzsl_masking}): on CUB and SUN, removing the IN classes from $U$ changes $H$ by less than 0.3 points and does not change the within-backbone ranking; on AWA2, random sets of classes move the ranking as much as the IN classes.

In short, for these six methods the new backbone changes the absolute scores on SUN (consistent with a pretraining effect on the features), yet IN classes show no statistically significant unseen-role lead (with a modest unseen pretraining effect on SUN still possible) and masking them leaves the within-backbone CUB and SUN rankings unchanged.

\FloatBarrier

\end{document}